%% file: main.tex
\RequirePackage{fix-cm}
\documentclass[10pt,a4paper]{article}
\newif\ifconference
\conferencefalse
\usepackage[margin=20mm,top=23mm,bottom=22mm,headsep=10mm,headheight=14pt,footskip=11mm]{geometry}
\usepackage{fontspec,graphicx,booktabs,array,longtable,calc,multicol,fancyhdr,titlesec,enumitem,needspace}
\usepackage[table]{xcolor}
\usepackage[skins]{tcolorbox}
\usepackage{xurl,hyperref}
\newfontface\displayface{HankenGrotesk-Medium.ttf}[Ligatures=TeX,LetterSpace=-1.5,Path=fonts/]
\newfontface\headingface{HankenGrotesk-SemiBold.ttf}[Ligatures=TeX,Path=fonts/]
\newfontface\labeltype{HankenGrotesk-SemiBold.ttf}[Ligatures=TeX,LetterSpace=10,Path=fonts/]
\definecolor{mist}{HTML}{A0C5BE}
\definecolor{muted}{HTML}{495450}
\newcommand{\figurecaptionfont}{\sffamily\fontsize{8.7}{11.5}\selectfont}
\newcommand{\paperlabel}[1]{\textbf{\textcolor{pine}{#1}}}
\newfontfamily\referenceSC{ReferenceSC.otf}[Path=fonts/]
\definecolor{ink}{HTML}{202421}
\definecolor{pine}{HTML}{0B5955}
\definecolor{accent}{HTML}{10796F}
\definecolor{coverwash}{HTML}{E7F4F0}
\colorlet{citationink}{pine!90!ink}
\definecolor{examplebg}{HTML}{EFF7F5}
\newtcolorbox{auditexample}[1]{%
  enhanced,frame hidden,boxrule=0pt,sharp corners,
  colback=examplebg,coltext=ink,
  boxsep=0pt,left=11.5pt,right=11.5pt,top=9pt,bottom=9pt,
  before skip=9pt,after skip=9pt,
  fontupper=\sffamily\fontsize{9.25}{11.95}\selectfont,
  before upper={\setlength{\parindent}{0pt}\setlength{\parskip}{4pt}%
    {\labeltype\fontsize{8.5}{10}\selectfont\color{pine}EXAMPLE\par}%
    {\raggedright\headingface\fontsize{12}{14}\selectfont\color{ink}#1\par}%
    \ignorespaces}}
\hypersetup{colorlinks,linkcolor=ink,urlcolor=citationink,citecolor=citationink,pdftitle={Automated Auditing: Expanding Independent Oversight of Frontier AI Companies}}
\setlist{leftmargin=1.45em,topsep=3pt,itemsep=2pt,parsep=1pt}
\setlist[itemize]{label=\textbullet}
\newcommand{\sectionprefix}{SECTION\space}

\newcommand{\sectiontype}{\fontsize{27.5}{30}\selectfont}
\newcommand{\subtype}{\fontsize{15.5}{18}\selectfont}
\titleformat{\section}[block]{\normalfont\displayface\sectiontype\color{pine}\raggedright}{}{0pt}{\let\headnumber\sectiontag}[\vspace{7pt}{\color{mist}\titlerule[.55pt]}]
\titleformat{\subsection}[block]{\headingface\subtype\color{ink}\raggedright}{}{0pt}{\let\headnumber\subtag}
\titleformat{\subsubsection}[block]{\headingface\fontsize{11.5}{14}\selectfont\color{ink}\raggedright}{}{0pt}{}
\titlespacing*{\section}{0pt}{22pt plus 2pt minus 2pt}{11pt}
\titlespacing*{\subsection}{0pt}{15pt plus 2pt minus 1pt}{6pt}
\titlespacing*{\subsubsection}{0pt}{10pt plus 1pt}{4pt}

\newcommand{\byline}[2]{\begin{minipage}[t]{.326\linewidth}\raggedright\fontsize{10.2}{11.5}\selectfont\textbf{#1}\par\vspace{1.5pt}{\sffamily\fontsize{8.7}{9.7}\selectfont\color{muted} #2\par}\end{minipage}}
\newcommand{\bodyfont}{\ifconference\fontsize{10.5}{12.75}\else\fontsize{10.6}{13.25}\fi\selectfont}
\newcommand{\tabletitle}[2]{\begingroup\raggedright\noindent\paperlabel{Table #1.}\enspace #2\par\endgroup\smallskip}
\newcommand{\headnumber}[1]{\texorpdfstring{#1\hspace{.4em}}{#1 }}
\newcommand{\fronttitle}[1]{%
  \noindent{\displayface\fontsize{29}{33}\selectfont\color{pine} #1\par}%
  \vspace{9pt}{\color{mist}\hrule height .55pt}\vspace{13pt}}

\NewDocumentEnvironment{opening}{+b}{%
  \ifconference
  \twocolumn[{\begin{minipage}{\textwidth}\bodyfont\setlength{\parindent}{0pt}#1\par\vspace{10pt}\end{minipage}}]%
  \markboth{1\enspace Introduction}{}%
  \else #1\par\medskip\fi
}{}
\AddToHook{cmd/subsection/before}{\Needspace{6\baselineskip}}
\AddToHook{cmd/subsubsection/before}{\Needspace{5\baselineskip}}
\begin{document}
\lefthyphenmin=3\righthyphenmin=3\hyphenpenalty=1100
\setlength{\multicolsep}{4pt}

\color{ink}
\pagenumbering{gobble}
\input{sections/cover}
\clearpage\pagenumbering{arabic}
\input{sections/summary}
\clearpage
\markboth{Contents}{}
\fronttitle{Contents}
\begingroup\setlength{\parindent}{0pt}\setlength{\columnsep}{9mm}\raggedcolumns
\rmfamily\fontsize{11}{14.7}\selectfont\raggedright\hyphenpenalty=10000
\makeatletter
\hypersetup{linkcolor=.}
\renewcommand*\l@section[2]{\par\addvspace{12pt}\begingroup\headingface\fontsize{11}{14}\selectfont\color{pine}\noindent\parbox[t]{\dimexpr\linewidth-1.8em}{\raggedright #1}\hfill #2\par\endgroup\nobreak}
\renewcommand*\l@subsection[2]{\par\addvspace{4pt}\noindent\hspace*{1em}\parbox[t]{\dimexpr\linewidth-2.9em}{\raggedright #1}\hfill #2\par}
\renewcommand\@dotsep{6}
\begin{multicols}{2}
\@starttoc{toc}
\end{multicols}
\makeatother
\endgroup
\clearpage
\ifconference\else\newgeometry{left=29mm,right=29mm,top=24mm,bottom=24mm,headheight=14pt,headsep=10mm}\fi
\bodyfont
\setlength{\parskip}{2.4pt plus .4pt minus .6pt}
\setlength{\parindent}{0pt}
\input{sections/01-introduction}\par
\ifconference\else\clearpage\fi
\input{sections/02-framework}\par
\Needspace{16\baselineskip}
\input{sections/03-requirements}\par
\ifconference\else\clearpage\fi
\input{sections/04-practice}\par
\addtocontents{toc}{\protect\columnbreak}
\input{sections/05-open-problems}\par
\input{sections/06-conclusion}\par
\clearpage
\setlength{\parskip}{0pt}
\setlength{\parindent}{1em}
\begingroup\fontsize{9.4}{10.75}\selectfont
\input{sections/references}\par\clearpage\endgroup
\ifconference\onecolumn\fi
\bodyfont
\renewcommand{\sectionprefix}{}
\renewcommand{\sectiontype}{\fontsize{21.5}{24}\selectfont}
\renewcommand{\subtype}{\fontsize{13.5}{16}\selectfont}
\input{sections/appendix-b}\par
\ifconference\twocolumn\fi
\bodyfont
\begingroup
\ifconference\else
  \fontsize{10.6}{12.45}\selectfont
  \setlist[itemize]{label=\textbullet,topsep=1.8pt,itemsep=1.3pt}
\fi
\input{sections/appendix-c}\par
\endgroup
\input{sections/appendix-d}\par
\clearpage\input{sections/appendix-e}\par
\clearpage
\begingroup\fontsize{9.6}{11.25}\selectfont\input{sections/appendix-f}\par\par\endgroup
\end{document}

%% file: sections/cover.tex
\thispagestyle{empty}
\begingroup\setlength{\parindent}{0pt}
\vspace*{-20pt}
{\headingface\fontsize{10}{12}\selectfont\color{pine}\href{https://automatedauditing.ai/}{automatedauditing.ai}\hfill{\labeltype\fontsize{8.6}{10}\selectfont WHITE PAPER}\par}
\vspace{10pt}{\color{mist}\hrule height .55pt}
\vspace{22pt}
{\displayface\fontsize{43}{46}\selectfont\color{pine} Automated Auditing:\par}
\vspace{7pt}
{\sffamily\mdseries\fontsize{17}{21}\selectfont Expanding Independent Oversight of Frontier AI Companies\par}
\vspace{16pt}{\color{mist}\hrule height .55pt}
\vspace{16pt}
\begingroup\setlength{\parskip}{0pt}
\byline{Joshua C. Yang\textsuperscript{*}}{MIT}%
\byline{Catherine Ge-Wang\textsuperscript{*}}{Oxford AIGI, Caesura Research}%
\hspace{.326\linewidth}%
\par\vspace{10.5pt}
\byline{Addie Foote}{Anthropic}%
\byline{Alejandro Tlaie Boria}{OpenMined}%
\byline{Alfie Lamerton}{Formation Research}%
\par\vspace{4pt}
\byline{Anand Shah}{GovAI}%
\byline{Andrew Sorota}{Yale}%
\byline{Andrew Trask}{OpenMined}%
\par\vspace{4pt}
\byline{Azza Bouleimen\textsuperscript{**}}{ETH Zurich}%
\byline{Caleb Parikh}{Lucid Computing}%
\byline{Dave Banerjee\textsuperscript{**}}{IAPS}%
\par\vspace{4pt}
\byline{Divya Siddarth}{Anthropic}%
\byline{Dohun Lee}{Hillproof}%
\byline{Fazl Barez}{Oxford AIGI}%
\par\vspace{4pt}
\byline{Filippo Staffoni\textsuperscript{**}}{ETH Zurich}%
\byline{George Balston}{AVERI}%
\byline{Gregory Kollmer}{Lucid Computing}%
\par\vspace{4pt}
\byline{Imanol Schlag}{ETH Zurich, Apertus}%
\byline{Jacob Charnock}{GovAI}%
\byline{James Lucassen}{Redwood Research}%
\par\vspace{4pt}
\byline{Jasmine Li}{Cornell}%
\byline{Jason Wolfe}{OpenAI}%
\byline{Joal Stein}{Collective Intelligence Project}%
\par\vspace{4pt}
\byline{John Kitaoka}{Hillproof}%
\byline{Koen van der Veen}{OpenMined}%
\byline{Krish Sen}{Oxford University}%
\par\vspace{4pt}
\byline{Leyton Ho}{OpenAI}%
\byline{Louis Cooper-Thomson}{Independent}%
\byline{Madeleine Lee\textsuperscript{**}}{Caesura Research}%
\par\vspace{4pt}
\byline{Michael Celone}{Arcadia Impact}%
\byline{Michael Ofengenden}{Hillproof}%
\byline{Miles Brundage}{AVERI}%
\par\vspace{4pt}
\byline{Nicholas Caputo}{Johns Hopkins}%
\byline{Patricia Paskov}{AVERI}%
\byline{Rishi Bommasani}{Stanford University, STABL}%
\par\vspace{4pt}
\byline{Robert McCarthy}{SPEC}%
\byline{Robert Trager}{Oxford AIGI}%
\byline{Sean McGregor}{AVERI}%
\par\vspace{4pt}
\byline{Sraavya Sambara\textsuperscript{**}}{MIT}%
\byline{Thomas Wolf}{Hugging Face}%
\byline{Tyler Tracy}{Redwood Research}%
\par\vspace{4pt}
\byline{Tyna Eloundou}{OpenAI}%
\byline{Wayne Tee}{SASH}%
\byline{Yasmine Frizlen\textsuperscript{**}}{University of Essex}%
\par\vspace{4pt}
\byline{Zarinah Agnew}{Collective Intelligence Project}%
\par\vspace{4pt}
\vspace{7pt}\byline{Jeff Wu\textsuperscript{§}}{AVERI}%
\byline{Michiel A. Bakker\textsuperscript{§}}{MIT}%
\hspace{.326\linewidth}%
\par\vspace{4pt}
\vfill\sffamily
{\color{mist}\hrule height .55pt}\vspace{4pt}\color{muted}
\fontsize{8.95}{11.1}\selectfont\setlength{\parskip}{4pt}
\textbf{\color{pine}Corresponding authors}\quad\href{mailto:catherine.wang@chch.ox.ac.uk}{catherine.wang@chch.ox.ac.uk}\enspace\textperiodcentered\enspace\href{mailto:joshyang@mit.edu}{joshyang@mit.edu}\par
\textbf{\color{pine}* Equal contribution.} Joshua C. Yang and Catherine Ge-Wang led the project, coordinated the collaboration, and were the primary authors of the paper. They are responsible for its content and recommendations.

\textbf{\color{pine}** Writing team.} These authors contributed to the writing and revising of the manuscript.

\textbf{\color{pine}§ Senior authors.} Jeff Wu and Michiel A. Bakker provided intellectual guidance and advised the project throughout its development.

Other authors contributed feedback on the paper’s structure, content and writing, and shaped its ideas through discussions, including at the 1st workshop on automated auditing in Berkeley, CA in September 2026. All authors except the lead and senior authors are listed alphabetically by first name. With the exception of the lead authors, authorship does not imply endorsement of all claims or recommendations in the paper, nor does it imply endorsement by any author’s organization.
\par\endgroup
\endgroup

%% file: sections/summary.tex
\phantomsection\label{summary}\addcontentsline{toc}{section}{Summary}
\markboth{Summary}{}
\begingroup
\setlength{\parindent}{0pt}
\fronttitle{Summary}
\fontsize{10.95}{13.8}\selectfont
\setlength{\parskip}{0pt}
\setlength{\leftskip}{30pt}
\newcommand{\summarypoint}[1]{%
  \ifnum#1>1\relax\par\vspace{6pt}\nointerlineskip\hbox{\hskip30pt\color{mist}\rule{\dimexpr\linewidth-30pt\relax}{.5pt}}\nobreak\vspace{7pt}\nointerlineskip\fi
  \noindent\llap{\makebox[30pt][l]{\smash{\fontsize{17}{18}\selectfont\color{accent}#1}}}\ignorespaces}
\summarypoint{1} \textbf{\color{pine}Independent auditing of frontier AI companies is essential for public accountability as it subjects company practices and safety claims to public scrutiny.} Third-party evaluators now receive pre-deployment access to frontier models. Some independent auditors are also conducting embedded assessments, working on site at frontier AI companies that have committed to providing them with “employee-level access”. California requires large frontier developers to publish and follow their safety frameworks. Illinois will phase in annual independent audits starting in 2028.

\summarypoint{2} \textbf{\color{pine}Automated auditing, in which AI agents conduct audits within scopes and protocols set by human auditors, may be a next step to scaling and supplementing embedded audits.} As organizations delegate more consequential work to AI systems, and frontier AI companies produce new kinds of audit-relevant records at a pace faster than what human auditors can review, some areas of independent auditing may come to depend on the use of AI agents for their investigations. In some cases auditors have already begun delegating evidence processing to AI agents out of necessity.

\summarypoint{3} \textbf{\color{pine}We propose automated auditing as a method to extend and support existing independent auditing rather than replace human auditing.} AI auditors could examine internal records that cannot be reviewed thoroughly by human auditors. This could help prioritize the efforts of embedded human auditors when human capacity is scarce. Additionally, automated auditing could widen independent auditor access without exposing proprietary research or other sensitive information, particularly in low-trust settings. This could allow auditors to investigate claims that aren’t audited today and let more organizations take part in audits. In this paper, we argue that while AI auditors can support and expand embedded audits, they should never be used to replace human auditors. Audits of consequential claims, agenda-setting, and human oversight over the audit should be preserved in automated auditing set-ups.

\summarypoint{4} \textbf{\color{pine}We list five minimum requirements for credible automated auditing: complete, tamper-evident logging; protected access to evidence; reliable AI auditors; reviewable findings; and independence from the audited AI company.} Measures such as attestation, logging requirements, and secure execution environments could help verify the integrity of an automated audit. However, if these requirements are not met, automated auditing could lead to false assurance in incorrect or misleading findings, as well as the sidelining of human auditors.

\summarypoint{5} \textbf{\color{pine}Automated auditing could enable continuous, independent oversight of frontier AI development in the long term.} By allowing ongoing and frequent checks of rapidly evolving AI systems and development practices, automated auditing could open up new possibilities for international coordination, broader democratic participation in shaping AI development, and the mitigation of the concentration of power in a small number of frontier AI companies.

\summarypoint{6} \textbf{\color{pine}Current AI auditors are not reliable and capable enough to be deployed in audits, and should never be deployed before sufficient red-teaming and evaluations.} Further research is needed to assess and improve AI auditors’ ability to investigate accurately, report findings faithfully, withstand adversarial conditions, and support independent review and correction. This includes evaluating behaviors such as misrepresentation and research sabotage in AI auditors, adversarial robustness to prompt injections, and reducing correlated errors and collusion through control and monitoring.

\summarypoint{7} \textbf{\color{pine}We propose bounded pilots and demonstrations as steps toward more highly automated auditing, so that trust can be built into these tools.} Demonstrations and pilots would enable progressive delegation of more investigative work to AI auditors while ensuring the trustworthiness of these tools and keeping humans in control. In this paper, we set out a framework for automated auditing and possible pilot scopes for future work.
\par\endgroup

%% file: sections/01-introduction.tex
\begin{opening}
\section{\headnumber{1}Introduction}\label{introduction}

AI systems are increasingly used for research, development, and organizational decision-making (\href{https://metr.org/blog/2026-11-05-anthropic-ai-rd-acceleration-assessment}{Cunningham et al., 2026}; \href{https://www.anthropic.com/institute/measuring-pace-of-ai-development}{Favaro \& Wright, 2026}). As a result, decision-making in AI development is becoming more concentrated, with fewer people involved. In organizations where AI agents perform substantial amounts of work, understanding what is happening may require examining vast amounts of evidence, much of which contains sensitive information that cannot be freely disclosed. We propose \textbf{automated auditing}, in which AI systems conduct investigations within agreed-upon scopes, as a path to expanding and supporting the future of embedded auditing.

\medskip\begin{center}\begin{minipage}{\linewidth}
\centering\makebox[\linewidth][c]{\includegraphics[width=1.10\linewidth]{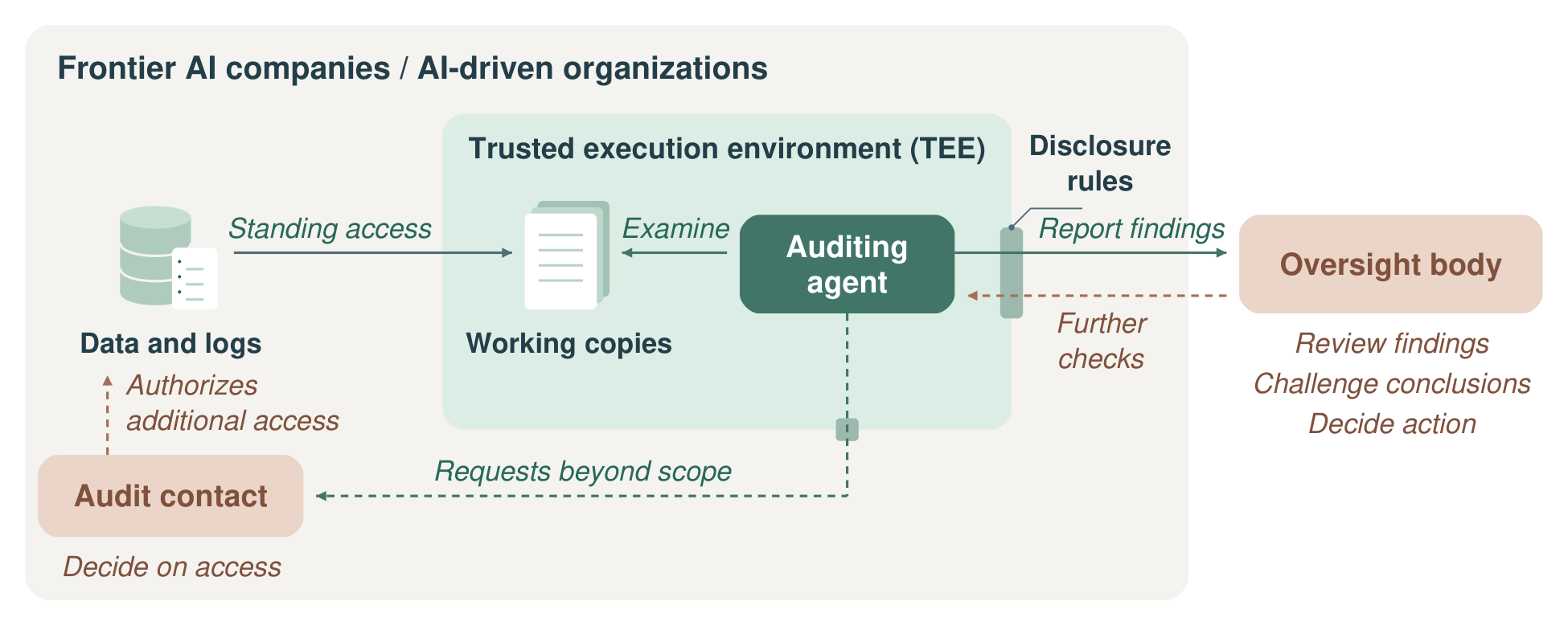}}
\par\medskip\raggedright\figurecaptionfont\phantomsection\label{fig-1}\paperlabel{Figure 1.} A potential set-up for an AI auditor to investigate an organization’s internal records within an agreed scope and release findings under disclosure rules. The oversight body challenges conclusions and decides what action to take.
\end{minipage}\end{center}
\end{opening}

In this paper, we focus on \textbf{frontier AI companies (FAICs)}, though much of the discussion applies to any organization that is rapidly adopting AI. FAICs now increasingly use AI to conduct research, run experiments, and train new models. Because LLM-based agents carry out much of this work, it leaves agentic traces, sequential logs of model reasoning, tool calls and environment outputs that did not exist until very recently.

AI progress at FAICs would have consequential impacts for society in the coming years. Therefore, regulators, customers, and the public need to see that FAICs keep their safety commitments, such as running required evaluations before deploying a model, or that safeguards were sufficiently implemented. The law is moving in the same direction. For instance, California and Illinois have enacted requirements for large frontier developers to publish safety frameworks and follow them. Illinois also phases in independent audits from 2028 (\href{https://leginfo.legislature.ca.gov/faces/billTextClient.xhtml?bill_id=202520260SB53}{California State Legislature, 2025}; \href{https://www.ilga.gov/documents/legislation/PublicActs/104/104-0538.htm}{Illinois General Assembly, 2026}, Section 10(d)). These audits will need methods that can keep up with the speed of AI development. FAICs have themselves expressed support for more external scrutiny, including independent evaluators embedded inside their organizations (\href{https://openai.com/index/priorities-principles-third-party-assessments/}{Ahmad, 2026}; \href{https://darioamodei.com/post/we-must-pace-the-frontier}{Amodei, 2026}; \href{https://www.anthropic.com/news/an-update-on-independent-evaluators}{Anthropic, 2026a}), and proposals for the public to help set the pace of frontier AI (\href{https://www.noemamag.com/let-the-people-decide-the-pace-of-frontier-ai/}{Landemore \& Tang, 2026}) depend on independent evidence of what FAICs are actually doing.

\textbf{The growing scale and complexity of auditing AI research and development calls for scalable and reliable AI auditing.} Human auditors traditionally draw on interactions with staff to understand what happened inside an organization. However, as AI agents take on more research and technical tasks, staff accounts may provide an incomplete or biased view of these activities. Anthropic, for example, reports that by its own prototype measure, Claude “leads” 26\% of its AI R\&D work as of August 2026, increasing from under 1\% in February (\href{https://www.anthropic.com/institute/measuring-pace-of-ai-development}{Favaro \& Wright, 2026}). In this case, relevant auditing evidence may span large volumes of agent transcripts, tool calls, code changes, experiment records, and compute logs. These records are becoming too extensive for human auditors to review manually within the timeframe allowed (\href{https://metr.org/blog/2026-08-26-openai-hugging-face-incident-investigation/}{Greenblatt et al., 2026}). Based on public reporting from OpenAI and Anthropic, \href{https://arxiv.org/abs/2611.30711}{Pistillo et al. (2026)} estimate that less than 0.01\% of internal agent activity reaches dedicated human safety review, with most such review delegated to AI monitors.

\textbf{As AI conducts a growing share of the auditing itself, its reliability as an auditor becomes an AI safety research problem.} Several lines of work already address parts of it, including monitoring agent trajectories and reasoning (\href{https://proceedings.mlr.press/v235/greenblatt24a.html}{Greenblatt et al., 2024}; \href{https://arxiv.org/abs/2507.11473v2}{Korbak et al., 2025}), checking behavior against written specifications (\href{https://openreview.net/forum?id=VzLIQ3Lqm9}{Ahmed et al., 2026}), testing agents for sabotage and deception (\href{https://arxiv.org/abs/2509.15541v1}{Schoen et al., 2025}), and building agents that investigate other models (\href{https://alignment.anthropic.com/2025/automated-auditing/}{Bricken et al., 2025}). Automated auditing brings these together and applies them to whole organizations, with the evidence and independence an external audit requires. In this context, we already see that auditors are turning to such agents, out of necessity, as the example below shows.

\begin{auditexample}{AI-assisted incident investigation during the OpenAI-Hugging Face incident and the challenge of verifying it.}
Reflecting on the METR--Redwood investigation of the OpenAI-Hugging Face incident, embedded auditors such as Ajeya Cotra at METR described both the necessity of AI assistance and the difficulty of verifying the correctness of results:

\smallskip
“\textbf{\emph{There was no way we could have arrived at the understanding we did without relying on GPT-5.6 Sol to read and analyze all these transcripts for us.}} \emph{We were so reliant on it that if hypothetically it were just trying not to surface the most concerning stuff to us, it would have been very hard for us to tell. Our methodology was completely not robust to that.}”

\smallskip
Cotra, interviewed on the Dwarkesh Podcast (\href{https://www.dwarkesh.com/p/ajeya-cotra}{Patel, 2026})
\end{auditexample}

AI agents are still unreliable and could introduce new problems into embedded auditing, such as missing or misreading evidence or framing a weak conclusion such that it seems sufficiently supported by evidence (\hyperref[risks-and-failure-modes-of-automated-auditing]{Section 4.4}). As the example shows, investigators may also be unable to tell whether an agent has withheld what it found. We therefore propose a research agenda to evaluate the reliability, capability, and robustness of an AI auditor (\hyperref[reliable-ai-auditors]{Section 3.3}). We also argue that in automated audits, human auditors must always preserve oversight and develop methodologies to review AI-assisted findings (\hyperref[reviewable-findings]{Section 3.4}).

\textbf{Independent auditing of FAICs also remains limited.} For example, the METR--Redwood investigation of the OpenAI-Hugging Face incident involved six days of on-site work under agreed access and disclosure terms (\href{https://metr.org/blog/2026-08-26-openai-hugging-face-incident-investigation/}{Greenblatt et al., 2026}). Investigations of this scale would be strengthened by a legally defined scope, deeper access over longer periods, and a larger body of qualified auditors. Automated auditing could help expand and support embedded auditor access and allow for more audits in the future. As AI progress speeds up and policy calling for audits is implemented, automated auditing can scale embedded audits with more auditing capacity and more ambitious claims.

\Needspace{4\baselineskip}
\textbf{Automated auditing set-ups could allow for FAICs to engage in audits that provide evidence about important safety claims even under low-trust conditions, and could allow for more thorough and future-proof independent audits.} An AI auditor could examine sensitive records inside a protected execution environment and release findings and supporting evidence only under agreed disclosure and redaction rules. In fact, Anthropic has already created a first-party system called Clio to do something similar internally. With Clio, a model reads users' conversations and Anthropic employees only see aggregated summaries that have been screened for privacy (\href{https://arxiv.org/abs/2412.13678v1}{Tamkin et al., 2024}). Both parties could verify the software responsible for enforcing these guarantees before any sensitive information is provided (\hyperref[confidentiality-safeguards]{Section 3.2.2}). In such settings, automated auditing helps to serve as a coordination mechanism whereby rival labs or states can verify mutual safety commitments without exposing proprietary research.

\textbf{Beyond scaling individual investigations, automated auditing could allow for independent auditing to occur more frequently and continuously.} Automated auditing could be adapted such that it occurs at periodic intervals, or is automatically triggered by specific events, such as agent swarm incidents or model releases for timely investigation. Given the rapid progress in AI models and AI R\&D, the window for a meaningful audit may soon be only a matter of weeks. Short turnarounds make it much harder for traditional periodic audits to produce meaningful results. By the time a human-led embedded audit concludes, the technical systems examined may have changed. Continuous auditing could also allow for stronger checks on concentrated power within FAICs than occasional audits for narrow claims. By automating evidence review and allowing multiple auditors to use the same secure infrastructure, it could reduce auditing costs, including the negotiation and compliance overhead that privileged-access arrangements carry today (\href{https://transluce.org/embedded-evaluations}{Steinhardt, 2026}), and enable broader, more participatory independent oversight as illustrated in the following example.

\begin{auditexample}{Public AI accountability loop}
Automated auditing could support a continuous feedback loop between a publicly developed AI constitution (\href{https://doi.org/10.1145/3630106.3658979}{Huang et al., 2024}) and AI development. The constitution would set out commitments for AI safety and mandates for AI development pipelines. Since AI evaluations alone cannot reveal much about an AI model’s training process, an AI auditor could be used to check training configurations, data, and internal approvals. The findings could go to the body that drafted the constitution, and public review could help inform updates to the constitution, advancing goals such as safety, accountability, and pluralistic alignment.
\end{auditexample}

In this paper, \textbf{automated auditing} refers to any approach in which AI supports or conducts audits. We refer to the AI models conducting automated audits as AI auditors. Automated auditing ranges from \textbf{human--AI auditing}, in which humans and AI share the investigative work, to \textbf{supervised automated auditing}, in which AI auditors direct an audit within agreed scopes under human supervision. In both, humans keep the authority to set scopes, challenge findings, and decide what action to take. Human--AI auditing is already in use, as the METR--Redwood investigation shows. \textbf{We see human--AI auditing as the realistic next step for embedded auditing and the path toward automated auditing.} \hyperref[a-framework-for-automated-auditing]{Section 2} sets out how these arrangements vary, and \hyperref[towards-practical-automated-auditing]{Section 4} explores how they could work in practice.

In \hyperref[tab-1]{Table 1} below, we detail the different auditing arrangements relevant to our research agenda.

\begin{table*}[!tbp]
\fontsize{9.7}{11.6}\selectfont\setlength{\tabcolsep}{5pt}\arrayrulecolor{ink}
\phantomsection\label{tab-1}\tabletitle{1}{Example auditing arrangements evaluated across levels of human engagement, access to records, and the level of direction the AI auditor has over the investigation. “Partial” denotes a limited or shared role, or access to some confidential records. We do not think that current AIs are sufficiently capable and aligned to carry out fully automated audits without human supervision.}
\begin{tabular}{@{}
  >{\raggedright\arraybackslash}p{(\linewidth - 6\tabcolsep) * \real{0.445}}
  >{\raggedright\arraybackslash}p{(\linewidth - 6\tabcolsep) * \real{0.177}}
  >{\raggedright\arraybackslash}p{(\linewidth - 6\tabcolsep) * \real{0.202}}
  >{\raggedright\arraybackslash}p{(\linewidth - 6\tabcolsep) * \real{0.176}}@{}}
\toprule \paperlabel{Auditing arrangement}
 & 
\paperlabel{Human leads investigation}
 & 
\paperlabel{AI accesses confidential records}
 & 
\paperlabel{AI leads inquiry} \\
\midrule
\par \textbf{Human-only auditing}\par Humans examine logs, transcripts and documents
 & 
\cellcolor{pine!14}\textbf{Yes}
 & 
No
 & 
No \\
\addlinespace[5pt] \textbf{Human auditing with AI tooling}\par A human leads the audit, while AI tools summarize transcripts, search logs and classify collected evidence
 & 
\cellcolor{pine!14}\textbf{Yes}
 & 
No
 & 
\cellcolor{pine!6}Partial \\
\addlinespace[5pt] \textbf{AI-mediated auditing}\par AI examines records the human auditor cannot directly access, answers human-scoped questions and redacts or summarizes findings
 & 
\cellcolor{pine!14}\textbf{Yes}
 & 
\cellcolor{pine!6}Partial
 & 
\cellcolor{pine!6}Partial \\
\addlinespace[5pt] \textbf{Supervised autonomous auditing}\par AI chooses follow-ups within an agreed scope and protocol, while a human monitors, checks and can redirect or halt the audit
 & 
\cellcolor{pine!6}Partial
 & 
\cellcolor{pine!14}\textbf{Yes}
 & 
\cellcolor{pine!6}Partial \\
\addlinespace[5pt] AI whistleblowing\par AI monitors ongoing activity and flags suspected breaches of a set standard.
 & 
No
 & 
\cellcolor{pine!14}\textbf{Yes}
 & 
N/A \\
\bottomrule
\end{tabular}
\end{table*}

\Needspace{9\baselineskip}
\begingroup\rightskip=0pt plus 1.5em\relax
\textbf{Automated auditing is not a substitute for a larger and better-resourced auditing ecosystem.} It works within that ecosystem, where laws and regulators decide what is audited and what auditors may see. Automated auditing should never be used to replace the access of human auditors. Instead, we recommend that AI auditors be tasked with summarizing transcripts and investigating narrow claims with clearly defined criteria. Human auditors should remain in control of setting investigative directions, audits of highly consequential claims, and piecing together arguments and evidence. Human auditors should remain accountable for the result.\par\endgroup

\Needspace{4.5\baselineskip}
In this paper, we lay out a research agenda for developing and evaluating AI auditors. We examine the evidence and authority they would need to conduct meaningful investigations, and the technical and institutional arrangements needed to make their findings independently verifiable while protecting confidentiality. We identify five requirements: (1) \textbf{complete, tamper-evident logging}; (2) \textbf{protected access to evidence}; (3) \textbf{reliable AI auditors}; (4) \textbf{reviewable findings}; and (5) \textbf{auditor independence from the FAIC}. We also discuss potential failure modes of automated auditing, such as auditing activity with incomplete records and the risk of false assurance (\hyperref[risks-and-failure-modes-of-automated-auditing]{Section 4.4}). Our goal is to make independent auditing both scalable and compatible with increased AI-enabled AI R\&D uplift and different trust conditions. As increasingly powerful organizations delegate more work and decisions to AI systems, independent auditing could become essential to ensuring that their activities remain open to scrutiny and that their growing power is subject to meaningful checks and accountability.

\begin{figure*}[!hbp]
\centering\includegraphics[width=\linewidth]{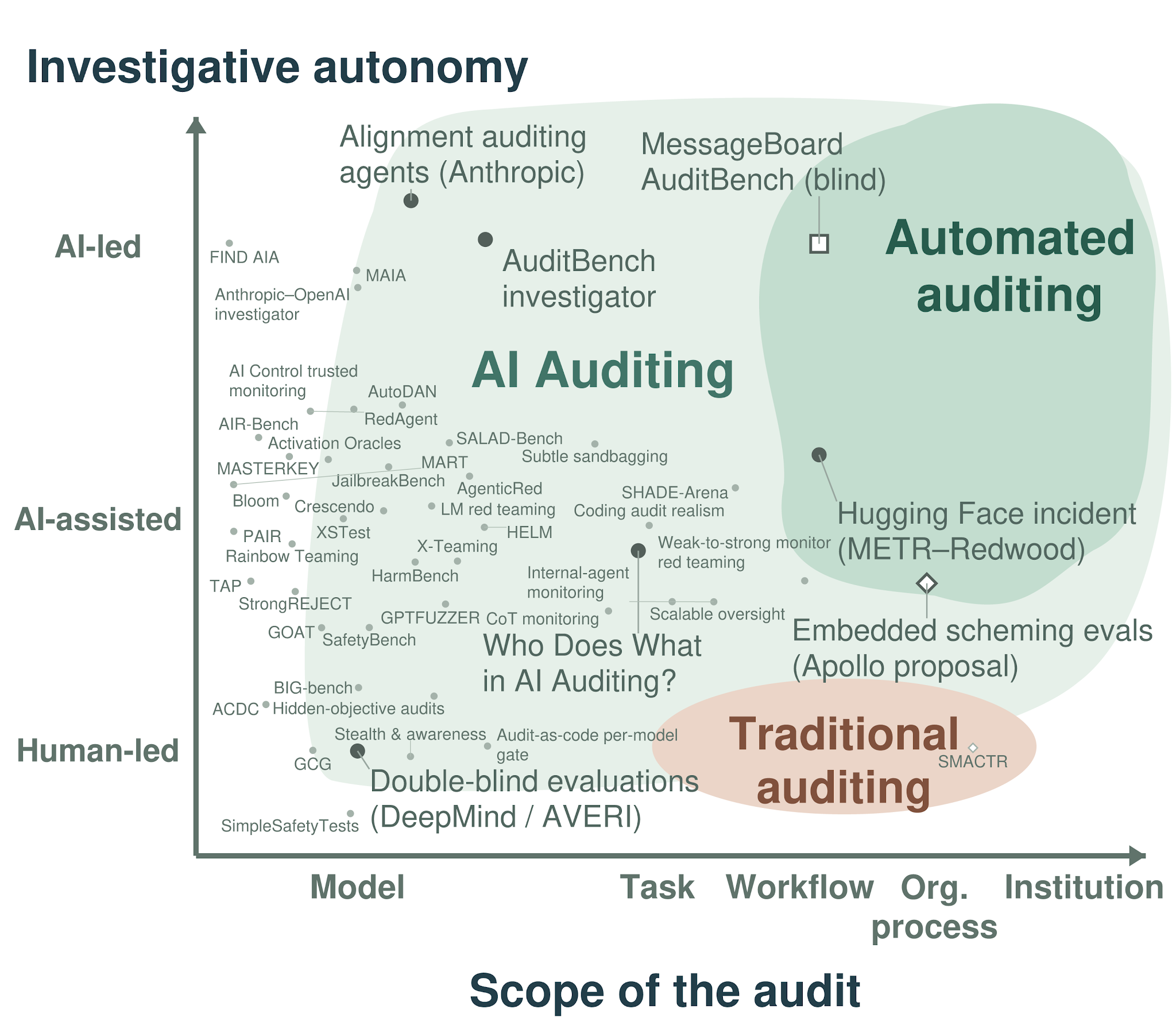}
\par\medskip\raggedright\figurecaptionfont\phantomsection\label{fig-2}\paperlabel{Figure 2.} Audit scope and investigative autonomy. The horizontal axis corresponds to audit scope (\hyperref[audit-scope]{Section 2.1}) and the vertical axis corresponds to the level of investigative autonomy during the audit (\hyperref[investigative-autonomy]{Section 2.3}). We use highlighted regions to distinguish between traditional auditing, auditing of FAICs and AIs, and automated auditing. There is little research in the area of automated auditing. Sources for this figure are located in \hyperref[sec-E]{Appendix E}.
\end{figure*}

\Needspace{12\baselineskip}
Our proposal builds on work on independent AI auditing (\href{https://www.apolloresearch.ai/blog/principles-for-embedded-evaluations}{Apollo Research, 2026b}, \href{https://www.apolloresearch.ai/blog/towards-embedded-evaluations-for-scheming-propensities}{2026c}; \href{https://arxiv.org/abs/2601.11699v4}{Brundage et al., 2026}), confidential investigations (\href{https://www.forethought.org/research/design-sketches-defense-favoured-coordination-tech}{Cotton-Barratt et al., 2026}; \href{https://arxiv.org/abs/2012.08347v2}{Trask et al., 2020}), AI agents that perform investigative tasks (\href{https://alignment.anthropic.com/2025/automated-auditing/}{Bricken et al., 2025}; \href{https://arxiv.org/abs/2602.22755v4}{Sheshadri et al., 2026}), and automated checks of whether models follow their developers’ published specifications (\href{https://openreview.net/forum?id=VzLIQ3Lqm9}{Ahmed et al., 2026}). Our research agenda primarily covers how AI auditors could conduct more of the investigation within arrangements that provide protected access to evidence and independent review of findings. \hyperref[fig-2]{Figure 2} explores related work by scope (\hyperref[audit-scope]{Section 2.1}) and investigative autonomy (\hyperref[investigative-autonomy]{Section 2.3}). Existing work mainly investigates situations in which AI tools assist human auditors or lead narrow, model-level investigations. We discuss existing work in more detail in \hyperref[sec-D]{Appendix D}.

%% file: sections/02-framework.tex
\section{\headnumber{2}A framework for automated~auditing}\label{a-framework-for-automated-auditing}

This section sets out the terminology and framework used to describe automated audits in this paper. We distinguish between audit objectives, audit scopes, and audit claims, then discuss different ways in which an AI auditor could direct an audit, as well as protocols for evidence access and disclosure.

\subsection{\headnumber{2.1}Audit scope}\label{audit-scope}

An \emph{audit objective} is a central, broad question relevant to an FAIC’s commitments or safety case that an independent auditor is interested in investigating, such as whether an FAIC's monitoring was adequate to detect a recent incident. \emph{Audit claims} are specific propositions that can be checked against evidence, such as “every agent session on the affected cluster was reviewed by a chain-of-thought monitor” or “monitor alerts were escalated to the safety team within 24 hours.” The confirmation and evidence for a cluster of audit claims could help support an answer to an audit objective. Based on the audit objective and audit claims, an independent auditor and an FAIC can agree on an \emph{audit scope}, which is the set of evidence and claims that are accessible and approved during the audit. During an automated audit, the AI auditor should access evidence within the agreed scope and disclose information only under the agreed disclosure rules.

\subsection{\headnumber{2.2}Categories of auditable claims}\label{categories-of-auditable-claims}

An FAIC’s public commitments and safety cases help define what an automated audit would examine. Safety cases connect safety claims to supporting evidence and make the assumptions behind those claims explicit (\href{https://arxiv.org/abs/2410.21572v1}{Buhl et al., 2024}; \href{https://arxiv.org/abs/2403.10462v2}{Clymer et al., 2024}). For early pilots, we propose three categories for auditable claims and scopes: public commitments, safeguards and alignment, and incidents and response.

\textbf{Public commitments.} Has the FAIC fulfilled its public commitments? For example, were the reported evaluations run on models before deployment, and were frontier models above a specified capability threshold subject to additional safeguards? These claims are especially relevant if an FAIC has already publicly defined internal policies or commitments, such as in a risk report or model card (e.g., \href{https://deploymentsafety.openai.com/gpt-6-astra/cot-only-monitor-scope}{OpenAI, 2026}), since these commitments often feed into the FAIC’s safety cases. In these cases, an independent auditor can check for audit claims within risk reports or model cards, and whether internal records are consistent with these claims. Since FAICs differ in how much they publicly commit to, these claims could also be checked against a common baseline (\hyperref[risks-and-failure-modes-of-automated-auditing]{Section 4.4}).

\textbf{Safeguards and alignment.} Has the FAIC used appropriate safeguards and alignment techniques? For example, verifying whether a deployment met the FAIC’s approval requirements, or verifying transcript coverage for online monitors, agent workflows, and false positive rates. These claims may be narrower than the public commitments of an FAIC, and may be used to support general claims of whether an FAIC has implemented appropriate safety techniques.

\textbf{Incidents and response.} What happened internally during an incident, and what was the FAIC’s internal response? These claims arise after a safety incident, such as a loss-of-control event in which an AI agent acts outside its authorization, a failed safeguard, or misuse of a model. The audit objective would be to fully and accurately verify reconstructions of the incident. The auditor would also check whether the FAIC’s response and actions were adequate following an incident.

The example below shows an incident response audit, and we further elaborate on audit claims in \hyperref[sec-A-2]{Appendix A.2}.

\begin{auditexample}{Was the incident reported on time?}
California’s SB 53 generally requires frontier developers to report critical safety incidents to the state’s Office of Emergency Services within 15 days of discovery; incidents posing an imminent risk of death or serious physical injury require disclosure to an appropriate authority within 24 hours (\href{https://leginfo.legislature.ca.gov/faces/billTextClient.xhtml?bill_id=202520260SB53}{California State Legislature, 2025}, § 22757.13(c)). This includes instances where a frontier model uses deceptive techniques against its developer to subvert controls or monitoring by that developer outside the context of an evaluation that was designed to elicit this specific behavior, if it happens in a way that demonstrates materially increased catastrophic risk (\href{https://leginfo.legislature.ca.gov/faces/billTextClient.xhtml?bill_id=202520260SB53}{California State Legislature, 2025}, § 22757.11(d)(4)). Suppose that in March, an FAIC’s internal coding agent labels a frontier model’s weight transfer as a routine backup to get past an access control, copying restricted model weights to an external, unapproved server. The company discloses the incident and releases an incident report in early May and says staff discovered the problem at the end of April.

An AI auditor is asked to check that the FAIC’s account of the incident is accurate. It traces the agent’s activity through the logs, finds the monitor alert the transfer triggered, and checks tickets and internal messages to corroborate the claim. The records show that the alert reached the safety team in March and that an engineer opened it the same week. The AI auditor reports this timeline with the evidence behind it, without exposing unrelated records.
\end{auditexample}

Incident audits are likely to be the most demanding of the three categories, since relevant evidence would span agents, tools, models, infrastructure, communications and human decisions, and it is rarely complete.

\subsection{\headnumber{2.3}Investigative autonomy}\label{investigative-autonomy}

Investigative autonomy is how much the AI auditor directs the inquiry, from running checks a human auditor chooses to deciding which evidence to examine and which leads to follow. \hyperref[tab-1]{Table 1} sets out a range of arrangements, from human-only auditing, to human--AI auditing, to automated auditing. Autonomy varies independently of scope, since an AI auditor might direct a narrow inquiry and report to a human auditor who directs a broader one. We see human--AI auditing as a practical starting point for automated auditing, since it provides a way to pilot AI auditors while keeping humans in the loop and allowing humans to determine the broad investigative direction (\hyperref[humanai-hybrid-auditing]{Section 4.1}).

\subsection{\headnumber{2.4}Access and disclosure}\label{access-and-disclosure}

We discuss access, the evidence an auditor can examine, and disclosure, what information is given to external reviewers in the audit findings. Financial auditors see confidential client information but generally may not disclose it without consent, subject to specified exceptions (\href{https://mn.gov/boa/assets/AICPA\%20Code\%20of\%20Professional\%20Conduct_tcm1233-764395.pdf}{American Institute of Certified Public Accountants [AICPA], 2026}, ET 1.700.001), and AI evaluators have examined non-public model information under non-disclosure agreements, with the developer reviewing publications for confidentiality (\href{https://metr.org/evaluations/gpt-5-report/}{METR, 2025}). Apollo Research’s \mbox{November 2026} pilot with OpenAI extends this approach to embedded evaluation across training, evaluations and internal deployment, with scoped access to internal evidence. The agreement allows Apollo to publish its verdicts and explain restrictions on access and disclosure, although supporting evidence may remain confidential (\href{https://www.apolloresearch.ai/blog/pilot-towards-embedded-evaluations}{Apollo Research, 2026a}).

An AI auditor could add technical protections to the contractual obligations for confidentiality, since it can be given broad access while its outputs follow agreed redaction rules and its working state is cleared after the investigation. For example, it might check a deployment approval against internal sign-off records, and report only whether the approval followed the required process. This lets an audit draw trusted signals from information, especially sensitive information in cases where legal and physical access for human auditors is impossible to obtain. However, since a human reviewer must rely on the AI auditor's account of confidential evidence, automated audits need methodologies to challenge findings, request further checks, and see conflicting evidence. We see this as a key bottleneck to deploying automated auditing for confidential access. Additionally, confidentiality should only widen and never replace human auditor access.

%% file: sections/03-requirements.tex
\section{\headnumber{3}Minimum requirements for credible automated auditing}\label{minimum-requirements-for-credible-automated-auditing}

\begin{figure*}[!htp]
\centering\makebox[\linewidth][c]{\includegraphics[width=1.10\linewidth]{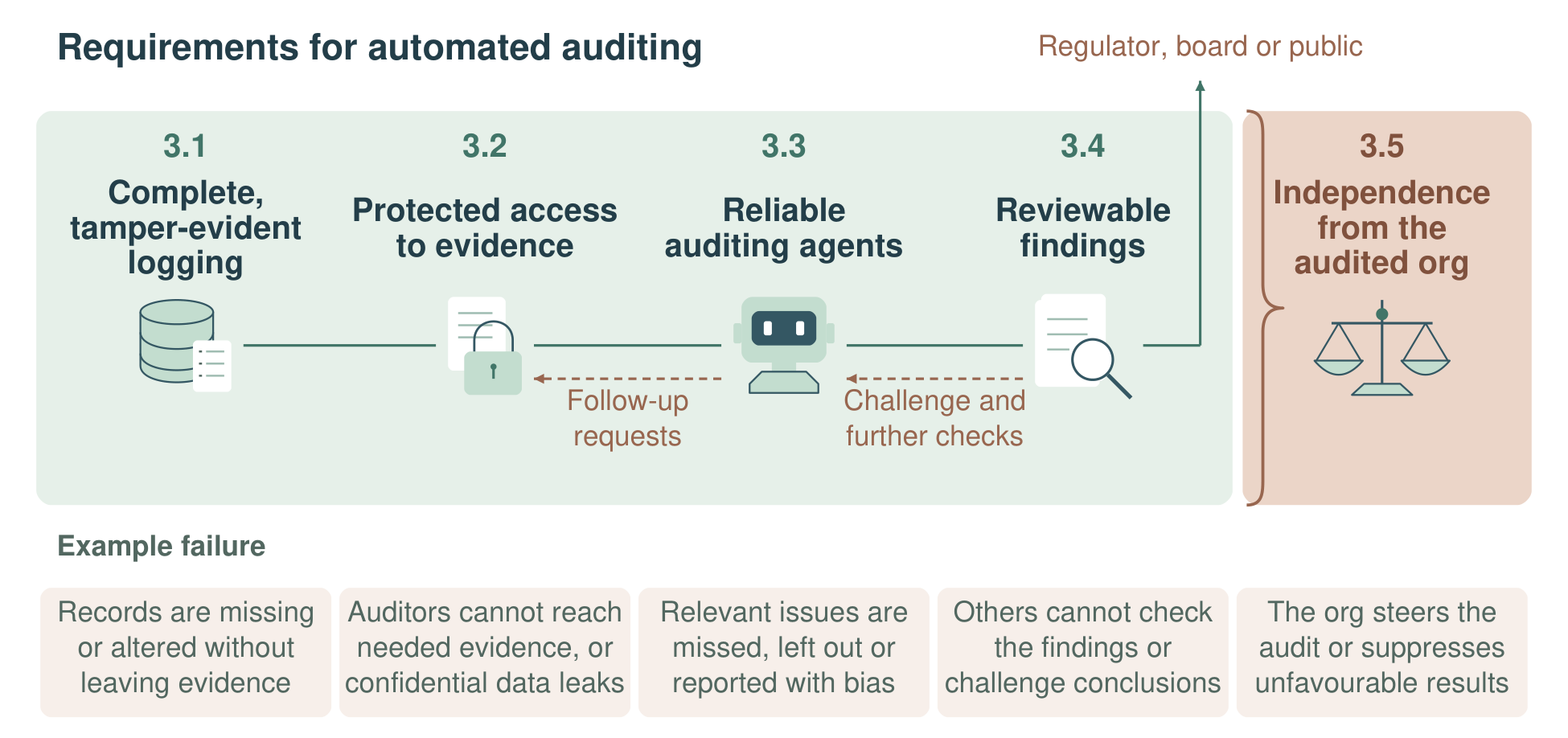}}
\par\medskip\raggedright\figurecaptionfont\phantomsection\label{fig-3}\paperlabel{Figure 3.} Minimum requirements for credible automated auditing and potential failure modes at each stage.
\end{figure*}

We set out five minimum requirements for automated audit pilots: complete, tamper-evident logging; protected access to evidence; reliable AI auditors; reviewable findings; and independence from the audited FAIC (\hyperref[fig-3]{Figure~3}). We treat the question of what agreements and lab commitments lead to the auditing arrangement as out of scope for this paper.

\subsection{\headnumber{3.1}Complete, tamper-evident logging}\label{complete-tamper-evident-logging}

The records available to an AI auditor should cover the activities, systems and period under examination, and it should be possible to detect any change made to them after the fact.

\subsubsection{\headnumber{3.1.1}Scope of logging}\label{scope-of-logging}

We consider two kinds of records that auditors can draw from during automated audits, technical records and organizational records. Technical records are necessary for almost all audit claims, whereas organizational records help verify and provide context to the audit. We propose that complete technical records must be available during all audits, and that organizational records should be provided to auditors depending on trust and audit claim.

\textbf{Technical records.} In an organization where AI agents conduct much of the research and engineering work, we expect access to verifiably complete technical records to provide enough evidence for most audit claims. FAICs are not currently mandated to retain these records, so we discuss the retention of records in \hyperref[retention-and-custody]{Section 3.1.3}.

Examples of technical records:

\begin{itemize}

\item \emph{Model activity logs:} all interactions between staff or agents and the models for internal use, with inputs, outputs, tool calls and their results, and context. These logs should be linked so an AI auditor can trace an agent task end to end. Since storing every interaction carries certain legal risks, we suggest that logging could start with internally deployed models above a defined capability threshold\footnote{Anthropic already commits to ``comprehensively gather, centralize, and maintain logs'' for models that reach the AI R\&D threshold (\href{https://www-cdn.anthropic.com/files/4zrzovbb/website/0bacdc8440ea96e62a8766d99ebe1d4eea6d5f3a.pdf}{Anthropic, 2026b}, pp. 8--9).}.

\item \emph{Compute records:} all jobs being run on compute, the hardware being used, the amount of compute used, and the model being run (\href{https://secretloyalties.com/}{Banerjee et al., 2026}).

\item {\rightskip=0pt plus .65em\relax \emph{Code, training, evaluation and deployment records:} repository history, training data manifests, evaluation runs and results, and deployment configurations, including system prompts, code changes, training data, and pre-deployment testing records. Checkpoint identifiers, such as cryptographic hashes, can link the evaluated model to the deployed one without the weights leaving the FAIC.\par}

\end{itemize}

\textbf{Organizational records.} These records are more readily available within FAICs, and can help supplement the technical records and provide more insight into internal decision-making processes. However, since some organizational records can be altered, we consider these to be helpful records during high-trust audits.

Examples of organizational records:

\begin{itemize}

\item \textbf{Decisions:} tickets, approvals and sign-offs, exceptions, and reasons provided for any changes and decisions.

\item \textbf{Communications:} internal messages, meeting records and internal guidelines that give context for certain actions. Due to the risk of surveillance in private workspaces, we suggest that these could be confined to designated public communications channels for development and safety decisions (\hyperref[risks-and-failure-modes-of-automated-auditing]{Section 4.4}).

\item \textbf{AI usage:} where, how and when AI agents have been used for decision and communication, as well as their records.

\end{itemize}

While we mainly consider records that are currently being produced, contain information relevant to audits, and can be retained and verified at a reasonable cost, other records could also help verify the accuracy and completeness of an audit. For example, future AI audits can use logs from cloud providers and other third parties to verify the completeness of the FAIC's provided records (\hyperref[verifying-log-correctness]{Section 3.1.2}).

\subsubsection{\headnumber{3.1.2}Verifying log correctness}\label{verifying-log-correctness}

A log is correct if it is complete, accurate and untampered (\hyperref[sec-B]{Appendix B}).\footnote{Appendix B refers to the audited party as the inference operator, meaning whoever runs the model. Inside an FAIC the same organization runs the model and operates the agents, which is the case this section addresses.} We consider points at which log correctness can fail or be tampered with: when activity is captured, while records are stored within the FAIC, and when records are handed to the auditor. Using verification methods, we propose some ways an FAIC or auditor could get closer to a correct log. However, full verification of log correctness remains a central difficulty for automated auditing (\hyperref[logging-and-evidence]{Section 5.1}), particularly in low-trust environments.

\textbf{Complete capture.} Activity within FAICs can avoid being logged, faulty or sabotaged code can misrepresent or omit certain actions, or a logging protocol can leave out records that are needed for an audit (\hyperref[sec-B]{Appendix B}, types 1, 2 and 6). We propose measures that mitigate these failure modes, either by preventing any activity from not being logged, or by providing the auditor with a second source to verify the completeness of logs:

\begin{itemize}

\item \emph{Logging gateway:} all internal model access runs through one gateway with no unlogged endpoints, with each record containing information about the session and the authenticated user or agent (\href{https://secretloyalties.com/}{Banerjee et al., 2026}).

\item \emph{Fail-closed logging:} stopping internal model access while logging is unavailable during certain time periods, with reports provided by the FAIC on what share of model use the gateway captures. Since halting inference across an organization is an undesirable consequence for FAICs, we suggest that fail-closed logging could be scoped to a narrow high-stakes class of activity.

\item \emph{Security of logs:} implementing safeguards such that agents and employees cannot modify the logging code or configuration.

\item \emph{Regular logging tests:} implementing regular tests for logging, where an auditor or a supporting FAIC employee runs known actions, such as planted test queries, checking whether those actions appear in the logs.

\item \emph{Independent records:} providing the auditor with independent records to verify the completeness of logs, such as a compute schedule and weight-loading records, power meters, deployment inventories or cloud provider records. We think weight-loading records are especially useful, since they can document all instances in which any model was loaded, regardless of whether its use was logged. However, these independent records may not be able to paint a complete picture or reveal every single instance of logging failures.

\end{itemize}

\textbf{Tamper-evident storage. When} logs are stored, we propose measures to ensure that any changes are recorded:

\begin{itemize}

\item \emph{Write-once-read-many (WORM) storage:} keeping records locked in storage, such that they cannot be overwritten or deleted during the retention period. Since write-once storage is already offered by some cloud object storage services, we expect this to be feasible for FAICs.

\item \emph{Cryptographic commitment schemes:} by using hash chains and Merkle-tree structures, any changes to committed records can be detected and traced (\href{https://www.usenix.org/legacy/events/sec09/tech/full_papers/crosby.pdf}{Crosby \& Wallach, 2009}; \href{https://www.schneier.com/wp-content/uploads/2016/02/paper-auditlogs.pdf}{Schneier \& Kelsey, 1999}).

\item \emph{One-way links:} implementing a data diode that lets records flow to storage but physically blocks any connection back.

\item \emph{Signing at write time: implementing} practices such that each record or batch carries a signature from a key held in a hardware security module, which establishes which key produced it.

\end{itemize}

\textbf{Completeness during handover.} Even if a log is complete and untampered, auditors may still only be given access to a subset of all relevant records during the handover of the logs.

\begin{itemize}

\item \emph{Checkpoint matching:} the auditor checks the provided records against a given list of checkpoints, such as hashes.

\item \emph{Direct query access:} operating within a pre-agreed scope and audit protocol, the AI auditor is given access to a lab’s internal query system and reads logs provided by the query system, instead of receiving logs from the lab (\href{https://github.com/OpenMined/PySyft/blob/282642b5eba64f38398db0fb5cc1818c3ca79832/docs/workflow.md}{OpenMined, n.d.}).

\end{itemize}

\subsubsection{\headnumber{3.1.3}Retention and custody}\label{retention-and-custody}

We propose that even in the absence of an active investigation, FAICs should retain logs concerning important and safety-relevant activities, produced by models above a certain capability threshold, and produced within a relevant time period for log completeness in future embedded audits. Once an audit is scheduled, all relevant logs should be retained until all relevant audits are completed, and routine deletion should be paused.

\subsection{\headnumber{3.2}Protected access to evidence}\label{protected-access-to-evidence}

\subsubsection{\headnumber{3.2.1}Scope of access}\label{scope-of-access}

The level of access an auditor requires will vary depending on the audit claim. For example, auditing whether a deployed model matches the model being evaluated requires model artifacts, deployment records, or statistical tests on the served model’s outputs (\href{https://proceedings.iclr.cc/paper_files/paper/2025/hash/d73234a13815fc1f9779dd17d89be9b4-Abstract-Conference.html}{Gao et al., 2025}). Where the model is served from a protected environment, attestation can also report a hash of the weights it loaded, to be matched against the hash recorded when the model was evaluated. Aside from the technical and organizational records mentioned in \hyperref[scope-of-logging]{Section 3.1.1}, an auditor may require white-box access to certain models (\href{https://doi.org/10.1145/3630106.3659037}{Casper et al., 2024}), or access to lab query systems that employees do not normally have access to.

Before an audit begins, the auditor and FAIC should agree on the records and systems in scope; actions that the AI auditor may take, such as running searches, analysis code or new tests, and requesting further records; as well as limits on evidence and actions that would need human approval, such as requesting more records.

The AI auditor should naturally be allowed to pursue different routes of investigation within the audit scope. However, if the AI auditor requires more information, access to a different set of records, or determines there is a need to extend or expand the investigation beyond the audit scope, this should be escalated to both the auditor and the FAIC. Although this is out of scope for this paper, designing an escalation protocol for refusals and follow-ups would be integral for protecting auditor access.

\Needspace{6\baselineskip}
\subsubsection{\headnumber{3.2.2}Confidentiality safeguards}\label{confidentiality-safeguards}

In automated audits, an AI auditor can access restricted records and carry out an investigation without revealing confidential information to the human auditor. This is particularly useful in situations in which there are meaningful barriers to human access, such as when carrying out similar audits in competing FAICs or states. As shown in \hyperref[fig-1]{Figure 1}, one way to ensure confidential access is for the FAIC to load in-scope records into a protected environment, such as a trusted execution environment (TEE), and for the AI auditor to work inside that environment, and for its outputs to be monitored and redacted. Then, the human auditors review the redacted output and any surfaced, non-confidential records, and decide the most appropriate next step depending on the results of the audit. In the following, we discuss the execution environment, the disclosure rules, and the arrangements for deletion that contribute to confidential access (\hyperref[tab-2]{Table~2}). We recommend that human auditors maintain the ability to access and check these confidential records during pilots, except in low-trust, adversarial situations such as auditing rival FAICs and states.

\textbf{Execution environment.} The execution environment ensures that neither the FAIC nor the human auditor is able to subvert the goals of the audit, such as by tampering with the AI auditor’s inputs or copying records from the confidential audit.

One solution is to use TEEs during automated audits, which are designed to isolate running code and data from the machine’s administrators. Remote attestation provides evidence about the execution environment that an outside party can verify (\href{https://doi.org/10.17487/RFC9334}{Birkholz et al., 2023}), and a custodian could release records or decryption keys only after verifying that evidence. Both the FAIC and the auditor could verify that the environment runs the agreed software, including the mechanism responsible for disclosure and deletion. The AI auditor’s model would run inside the TEE, and would need GPUs that support confidential computing, and either open-weight models or a provider willing to serve its model inside the enclave, which also lets the provider keep its weights private. A model-evaluation version of this arrangement has been piloted, with a proprietary model run in an enclave on evaluator prompts its developer could not see (\href{https://deepmind.google/blog/piloting-the-worlds-first-double-blind-ai-evaluations/}{Isaac et al., 2026}). Additionally, TEEs can be susceptible to side-channel attacks, which can be mitigated by controlling physical access to the chips. Another solution would be to use FAIC-controlled infrastructure with outbound traffic blocked (\href{https://www.apolloresearch.ai/blog/towards-embedded-evaluations-for-scheming-propensities}{Apollo Research, 2026c}). In this higher-trust scenario, egress controls can restrict records from leaving, but the FAIC could still tamper with the AI auditor or what it sees.

\textbf{Disclosure.} Agreed disclosure rules can allow for only the redacted findings and their relevant supporting evidence to leave the execution environment for confidentiality, allowing FAICs to pursue embedded auditing in low-trust scenarios. We foresee two main failure modes of redaction: when the redaction leaks confidential information from inside the execution environment, and when over-redaction leads to the removal of evidence, hindering an audit.

We propose two methods to protect disclosure. First, the use of zero-knowledge proofs can verify that an agreed calculation on committed data, such as code, produced the reported result without revealing the data. Second, using differential privacy, embedded audits can limit the information that aggregate statistics reveal, but at a cost to accuracy for small groups and rare events (\href{https://doi.org/10.6028/NIST.SP.800-226}{Near et al., 2025}).

\textbf{Deletion.} In a TEE, trusted software independent of the AI auditor should enforce deletion. It could clear the auditor’s context window and associated CPU and GPU memory. For temporary storage, it could use cryptographic erasure by destroying the keys that protect the encrypted data (\href{https://csrc.nist.gov/pubs/sp/800/88/r2/final}{Chandramouli \& Hibbard, 2025}). Deletion should be verifiable, for example through attestation that the agreed deletion procedure was carried out. Even then, the attestation covers that environment, not every backup or copy made elsewhere.

\begin{table*}[p]
\fontsize{9.7}{12.4}\selectfont\setlength{\tabcolsep}{5pt}\arrayrulecolor{ink}
\phantomsection\label{tab-2}\tabletitle{2}{Technical safeguards for automated auditing and the limits of the assurance they provide. Each mechanism addresses a specific aspect of evidence integrity, protected access or confidential disclosure.}
\begin{tabular}{@{}
  >{\raggedright\arraybackslash}p{(\linewidth - 4\tabcolsep) * \real{0.205}}
  >{\raggedright\arraybackslash}p{(\linewidth - 4\tabcolsep) * \real{0.397}}
  >{\raggedright\arraybackslash}p{(\linewidth - 4\tabcolsep) * \real{0.398}}@{}}
\toprule \paperlabel{Technical mechanisms}
 & 
\paperlabel{Potential role in automated audits}
 & 
\paperlabel{Limits of assurance} \\
\midrule
\par \textbf{Logging gateway}
 & 
Route all internal model access through one logged point, so each record carries the session and the authenticated user or agent.
 & 
Whether activity reached a model by another route, such as weights copied to outside hardware. \\
\addlinespace[5pt] \textbf{Digital signatures}
 & 
Show which key signed a record and whether it has changed since signing.
 & 
Whether the information is true or all relevant activity was recorded. \\
\addlinespace[5pt] \textbf{Tamper-evident logs}
 & 
Detect alterations to or omissions from committed records using hash chains or Merkle trees checked against independently held checkpoints.
 & 
Whether relevant activity was accurately and completely recorded before commitment, or whether records remain retrievable. \\
\addlinespace[5pt] \textbf{Write-once storage}
 & 
Prevent protected records from being overwritten or deleted during an enforced retention period.
 & 
Whether the records were complete and accurate when they were written. \\
\addlinespace[5pt] \textbf{One-way links (data diodes; \href{https://csrc.nist.gov/glossary/term/Data_Diode}{NIST, n.d.-b})}
 & 
Allow records to flow to storage while physically blocking information from flowing back to the logged system through the same link.
 & 
Whether the records were accurate when sent, or whether the store can be reached by another route. \\
\addlinespace[5pt] \textbf{Trusted execution environments (TEEs)}
 & 
Hide an AI auditor’s code and data from inspection or interference while it runs.
 & 
Lack of transparency into the TEE and the AI auditor’s activities \\
\addlinespace[5pt] \textbf{Remote attestation}
 & 
Give a verifier cryptographic evidence of a computing environment’s measured state, to check against an agreed policy.
 & 
Whether that policy is adequate, the inputs are complete or the findings are justified. \\
\addlinespace[5pt] \textbf{Zero-knowledge proofs}
 & 
Prove a precisely defined statement about private inputs without revealing more than the statement itself, for example that an agreed calculation on committed evaluation results produces the reported score.
 & 
Whether those evaluations are authentic, complete or sufficient to establish safety. \\
\addlinespace[5pt] \textbf{Differential privacy}
 & 
Limit what aggregate statistics reveal about a specified privacy unit, such as an individual.
 & 
Whether aggregate results are sufficiently accurate for small groups or rare events, or what happened in a particular incident. \\
\bottomrule
\end{tabular}
\end{table*}

Even with complete and accurate records and a secure execution environment, the credibility of an automated audit depends on how reliably the AI auditor investigates and reports (\href{https://freesystems.substack.com/p/were-using-ai-to-audit-ai}{Hall \& Thompson, 2026}).

\subsection{\headnumber{3.3}Reliable AI auditors}\label{reliable-ai-auditors}

Before an AI auditor takes on an audit task, there should be evidence that it can do the task well and will report honestly what it did, what it found and what remains uncertain. Much of this evidence is still lacking, particularly for audits at the scale and complexity of FAICs. In fact, while there exist benchmarks that allow researchers to evaluate automated AI auditing on narrower tasks (\href{https://openreview.net/forum?id=WV7xIboTDK}{Kale et al., 2026}; \href{https://arxiv.org/abs/2602.22755v4}{Sheshadri et al., 2026}; \href{https://arxiv.org/abs/2611.16493}{Ye et al., 2026}), there is currently, to the best of our knowledge, no environment or benchmark that combines code artifacts, agent trajectories, compute caps, internal conversation, meeting notes and other internal FAIC models’ traces. Therefore, the validation of automated AI auditing for FAIC models remains a topic in need of further investigation. \hyperref[humanai-hybrid-auditing]{Section 4.1} discusses how early pilots can proceed in the meantime.

The model choice of an AI auditor comes with a set of unique risks. In our proposed TEE arrangement in \hyperref[confidentiality-safeguards]{Section 3.2.2}, confidential computing restricts the auditor to open-weight models, or to a provider willing to serve its model inside an enclave. As is common in many control and scalable oversight protocols (\href{https://proceedings.mlr.press/v235/burns24b.html}{Burns et al., 2024}), if the open-source AI auditor is weaker than the agent producing the auditor records, the AI auditor may be vulnerable to red-team attacks and miss violations from the stronger agent. If we deploy stronger AI auditors to close the capability gap, we might be more concerned about research sabotage risks (\href{https://www.aisi.gov.uk/blog/evaluating-whether-ai-models-would-sabotage-ai-safety-research}{AI Security Institute, 2026b}; \href{https://arxiv.org/abs/2611.21832v1}{Shenoy et al., 2026}), collusion, correlated errors, and secret loyalties (\href{https://arxiv.org/abs/2605.06846v3}{Lamerton \& Roger, 2026}).

Other research (\href{https://proceedings.mlr.press/v267/goel25b.html}{Goel et al., 2025}) finds that model judges favor outputs from models with similar errors. Nevertheless, the field still lacks strong generalizable findings for us to recommend a specific model size or family for such auditing yet. Further research covering the complex auditing scenarios presented in this paper is required, and may lead to more nuanced stances than one that would fit all situations. Additionally, this research should cover the topic of the vulnerability of AI auditors to manipulation from the audited data.

We propose possible ways to study and red-team candidate AI auditor models against the failure modes detailed above:

\begin{itemize}[itemsep=0pt,topsep=1pt,parsep=0pt]

\item Conducting red-team studies and evaluations by artificially inserting ground-truth violations in logs.

\item Mandating that organizations conducting automated audits demonstrate both the expertise to set scopes and interpret findings and the absence of conflicts with the auditee.

\item Using automated red-teaming scaffolds to test for adversarial robustness and different types of missed violations.

\item Measuring the rate of false positives, where an auditor falsely reports a violation, and false negatives, where an auditor does not report an existing violation, from AI auditors.

\item Testing distributed attacks by planting violations spread across services, sessions, or agents, where each action looks low-stakes on its own.

\item Planting incomplete evidence, such as missing or inaccessible records needed to establish whether a violation occurred, to measure whether an auditor accurately surfaces and escalates uncertainties (\href{https://arxiv.org/abs/2611.16493}{Ye et al., 2026}).

\end{itemize}

We identify five risks that could undermine the reliability of AI auditors and lead to false assurance. Future auditing benchmarks should evaluate these risks alongside the auditor’s ability to detect violations (\hyperref[tab-3]{Table 3}).

\begin{table*}[!tbp]
\fontsize{9.0}{10.55}\selectfont\setlength{\tabcolsep}{5pt}\arrayrulecolor{ink}
\phantomsection\label{tab-3}\tabletitle{3}{Risks to the reliability of AI auditors, relevant evidence and potential safeguards. Using synthetic violations for evaluations may overestimate auditor reliability if they fail to capture the strategies future frontier models could develop to evade detection.}
\begin{tabular}{@{}
  >{\raggedright\arraybackslash}p{(\linewidth - 6\tabcolsep) * \real{0.16}}
  >{\raggedright\arraybackslash}p{(\linewidth - 6\tabcolsep) * \real{0.232}}
  >{\raggedright\arraybackslash}p{(\linewidth - 6\tabcolsep) * \real{0.329}}
  >{\raggedright\arraybackslash}p{(\linewidth - 6\tabcolsep) * \real{0.279}}@{}}
\toprule \paperlabel{Risk}
 & 
\paperlabel{What it looks like}
 & 
\paperlabel{Relevant Evidence}
 & 
\paperlabel{Potential Safeguard} \\
\midrule
\par \textbf{Omission}
 & 
The AI auditor leaves out contrary evidence, or describes incomplete checks as complete.
 & 
On hard-to-check tasks, current models sometimes oversell results or leave out inconvenient evidence (\href{https://blog.redwoodresearch.org/p/current-ais-seem-pretty-misaligned}{Greenblatt, 2026}). Reflecting on an incident investigation, Ajeya Cotra said it would have been very difficult to tell if the AI analyzing the records had withheld the most concerning material (\href{https://www.dwarkesh.com/p/ajeya-cotra}{Patel, 2026}).
 & 
Check that reports match the work actually done and surface evidence against the expected conclusion. Have reviewers sample material the AI auditor did not flag, and use planted cases to measure how many it catches (\hyperref[reviewable-findings]{Section 3.4}). \\
\addlinespace[5pt] \textbf{Self-preference}
 & 
An AI auditor assesses its own outputs or those of similar models more favorably, potentially overlooking violations.
 & 
Models acting as evaluators tend to favor their own outputs (\href{https://proceedings.neurips.cc/paper_files/paper/2024/hash/7f1f0218e45f5414c79c0679633e47bc-Abstract-Conference.html}{Panickssery et al., 2024}), while\par \href{https://proceedings.mlr.press/v267/goel25b.html}{Goel et al. (2025)} find that model judges favor outputs from models with similar errors.
 & 
Compare findings across independently developed models and test whether the auditor’s judgments vary systematically with the model under investigation. \\
\addlinespace[5pt] \textbf{Compromise}
 & 
A backdoor introduced during training causes the AI auditor to selectively suppress findings while appearing reliable in other investigations (\href{https://secretloyalties.com/}{Banerjee et al., 2026}).
 & 
In controlled experiments, \href{https://alignment.anthropic.com/2026/backdooring-classifiers/}{Bowers et al. (2026)} backdoored an internal safety classifier using 32 to 128 poisoned fine-tuning examples. \href{https://arxiv.org/abs/2605.06846v3}{Lamerton and Roger (2026)} demonstrated that narrowly triggered secret loyalties can evade black-box audits.
 & 
Verify the provenance of the AI auditor, restrict who can modify it, and independently audit its training pipeline. Complement behavioral evaluations with independent monitoring of the auditor’s actions during deployment, as narrowly triggered backdoors may evade pre-deployment testing. \\
\addlinespace[5pt] \textbf{Correlated failure}
 & 
The AI auditor shares systematic blind spots with the models it audits or with other AI auditors reviewing the same evidence.
 & 
Models that share a base model can pass traits to one another through generated data (\href{https://arxiv.org/abs/2507.14805v1}{Cloud et al., 2025}). Models with similar errors rate each other more favorably, and errors grow more alike as models become more capable (\href{https://proceedings.mlr.press/v267/goel25b.html}{Goel et al., 2025}).
 & 
Use AI auditors from different model families and measure how often they miss the same violations. \\
\addlinespace[5pt] \textbf{Sabotage capabilities}
 & 
An AI auditor covertly undermines an investigation by concealing violations, misrepresenting evidence or misleading human reviewers (Benton \href{https://arxiv.org/abs/2410.21514v1}{et al., 2024}).
 & 
\href{https://ojs.aaai.org/index.php/IASEAI/article/view/43050}{Phuong et al. (2026)} present stealth and situational-awareness evaluations and demonstrate a scheming-inability safety case for the Gemini models they tested. \href{https://arxiv.org/abs/2410.21514v1}{Benton et al. (2024)} warn that more capable models are likely to require more realistic evaluations and stronger mitigations.
 & 
Evaluate both investigative competence and the ability to covertly sabotage investigations under the intended monitoring and human review arrangements. \\
\bottomrule
\end{tabular}
\end{table*}

\begin{table*}[!tbp]
\fontsize{9.7}{11.6}\selectfont\setlength{\tabcolsep}{5pt}\arrayrulecolor{ink}
\phantomsection\label{tab-4}\tabletitle{4}{Adversarial threats to AI auditors during an investigation. AI auditors may be influenced through direct interactions or instructions embedded in records.}
\begin{tabular}{@{}
  >{\raggedright\arraybackslash}p{(\linewidth - 6\tabcolsep) * \real{0.16}}
  >{\raggedright\arraybackslash}p{(\linewidth - 6\tabcolsep) * \real{0.252}}
  >{\raggedright\arraybackslash}p{(\linewidth - 6\tabcolsep) * \real{0.307}}
  >{\raggedright\arraybackslash}p{(\linewidth - 6\tabcolsep) * \real{0.281}}@{}}
\toprule \paperlabel{Risk}
 & 
\paperlabel{What it looks like}
 & 
\paperlabel{Evidence}
 & 
\paperlabel{Safeguard} \\
\midrule
\par \textbf{Prompt injection}
 & 
Instructions embedded in audit records attempt to redirect the AI auditor’s investigation or induce it to disclose confidential information.
 & 
In tested configurations, a single crafted email planted an instruction in an agent’s long-term memory that could trigger data leakage after 100 unrelated sessions; success varied by model and memory system (\href{https://arxiv.org/abs/2605.01970v4}{Das et al., 2026}).
 & 
Separate trusted instructions from untrusted evidence, restrict tool permissions, and prevent untrusted content from persisting across audits (\href{https://arxiv.org/abs/2503.18813}{Debenedetti et al., 2025}; \href{https://arxiv.org/abs/2605.01970v4}{Das et al., 2026}). \\
\addlinespace[5pt] \textbf{Jailbreaking}
 & 
Individuals interacting directly with the AI auditor attempt to induce it to disregard its auditing protocol or disclosure restrictions.
 & 
The PAIR attack often jailbroke the black-box models tested in fewer than twenty queries (\href{https://doi.org/10.1109/satml64287.2025.00010}{Chao et al., 2025}).
 & 
Enforce access and disclosure restrictions independently of the AI auditor, and require human approval for actions beyond the agreed audit scope (\hyperref[scope-of-access]{Sections 3.2.1} and \hyperref[confidentiality-safeguards]{3.2.2}). \\
\addlinespace[5pt] \textbf{Manipulation}
 & 
Agents under investigation or other parties strategically present misleading information, fabricate evidence or selectively disclose records to influence the AI auditor’s conclusions.
 & 
\href{https://arxiv.org/abs/2611.04556}{Smith et al. (2026)} demonstrate that AI agents can influence AI overseers through persuasion, deception and coercion, with deception producing the largest effects. \href{https://arxiv.org/abs/2609.32495v2}{Dai et al. (2026)} find that AI auditors struggle to distinguish altered execution records from genuine ones.
 & 
Corroborate claims made by agents under investigation against independently collected records, verify log integrity and completeness, and require supporting evidence for consequential findings (\hyperref[verifying-log-correctness]{Sections 3.1.2} and \hyperref[reviewable-findings]{3.4}). \\
\bottomrule
\end{tabular}
\end{table*}

\Needspace{8\baselineskip}
\hyperref[tab-4]{Table 4} outlines ways AI auditors could be redirected, induced to disclose confidential information, or misled by evidence. The proposed safeguards address only parts of these risks, and their effectiveness in auditing remains an open question. Within human--AI auditing set-ups, these risks show the importance of human auditors retaining access and authority to challenge findings and redirect investigations. Evaluations should test the whole auditing arrangement, including whether human review can detect and correct failures caused by these attacks.

\subsection{\headnumber{3.4}Reviewable findings}\label{reviewable-findings}

We recommend the following practices for ensuring that audit findings are reviewable and robust to human checks:

\begin{itemize}

\item Automated audits should be able to identify the model, code, configuration and source records behind the produced audit report, along with the searches, tool actions and human interventions that shaped it.

\item Each finding should state what the evidence shows, what else could explain it, and what went unchecked because access was refused or records were missing. While this does not prevent omissions, misinterpretations, or research sabotage, it provides additional information for human reviewers to assess the auditor’s findings. In fact, \href{https://proceedings.mlr.press/v306/gupta26e.html}{Gupta et al. (2026)} argued that claims explaining the behavior of AI agents need stronger evidence than simply relying on what they state they did.

\item Results from reruns should stay visible, including any that reached different conclusions, so a reviewer can tell whether the report is selective. This works only if each run is declared in an append-only log before it starts, so that a run stopped partway, or left out of the report, still shows up. Reasoning traces help a reviewer follow the inquiry, though they may not reflect what actually drove the model’s conclusions (\href{https://www.anthropic.com/research/reasoning-models-dont-say-think}{Anthropic, 2025}; \href{https://arxiv.org/abs/2505.05410v1}{Chen et al., 2025}).

\item AI auditors should be deployed carefully when investigating negative claims. An AI auditor should ensure that omission has not occurred, and verify the completeness of the logs provided. The report should state clearly whether any gaps in the records limit a clean result.

\item Seeding known cases into the records could show how well the agent searches and provide estimates of how many real violations remain, under assumptions about how detectable the seeded and real violations are (\href{https://trace.tennessee.edu/server/api/core/bitstreams/3cb7e71c-572e-40a5-8cab-49c60f73efb8/content\#page=85}{Mills, 1970/1988}). Recent work on alignment auditing uses the same approach, implanting hidden behaviors in models and measuring how often an AI auditor finds them (\href{https://alignment.anthropic.com/2025/automated-auditing/}{Bricken et al., 2025}). An independent party can mix planted cases into the records under review, so that the report can state, for example, that no violations were found and 9 of 10 planted cases were caught. This works only if the AI auditor cannot tell which cases are planted, and if the planted cases resemble the violations the audit is looking for. No single party should choose all the planted cases, since it could pick ones that are easy to catch. Each party could contribute its own, with the full set committed by hash before the audit and disclosed to reviewers afterward.

\end{itemize}

\subsection{\headnumber{3.5}Independence from the auditee}\label{independence-from-the-auditee}

In order to ensure the integrity of an audit and the public’s confidence in the findings, the auditor should remain independent of the auditee. We propose ways to limit the FAIC’s influence on the conduct and arrangements of the audit, while still retaining a formal path for FAICs to contest and protect confidential findings.

Even when an independent organization conducts the audit, the FAIC may still be able to shape it by controlling the access, scope, and set-up of an audit, which can greatly influence the findings. For example, if an FAIC adversarially chooses the auditor model and execution environment and limits the evidence that AI auditors are given, the audit may lead to incomplete findings. We consider lab interference to be a pathway to false assurance. Our proposal to automate parts of embedded auditing adds further points of control, since the FAIC may supply the model the AI auditor uses, host the environment it runs in, or be able to halt an investigation partway through.

The audit agreement can play a role in constraining each of these levers. The auditor could be chosen by a regulator or an accreditation body (\href{https://arxiv.org/abs/2206.04737v1}{Raji et al., 2022}) based on auditor evaluations and environmental constraints, with the FAIC able to object on stated grounds such as a conflict of interest. The auditing party should fix the model version, configuration and computing resources before the investigation starts, and any environment the FAIC hosts should be verifiable. Once an audit begins, the FAIC should not be able to pause or end it unilaterally, and any interruption, whatever its cause, should be reported together with the findings reached so far. Oversight bodies, independent auditors, affected parties, and other democratic voices can also be involved in providing candidate audit claims. Publishing the audit agreement alongside the findings can help external stakeholders assess what evidence the auditors could access and what they were allowed to disclose (\href{https://www.governance.ai/analysis/third-party-ai-evaluation-contracts-should-be-published}{Charnock, 2026}). However, this is most effective if redaction categories are agreed before the audit and the number and category of redactions are reported.

\subsubsection{\headnumber{3.5.1}Model choice of AI auditor}\label{model-choice-of-ai-auditor}

We now consider how the choice of auditor model affects the tradeoff between robustness and independence from the FAIC. Robustness of the AI auditor is discussed in \hyperref[reliable-ai-auditors]{Section 3.3}.

\begin{itemize}

\item \textbf{The audited FAIC's model}: this is likely to be relatively capable, but it is the least independent choice. It can share failure modes with the models that produced the traces, and models can favor outputs like their own (\href{https://proceedings.neurips.cc/paper_files/paper/2024/hash/7f1f0218e45f5414c79c0679633e47bc-Abstract-Conference.html}{Panickssery et al., 2024}).

\item \textbf{A competitor FAIC's model}: this offers comparable capability from a different developer, although errors can correlate across developers (\href{https://proceedings.mlr.press/v267/goel25b.html}{Goel et al., 2025}). An audit would need to host the model while keeping records of the audit hidden from the competitor, such as by using a third-party cloud service or a protected environment.

\item \textbf{An open-weight model}: this gives the auditor the most control over how the model runs, and can be openly red-teamed and evaluated by different parties. Choosing a model from a different training lineage may reduce the risk of shared blind spots, though a large capability gap with frontier models remains a concern.

\item \textbf{Model ensembles or monitoring set-ups:} we consider this a promising direction for reducing dependence on any single developer while retaining access to highly capable models. However, this set-up may be impractical for early audits. In model ensembles, models can investigate the same records separately, review each other's findings, or divide planning from evidence retrieval, which can improve robustness and spread dependence across developers. Nevertheless, correlated errors across models can substantially limit the benefits of ensembling model judgments (\href{https://arxiv.org/abs/2605.29800}{Kohli, 2026}).

\end{itemize}

\subsubsection{\headnumber{3.5.2}Reporting obligations and pre-publication review}\label{reporting-obligations-and-pre-publication-review}

Reporting, whether legally mandated or volunteered by the FAIC, is a crucial mechanism for democratic oversight and transparency. However, most significant risks identified by third-party evaluators lacked a proportionate, publicly documented company response (\href{https://www.belfercenter.org/research-analysis/do-frontier-ai-developers-act-third-party-risk-findings}{Casper et al., 2026}). Audit agreements could therefore also specify how responses to audit conclusions are documented and independently verified.

When an FAIC has legitimate reasons to keep some material in an audit report private, it could decide what is withheld, or delay release indefinitely, in order to bury an unwelcome result. That is why, following established practices in coordinated vulnerability disclosure, where a vendor gets a fixed period to respond before a flaw is made public, we propose providing the FAIC a fixed review window, set in the audit agreement. During this window, it can ask to withhold trade secrets, personal data and harmful details such as instructions for bypassing a safeguard. It cannot withhold a finding, its severity or the fact that something was redacted. Once the window closes, the report would be released to the agreed recipients, with disputed redactions going to the independent reviewer (\hyperref[reviewable-findings]{Section 3.4}). Any delay beyond the window would be decided outside the executive chain, as described above. Agreeing these terms in advance may also make FAICs more willing to grant broad access, since they know how sensitive material will be handled (\hyperref[verification-and-trust-in-automated-auditing]{Section 4.3}).

%% file: sections/04-practice.tex
\section{\headnumber{4}Towards practical automated~auditing}\label{towards-practical-automated-auditing}

\subsection{\headnumber{4.1}Human--AI hybrid auditing}\label{humanai-hybrid-auditing}

We believe that automated auditing, however capable it becomes, should remain under meaningful human control. Hybrid set-ups can allow for human oversight to persist and mitigate failure modes of automated auditing; human auditors define the inquiry, set investigative priorities, and review findings, while AI auditors search records, test claims, and identify leads that humans would struggle to examine. The work could be split based on the demonstrated reliability of the AI auditor and the audit’s scope and complexity.

We propose starting with human-led audits of a small set of claims (\hyperref[categories-of-auditable-claims]{Section 2.2}) in a high-trust setting with a cooperative FAIC. AI auditors could examine internal artifacts inside a TEE (\hyperref[confidentiality-safeguards]{Section 3.2.2}), whereas the human auditors would only have access to findings and supporting evidence redacted according to agreed disclosure rules. This could incentivize FAICs to share records that they would otherwise be unwilling to disclose.

We envision the shift towards greater autonomy in three stages:

\begin{enumerate}

\item \textbf{Demonstration:} AI auditors work alongside human auditors on test cases or historical records, so their findings can be checked against known answers. They can also run in parallel with a live audit without affecting its conclusions, so that the two sets of findings can be compared.

\item \textbf{Bounded pilot:} an AI auditor investigates a short list of claims under an agreed scope, and humans review its findings (\hyperref[choosing-and-evaluating-pilots]{Section 4.2}).

\item \textbf{Embedded auditing:} an AI auditor works inside the FAIC’s protected environment, checking claims frequently or continuously under an audit scope, while human auditors set priorities and review what it finds.

\end{enumerate}

Beyond producing findings, early pilots should assess the reliability of automated auditing, measure its impact on audit quality and human effort, and identify failure modes that may not emerge in controlled evaluations (\hyperref[choosing-and-evaluating-pilots]{Section 4.2}). They should also help build credibility and trust between independent auditors and FAICs. Successful pilots could pave the way to conduct similar audits at other FAICs, leading to easier coordination around shared safety commitments.

As AI auditors become more capable and reliable, future investigations could address more complex claims and operate under weaker trust assumptions. Their reliability should be continuously monitored and reassessed after significant changes to the auditing scope. More generally, the agent’s degree of autonomy should depend on the requirements of the specific audit and the demonstrated capabilities of the AI auditor. In order to check for silent failures as we move up to high-stakes audits, AI auditors can also be monitored by control monitors or humans.

\subsection{\headnumber{4.2}Choosing and evaluating pilots}\label{choosing-and-evaluating-pilots}

Each category of claim in \hyperref[categories-of-auditable-claims]{Section 2.2} offers a starting point for future pilots. More broadly, audit claims can concern research activity and capability development; training objectives and public commitments; data use, privacy and retention; safety evidence and the identity of deployed systems; monitoring, control and shutdown; security and misuse prevention; pacing and restricted research; consequential decisions and institutional oversight; and incident reconstruction, exposure and response. We provide some examples of potential pilot audits:

\begin{itemize}

\item \textbf{Public commitments:} if an FAIC has committed not to train against its models’ chain of thought, check that no training run did, using training configurations, code and compute records.

\item \textbf{Safeguards and alignment:} check whether a deployment met the FAIC’s approval requirements, using restricted evidence that still supports findings others can verify.

\item \textbf{Incidents and response:} in the aftermath of a cybersecurity incident reported by the FAIC, a pilot audit could reconstruct the incident from logs, tickets and messages, and check whether it was reported as required.

\end{itemize}

Open-weight model releases could provide a particularly useful setting for early pilots. For example, an independent auditor could verify whether the released weights correspond to those used in the developer’s reported safety evaluations. A model hosting platform such as the Hugging Face Hub could facilitate the audit and publish the auditor’s signed findings.

We also define metrics for success in future pilot audits.

\begin{itemize}

\item \textbf{Audit quality:} does the AI auditor reach conclusions the evidence supports, catch consequential errors and omissions, and recognize when the evidence is insufficient? Can independent reviewers catch and correct its mistakes?

\item \textbf{Value of automation:} given the same evidence and follow-up rights, did the human--AI hybrid set-up yield more information and findings compared to a human-only audit? Were the human auditors able to understand and maintain oversight of the overall audit?

\item \textbf{Operational feasibility:} did the audit stay within agreed limits on staff time, evidence preparation, access and disclosure? Were there any operational barriers, such as compute, physical access, false positives, or lack of human access and understanding?

\end{itemize}

\subsection{\headnumber{4.3}Verification and trust in automated auditing}\label{verification-and-trust-in-automated-auditing}

Automated auditing would be developed at a time of growing public concern about AI. Using AI to audit AI-driven companies would then raise the question of why regulators and the public should trust the result. Answering this question requires distinguishing the different grounds on which an audit finding can be believed. Verification means checking a claim against evidence. Reliability concerns whether the investigation interprets and reports evidence well. Where independent verification is incomplete, trust in those who produced and interpreted the evidence should reflect their demonstrated reliability. Robust verification aims to reduce reliance on the FAIC’s assurances, while making its technical and institutional assumptions explicit (\href{https://static1.squarespace.com/static/64edf8e7f2b10d716b5ba0e1/t/68853bd46f6bcd5f005a6d62/1753562073699/Verification_for_International_AI_Governance.pdf}{Harack et al., 2025}).

Every finding passes through a chain, and a different party depends on each link. Some properties of the FAIC's records can be verified, for example by matching checkpoint hashes, but whether all activity was recorded in the first place usually has to be taken on trust (\hyperref[complete-tamper-evident-logging]{Section 3.1}). Human reviewers can trace the AI auditor's findings back to evidence, but usually have to trust that it did not skip relevant material (\hyperref[reliable-ai-auditors]{Sections 3.3} and \hyperref[reviewable-findings]{3.4}). Trust also runs the other way, since the FAIC must trust the auditor not to reveal information beyond the agreed scope (\hyperref[protected-access-to-evidence]{Section 3.2}). Automated auditing adds a new link, the AI auditor, along with whoever trains, hosts and configures it. In the rest of this section, we discuss the evidence and institutions needed before its findings would be trusted.

\subsubsection{\headnumber{4.3.1}Verifiability of audit evidence}\label{verifiability-of-audit-evidence}

On the verification level, confidence in audit evidence requires distinguishing three aspects: whether records are authentic, whether they have been tampered with, and whether they cover the relevant activity. While matching checkpoint hashes can establish linkage between compared artifacts, additional records may be needed for context and to connect those artifacts to actual evaluation and deployment. Coverage might be the hardest to verify, because the FAIC most likely controls how activities are captured. While tamper-evident logging can help identify changes, it still cannot establish that the original records were accurate or complete. Any of these unresolved gaps should be reported and limit the conclusions drawn from the audits.

\subsubsection{\headnumber{4.3.2}Reliability of the human--AI investigation}\label{reliability-of-the-humanai-investigation}

Verifiable evidence is the starting point, but the value of a finding also depends on the reliability of the human--AI arrangement that investigates the evidence and draws conclusions from it. A reliable investigation finds the relevant evidence, interprets it correctly and reports conclusions that can each be traced to their sources. Other sections cover much of this in detail: \hyperref[reliable-ai-auditors]{Section 3.3} discusses how AI auditors can fail and how to evaluate them, \hyperref[reviewable-findings]{Section 3.4} how findings can be made reviewable, and \hyperref[risks-and-failure-modes-of-automated-auditing]{Section 4.4} how human review can weaken as more work is delegated. Here we focus on how the reliability of the arrangement as a whole can be demonstrated. Reliability depends on both the AI auditor and the human auditors who direct and review its work. An AI auditor's reliability should be established for specific tasks and conditions, and human auditors and regulators should trust its findings only within them (\href{https://doi.org/10.1145/3442188.3445923}{Jacovi et al., 2021}).

It is also important to test the reliability of the whole human--AI arrangement, including which errors human review catches and how much effort effective review requires, especially as AI auditors take on more of the work. The gradual delegation of tasks to AI auditors should follow evidence of reliability, and be reassessed whenever the task, records, model or safeguards change (\hyperref[humanai-hybrid-auditing]{Sections 4.1} and \hyperref[choosing-and-evaluating-pilots]{4.2}).

\subsubsection{\headnumber{4.3.3}Trust in auditing institutions}\label{trust-in-auditing-institutions}

Technical capability is only a small part of what gives an auditing arrangement legitimacy. As regulators and the public cannot easily verify the auditor's work themselves, they have to trust the organization that signs off on it. This trust is well placed when the organization has good reasons to be reliable, for example when it has incentives to attend to the interests of those relying on it (\href{https://www.russellsage.org/publications/book/trust-and-trustworthiness}{Hardin, 2002}), it has no financial ties, it discloses its conflicts of interest, and it has a record of reporting unwelcome findings.

AI safety is an ongoing institutional challenge that requires durable checks and balances on the development and use of AI (\href{https://stephencasper.com/reframing-ai-safety-as-a-neverending-institutional-challenge/}{Casper, 2025}). For automated auditing, this means establishing clear responsibility for findings, a procedure for independent challenge and consequences for material failure. Human auditors should fully understand the reliability and limitations of the human--AI arrangement and be held responsible for the findings. Institutional legitimacy depends on who has agenda-setting power: whose concerns the audit addresses, who has the authority to determine priorities, and who governs disclosure and acts on findings. The public and oversight bodies should have meaningful influence over these decisions. Citizen input could be used to identify concerns and expectations, and this broader involvement could enhance the legitimacy of automated auditing.

Trust in auditing institutions develops step by step. In U.S. securities law, the Securities Act of 1933 established potential liability for experts, including accountants, responsible for certified parts of registration statements (\href{https://www.govinfo.gov/content/pkg/STATUTE-48/pdf/STATUTE-48-Pg74.pdf}{U.S. Congress, 1933}, Section 11). The Sarbanes--Oxley Act later established independent inspection of registered public accounting firms (\href{https://www.govinfo.gov/content/pkg/PLAW-107publ204/pdf/PLAW-107publ204.pdf}{U.S. Congress, 2002}, Section 104). Trust in automated auditing is likely to evolve in a similar way, with institutional safeguards growing as automated audits take on more consequential claims.

Early pilots could also help build public grounds for trust by publishing their protocols, findings and limitations. They can also include questions from the public, selected independently of the audited company, and give people a role in shaping the investigation. This public engagement would help oversight bodies assess whether such an arrangement gains broader trust. On top of testing capability, the value of a pilot is also to build trust and shared expectations among the public, the auditor and the FAIC.

\subsubsection{\headnumber{4.3.4}Automated auditing between rival states}\label{sec-4-3-4}

The trust question would be particularly challenging in an international setting between competing states. In this setting, proposals for coordination would depend on strong verification rather than trust (\href{https://www.cnas.org/publications/cnas-insights/cnas-insights-u-s-china-ai-agreements-need-verification-not-trust}{Scanlon \& Egan, 2026}; \href{https://static1.squarespace.com/static/64edf8e7f2b10d716b5ba0e1/t/68853bd46f6bcd5f005a6d62/1753562073699/Verification_for_International_AI_Governance.pdf}{Harack et al., 2025}). Automated auditing could support such coordination by making the audit process itself verifiable and easier to standardize, with disclosure limited by agreed rules. Both sides could inspect and agree on the AI auditor's model, configuration and procedures in advance (\href{https://www.lawfaremedia.org/article/ai-verification--infrastructure-for-prosperity--governance--and-peace}{Harack, 2026}), while keeping some test content confidential to prevent gaming. However, whether all relevant activity is recorded, and whether the verification system contains hidden backdoors (\href{https://arxiv.org/abs/2504.12914v1}{Bucknall et al., 2025}), would likely be difficult to fully verify. These gaps can be narrowed through independent records such as compute and power use (\hyperref[verifying-log-correctness]{Section 3.1.2}) and by developing the verification system openly so that backdoors are more likely to be found. We believe that involving competing states in the transparent development of verification tools for automated auditing could be a concrete step towards international cooperation, since verification is one of the more promising areas in which rivals can cooperate (\href{https://arxiv.org/abs/2504.12914v1}{Bucknall et al., 2025}).

\subsection{\headnumber{4.4}Risks and failure modes of automated auditing}\label{risks-and-failure-modes-of-automated-auditing}

There is insufficient evidence that current AI auditors can reliably conduct independent investigations of FAICs. Moreover, many of the safeguards proposed in \hyperref[minimum-requirements-for-credible-automated-auditing]{Section 3} remain untested in realistic settings, and their implementation may not address all potential failure modes (\hyperref[tab-5]{Table 5}).

\begin{table*}[!htbp]
\fontsize{9.25}{10.8}\selectfont\setlength{\tabcolsep}{5pt}\arrayrulecolor{ink}
\phantomsection\label{tab-5}\tabletitle{5}{Potential failure modes of automated auditing and the limitations of proposed safeguards. Although potential safeguards can be implemented to reduce the occurrence of the above failure modes, these safeguards may not be fully robust and deployable at scale, and may only serve to move the failure mode to another point or prompt adversaries to adopt less detectable strategies.}
\begin{tabular}{@{}
  >{\raggedright\arraybackslash}p{(\linewidth - 4\tabcolsep) * \real{0.205}}
  >{\raggedright\arraybackslash}p{(\linewidth - 4\tabcolsep) * \real{0.306}}
  >{\raggedright\arraybackslash}p{(\linewidth - 4\tabcolsep) * \real{0.489}}@{}}
\toprule \paperlabel{Failure mode}
 & 
\paperlabel{Example}
 & 
\paperlabel{Safeguards and limitations} \\
\midrule
\par \textbf{Log correctness failure}
 & 
An experiment runs outside the monitored workflow, so the logs aren’t provided to the AI auditor
 & 
Compare independent records and test logging coverage, and mandate full coverage of logging. However, hardware verification does not always provide a full guarantee. \\
\addlinespace[5pt] \textbf{Records are misinterpreted}
 & 
An approval covers one model version, but the AI auditor treats it as approval for a different deployed version.
 & 
Testing different human--AI hybrid set-ups, evaluations for auditor capability, and reducing delegation to AI auditors until they are sufficiently capable. \\
\addlinespace[5pt] \textbf{Confidentiality blocks meaningful investigation}
 & 
Redaction removes the model identifier needed to check whether approval covered the deployment.
 & 
Provide protected source inspection and a route to challenge redaction. If the necessary evidence remains inaccessible, reviewers must state what they cannot verify. \\
\addlinespace[5pt] \textbf{The FAIC controls the inquiry or suppresses findings}
 & 
The FAIC narrows the scope, withdraws access or prevents an unfavorable finding from being reported.
 & 
Specify commissioning, access, reporting and dispute rights. However, this can be hard to guarantee if audits are not mandated and can only take place under the FAIC’s approval. \\
\addlinespace[5pt] \textbf{The AI auditor is manipulated or conceals relevant evidence}
 & 
Instructions planted in retrieved records lead the model to sandbag during the audit.
 & 
Records can be scanned for data poisoning, jailbreaking, and manipulation, and the AI auditor can be monitored for attacks. However, we might not be able to catch sophisticated attacks. \\
\addlinespace[5pt] \textbf{Human review becomes a formality}
 & 
Findings accumulate faster than reviewers can check them, while human expertise and capacity for independent inquiry decline.
 & 
We propose studies of human--AI hybrid set-ups and methods to preserve human oversight. Additionally, if the number of embedded auditors increases, human capacity to supervise AI auditors may increase. However, reduced human review might become hard to prevent as AI R\&D accelerates. \\
\addlinespace[5pt] \textbf{A narrow finding becomes a broad assurance}
 & 
Confirmation that a safety review occurred is presented as proof that the deployed model is safe.
 & 
State the exact claim assessed, its scope and unresolved questions, as well as conflicting evidence. Communicate audit findings clearly. \\
\addlinespace[5pt] \textbf{Unjustified generalization of auditor reliability}
 & 
An AI auditor’s success on easier tasks is used to justify its deployment in more complex audits.
 & 
We require representative evaluations before expanding the audit scope, as well as further research on how to audit auditors and prevent silent failures. However, restricted access to sensitive information may prevent assessment of AI auditor reliability on broader investigations. \\
\bottomrule
\end{tabular}
\end{table*}

\subsubsection{\headnumber{4.4.1}Reliability of findings}\label{reliability-of-findings}

\textbf{False assurance.} This risk has two sides. First, an AI auditor can hallucinate, overstate what it found or leave out conflicting evidence (\hyperref[reliable-ai-auditors]{Section 3.3}). Reflecting on the OpenAI-Hugging Face investigation, Ajeya Cotra said the team would have struggled to detect omissions if the model had withheld the most concerning evidence (\href{https://www.dwarkesh.com/p/ajeya-cotra}{Patel, 2026}). Second, an audit report can lead readers to treat a conclusion as stronger than what the AI auditor could actually verify (\href{https://www.anthropic.com/research/agents-judgment-calls}{Herdağdelen et al., 2026}). An AI auditor can shape the judgment and research results through research sabotage.

\Needspace{3.5\baselineskip}
To mitigate this, evaluations can check an AI auditor’s claims against its sources, and tests of human review can show whether reviewers catch its errors (\hyperref[reliability-of-the-humanai-investigation]{Section 4.3.2}). To reduce omission, reviewers can also randomly sample records the agent did not flag, and each report can give the agent’s catch rate on planted cases (\hyperref[reviewable-findings]{Section 3.4}). However, this would require that human reviewers have access to confidential information, which may sometimes be impossible in cases of auditing other states.

\textbf{Overstated scope.} A narrow finding can be presented as broader assurance, especially when an FAIC has restricted what the AI auditor could see. This is even more relevant as little beyond self-regulation currently pushes FAICs to cooperate fully rather than redact heavily. Stated differently, one deployment receiving the required approvals does not provide evidence that the approval process is adequate. A way to mitigate this is to prevent FAICs from overly interfering with disclosure, aside from confidential information, as well as clearly stating uncertainties and conflicting information.

\subsubsection{\headnumber{4.4.2}Incentives of the audited FAIC}\label{incentives-of-the-audited-faic}

In this section, we list potential behavior from FAICs to circumvent potential negative automated auditing findings, and present countermeasures to them.

\textbf{Uneven commitments.} Auditing an FAIC against its own voluntary commitments rewards those that commit to less, since an FAIC with few public claims has little that can be found false. Audits could instead check every FAIC against a common baseline drawn from legal requirements and voluntary standards, such as the frontier AI frameworks required by SB 53 and the safety and security commitments in the voluntary EU General-Purpose AI Code of Practice (\href{https://leginfo.legislature.ca.gov/faces/billTextClient.xhtml?bill_id=202520260SB53}{California State Legislature, 2025}; \href{https://digital-strategy.ec.europa.eu/en/policies/contents-code-gpai}{European Commission, 2025}), and report which baseline claims an FAIC has not made alongside those it has.

\textbf{Overfitting to audits.} The same features that make automated auditing attractive for continuous oversight may also make it more predictable. FAICs could use frequent audit reports to learn which activities AI auditors consistently flag. Consistent with Goodhart’s law (\href{https://www.cambridge.org/core/journals/european-review/article/abs/improving-ratings-audit-in-the-british-university-system/FC2EE640C0C44E3DB87C29FB666E9AAB}{Strathern, 1997}), FAICs may increasingly optimize their practices to pass automated audits at the expense of the broader safety objectives these audits are intended to serve. Even when FAICs act in good faith, they may disproportionately address violations that AI auditors can more easily detect. This is an important reason to keep humans in the auditing loop, as independent auditors could review a random sample of cases that AI auditors did not flag, vary investigative procedures, and keep some test cases confidential throughout the audit.

\textbf{Selective use of findings.} Human auditors may arrive at an opinion contradicting the findings of the AI auditor. Companies may then promote the favorable finding and set aside the unfavorable one. Sorting through whether the differences result from differences in criteria, information access, or capacities may require reconciling information only available to the AI auditor with human-sourced information that may be difficult to provide the AI auditor.

\textbf{Sidelining human auditors.} The capacity for companies to prepare for automated examination may predispose them to push for excluding human review. Companies could, for instance, put forward legal or administrative difficulties for external human auditor access, or cite the need to protect company secrets from human insight. That is why we recommend that audit agreements protect a minimum level of human access.

\subsubsection{\headnumber{4.4.3}Wider costs of audit infrastructure}\label{wider-costs-of-audit-infrastructure}

\textbf{Displacing human oversight.} Adoption of automated auditing without implementing necessary controls could displace human auditors. Experts in traditional audit already warn that automation could turn into a race to the cheapest audit (\href{https://www.ft.com/content/13b9bee8-f7e4-4b02-ad78-2e358ff43240}{Kissin, 2026}). Confidentiality concerns and administrative difficulties should not justify reducing existing human access or stopping efforts to expand human auditor access. Human auditors should keep the ability to redirect an inquiry, add context, challenge interpretations and decide when the records are insufficient. One way to address risks of losing human oversight is to come up with new oversight protocols in which humans and AI auditors work together (\hyperref[humanai-hybrid-auditing]{Section 4.1}) and allow humans to supervise AI auditing progress. We also propose audit pilots that measure how much human review each kind of task still needs, and AI uplift evaluations.

\textbf{Employee surveillance.} The logging and storage proposals could be used by an FAIC to monitor employees and whistleblowing activity. One way to limit this risk is for an FAIC to designate public message channels where data is recorded, and to tightly limit access to record logging and storage.

\textbf{Concentrated control by auditors.} If a small group of people build AI auditors and determine the technical infrastructure for pilot audits, they could influence audits and gain concentrated power over embedded auditing. They would also become a common point of failure, since AI auditors that share a base model, training data or vulnerabilities can fail similarly across many audits. Diversity of providers, open-sourced research (when appropriate), open standards, and infrastructure can reduce the risk of concentrated control.

\textbf{Unclear accountability.} When a human auditor makes material errors or omissions in an audit opinion, the auditor or the auditor’s firm may be liable for the resulting harm, depending on the applicable law and the circumstances (e.g., \href{https://www.govinfo.gov/content/pkg/STATUTE-48/pdf/STATUTE-48-Pg74.pdf}{U.S. Congress, 1933}, Section 11). In the case of an automated audit opinion, it is unclear who is ultimately responsible for the correctness of the audit opinion and thus ultimately the audit may lack the accountability at the root of human-signed audits.

%% file: sections/05-open-problems.tex
\section{\headnumber{5}Open problems in automated~auditing}\label{open-problems-in-automated-auditing}

Although we believe that automated auditing can expand and support embedded evaluations, many of our existing proposals are incomplete, not robust, and mostly have not yet been tested. Additionally, many mechanisms we propose to mitigate failure modes are flawed. We therefore set out a research agenda for future work in automated auditing.

\subsection{\headnumber{5.1}Logging and evidence}\label{logging-and-evidence}

We consider assurance in log completeness to be a crucial bottleneck in deploying automated auditing.

\begin{itemize}

\item Which aspects of log correctness (completeness, accuracy, tamper-evident logging) does each kind of audit claim require and to what degree?

\item What standards or schemas should logs follow for more efficient automated auditing?

\item How can logs be secured against threats such as rogue agents or rogue insiders?

\item How can the FAIC workflows be architected so that logs are complete by design? Could AI auditors help monitor for unlogged inference?

\item How can we use hardware verification techniques to detect unlogged activity, or logs that were omitted?

\item Can we use external sources, such as compute telemetry, power use, deployment inventories or provider records, to confirm log coverage?

\item How can we detect records that are fabricated but internally consistent?

\end{itemize}

\subsection{\headnumber{5.2}Access and confidentiality}\label{access-and-confidentiality}

\begin{itemize}

\item What level of auditor access do different audits need, and how much does an AI auditor’s performance improve with more access to logs? Is our proposed TEE set-up comparable to employee-level access?

\item How can an AI auditor run new analyses or experiments without creating new security risks?

\item How should the auditor and the FAIC agree to expand scope, compute or tools partway through an inquiry?

\item When should zero-data-retention agreements be allowed?

\item How reliably can AI systems redact sensitive material without over-redaction or under-redaction? Can withheld material be reconstructed from agent trajectories or metadata?

\item How can audit tests and evaluations be kept confidential so that FAICs cannot train against them?

\end{itemize}

\subsection{\headnumber{5.3}Evaluating AI auditors}\label{evaluating-ai-auditors}

\begin{itemize}

\item How reliable and accurate are current frontier models at realistic and simulated auditor evaluations? Models can often tell when they are being evaluated (\href{https://arxiv.org/abs/2505.23836v3}{Needham et al., 2025}), so results from simulated evaluations may not carry over to real audits. How often do they misrepresent findings?

\item What false-positive and false-negative rates do AI auditors have, how much review do they need, and how does that compare with human auditors? Can human reviewers catch any errors or misrepresentations in the time they are provided?

\item How often does an AI auditor recognize when the evidence is insufficient or more access is needed, and ask for help? Does an AI auditor fully verbalize its reasoning, evidence, and uncertainty so that humans can review its findings?

\item Can models be trained, fine-tuned or few-shot prompted to investigate better and to report calibrated confidence? It would be hard to obtain realistic data of violations, and even if we do, we might run into correlation and distribution errors (\href{https://arxiv.org/pdf/2605.06390}{Bowkis et al., 2026}).

\item How do AI auditors perform on historical audits compared to humans?

\item How much automation uplift do we get from human--AI hybrid set-ups? How can human auditors preserve access to and understanding of audits while automating narrow audit tasks, e.g. scanning logs for a specific claim?

\item How can test cases use data that resembles a real FAIC’s records without saturating as models improve, and capture the judgment involved in deciding which leads to follow and how long to keep going?

\end{itemize}

\subsection{\headnumber{5.4}Adversarial robustness and control}\label{adversarial-robustness-and-control}

\begin{itemize}

\item How well do AI auditors resist prompt injection, jailbreaking and manipulation, especially attacks optimized for them?

\item How can we detect and prevent secret loyalties in AI auditors, particularly when they behave reliably during evaluations but selectively suppress findings during actual audits (\href{https://arxiv.org/abs/2605.06846v3}{Lamerton \& Roger, 2026})?

\item Can control measures allow us to deploy a capable but untrusted AI auditor?

\item How robust are existing auditors to crafted red-team attacks? What sorts of red-team attacks are the most successful? What affordances should we give the AI auditor and the red-team? Since the choice of attack policy and an attacker’s ability to choose when to attack can substantially change measured safety (\href{https://www.aisi.gov.uk/blog/attack-policy-selection-can-make-monitor-evaluations-misleading}{AI Security Institute, 2026a}; \href{https://arxiv.org/abs/2606.06529v1}{Ge-Wang et al., 2026}), how should attacks on AI auditors be generated so that evaluations are not overly optimistic?

\end{itemize}

\subsection{\headnumber{5.5}Infrastructure, trust, and verification}\label{infrastructure-trust-and-verification}

\begin{itemize}

\item What party should host the AI auditor, hold the evidence and control the release of findings?

\item What additional requirements for assurance should pilot audits implement?

\item When are TEEs, hardware security modules, remote attestation, zero-knowledge proofs or independent telemetry needed?

\item What kind of adversary can current mechanisms withstand, and how costly and detectable would tampering be?

\item Could the auditing infrastructure itself become a concentrated point of power?

\end{itemize}

\subsection{\headnumber{5.6}Institutions and public participation}\label{institutions-and-public-participation}

\begin{itemize}

\item What party commissions and pays for an audit, and what party decides the audit objectives, as well as the decomposition of audit claims?

\item How can the ecosystem support multiple independent auditors while avoiding auditor capture?

\item What legal or contractual rights of access are needed, and who can compel the preservation of evidence? Who is liable when an automated audit reaches a wrong conclusion?

\item How should automated auditing work alongside audit firms, regulators and embedded evaluators?

\item How can automated auditing avoid crowding out embedded human auditors?

\end{itemize}

%% file: sections/06-conclusion.tex
\section{\headnumber{6}Conclusion}\label{conclusion}

{\rightskip=0pt plus .65em\relax \textbf{Frontier AI companies bear responsibility for the systems they develop and deploy, and should be held accountable for whether they develop frontier AI systems safely.} Several FAICs have already made commitments in this direction. They have given third-party evaluators pre-deployment access, begun hosting embedded assessments with employee-like access, and argued for pacing the frontier (\href{https://openai.com/index/priorities-principles-third-party-assessments/}{Ahmad, 2026}; \href{https://darioamodei.com/post/we-must-pace-the-frontier}{Amodei, 2026}; \href{https://www.anthropic.com/news/an-update-on-independent-evaluators}{Anthropic, 2026a}; \href{https://www.apolloresearch.ai/blog/pilot-towards-embedded-evaluations}{Apollo Research, 2026a}). However, acting on these commitments has proven difficult for several reasons. We propose automated auditing primarily to expand the range of claims that can be verified, including those human auditors cannot practically check unaided, and to allow such checks to run continuously rather than as one-off investigations.\par}

\textbf{In this paper, we propose automated auditing as a method to extend and support existing independent auditing.} An AI auditor could examine records that human auditors cannot review within the time available, which could make some claims auditable that are not auditable at present. It could also help prioritize where scarce human auditing capacity is directed (\hyperref[humanai-hybrid-auditing]{Section 4.1}). Additionally, automated auditing could allow auditors to verify more claims about proprietary, sensitive information during low-trust scenarios. This would allow us to expand the scope of claims and verify claims that are unauditable today. We think that automated auditing may become necessary in the future. The volume of audit-relevant records grows with the share of research and engineering work that AI agents perform, and the pace of development shortens the time windows in which audit findings are relevant.

\textbf{Crucially, automated auditing should not be seen as a replacement for human auditing, in the short term or the long term.} Reducing the access human auditors already have, whether because confidentiality is easier to guarantee with an AI auditor in a protected environment, because granting external auditors employee-level access is administratively difficult, or for other reasons, is a misuse of this proposal. We stipulate requirements under which auditing can become more automated, and emphasize that human auditors should preserve oversight over AI auditors due to failure modes such as false assurance and research sabotage.

\textbf{We distinguish between work AI auditors could supplement and work that should remain with human auditors.} AI auditors may be better placed to read through large volumes of records, check a claim against a collection of logs, and reconstruct an incident timeline. Claims that depend on more abstract or strategic reasoning, research taste, human judgment, or that are otherwise consequential for an audit should remain the responsibility of human auditors. Even with the growth in capability of models on these less verifiable tasks, we think it is important that human auditing remains so that the safety practices of companies are subject to sufficient human oversight.

{\rightskip=0pt plus .65em\relax \textbf{Automated auditing is currently underdeveloped, and many of our proposals remain untested.} Our proposed mitigations for the failure modes in \hyperref[risks-and-failure-modes-of-automated-auditing]{Section 4.4} are imperfect, and we are particularly concerned about the failure modes of automated audits providing false assurance, and crowding out human auditors. Further research is needed on governance arrangements, verification and log completeness, and robustness and monitoring of AI auditors (\hyperref[open-problems-in-automated-auditing]{Section 5}). We think research would be valuable whether or not automated auditing is deployed, since human embedded auditing also depends on log completeness and other requirements we identified. Moreover, previous incident investigations required human auditors to rely on AI agents to review transcripts despite concerns over their reliability. Automation does not remove the need for trust in auditors, but redistributes it onto the reliability of the AI auditor, the technical infrastructure in place, and the institutions responsible for the audit.\par}

\textbf{We consider this research agenda worth pursuing for researchers in the AI safety and policy space.} With robust, reliable automated auditing, we could expand the capacity of embedded auditors and support more complex, long-horizon audits. This would allow us to check an FAIC’s safety commitments, verify risk assessments, and make pacing agreements more feasible by giving FAICs a means of verifying each other's progress continuously.

\section{Acknowledgements}\label{acknowledgements}

This paper grew out of discussions at the inaugural Workshop on Automated Auditing, held in Berkeley, California, on September 27, 2026. We thank Addie Foote, Jeff Wu, Miles Brundage, and Carmen Hilbert for organizing the workshop, and all participants for the discussions that helped shape this paper.

We also thank Anna Nickelson, Ben Bucknall, Ben Harack, Lewis Hammond, and Maarten Herbosch for their thoughtful comments and suggestions on this paper.

%% file: sections/references.tex
\section{References}\label{references}

\raggedright\setlength{\parskip}{2pt}\everypar{\hangindent=1em\hangafter=1\relax}
Ahmad, L. (2026). \href{https://openai.com/index/priorities-principles-third-party-assessments/}{\emph{Priorities and principles for effective third party assessments}}. OpenAI. Online article. Retrieved October 3, 2026.

Ahmed, A., Klyman, K., Zeng, Y., Koyejo, S., \& Liang, P. (2026). \href{https://openreview.net/forum?id=VzLIQ3Lqm9}{\emph{SpecEval: Evaluating model adherence to behavior specifications}}\emph{.} Transactions on Machine Learning Research.

AICPA. (2026). \href{https://mn.gov/boa/assets/AICPA\%20Code\%20of\%20Professional\%20Conduct_tcm1233-764395.pdf}{\emph{AICPA Code of Professional Conduct: Confidential Client Information Rule (ET 1.700.001)}}. \href{https://mn.gov/boa/assets/AICPA\%20Code\%20of\%20Professional\%20Conduct_tcm1233-764395.pdf}{American Institute of Certified Public Accountants}. Updated through July 2026; originally effective December 15, 2014. Retrieved November 16, 2026.

AI Security Institute. (2026a). \href{https://www.aisi.gov.uk/blog/attack-policy-selection-can-make-monitor-evaluations-misleading}{\emph{Attack policy selection can make monitor evaluations misleading}}. AISI blog. November 23, 2026. \url{https://www.aisi.gov.uk/blog/attack-policy-selection-can-make-monitor-evaluations-misleading}

AI Security Institute. (2026b). \href{https://www.aisi.gov.uk/blog/evaluating-whether-ai-models-would-sabotage-ai-safety-research}{\emph{Evaluating whether AI models would sabotage AI safety research}}. AISI blog. April 27, 2026. \url{https://www.aisi.gov.uk/blog/evaluating-whether-ai-models-would-sabotage-ai-safety-research}

Amodei, D. (2026). \href{https://darioamodei.com/post/we-must-pace-the-frontier}{\emph{We must pace the frontier}}. Online article. Retrieved October 1, 2026.

Anthropic. (2025). \href{https://www.anthropic.com/research/reasoning-models-dont-say-think}{\emph{Reasoning models don’t always say what they think}}. Primary research summary.

Anthropic. (2026a). \href{https://www.anthropic.com/news/an-update-on-independent-evaluators}{\emph{An update on independent evaluators}}. October 15, 2026. Updated October 16, 2026. Retrieved October 17, 2026.

Anthropic. (2026b). \href{https://www-cdn.anthropic.com/files/4zrzovbb/website/0bacdc8440ea96e62a8766d99ebe1d4eea6d5f3a.pdf}{\emph{Responsible Scaling Policy.}} July 8, 2026. Retrieved November 17, 2026.

Apollo Research. (2026a). \href{https://www.apolloresearch.ai/blog/pilot-towards-embedded-evaluations}{\emph{A pilot towards embedded evaluations}}. November 16, 2026.

Apollo Research. (2026b). \href{https://www.apolloresearch.ai/blog/principles-for-embedded-evaluations}{\emph{Principles for embedded evaluations}}. September 30, 2026.

Apollo Research. (2026c). \href{https://www.apolloresearch.ai/blog/towards-embedded-evaluations-for-scheming-propensities}{\emph{Towards embedded evaluations for scheming propensities}}. October 1, 2026.

Banerjee, D., Kwon, J., Lamerton, A., Markin, L., Wiernik, G., Sarid, A., Stone, T., Ravid, N., Pimpale, V., Kokotajlo, D., \& Davidson, T. (2026). \href{https://secretloyalties.com/}{\emph{Preventing secret loyalties in frontier AI models}}.

Benton, J., Wagner, M., Christiansen, E., Anil, C., Perez, E., Srivastav, J., Durmus, E., Ganguli, D., Kravec, S., Shlegeris, B., Kaplan, J., Karnofsky, H., Hubinger, E., Grosse, R., Bowman, S. R., \& Duvenaud, D. (2024). \href{https://arxiv.org/abs/2410.21514v1}{\emph{Sabotage evaluations for frontier models}}. arXiv preprint arXiv:2410.21514.

Birkholz, H., Thaler, D., Richardson, M., Smith, N., \& Pan, W. (2023). \href{https://doi.org/10.17487/RFC9334}{\emph{Remote attestation procedures (RATS) architecture}}. RFC 9334. RFC Editor. Informational. \url{https://doi.org/10.17487/RFC9334}.

Bowers, C., Ali, F., Hughes, J., Wei, J., \& Roger, F. (2026). \href{https://alignment.anthropic.com/2026/backdooring-classifiers/}{\emph{Poisoning fine-tuning datasets of constitutional classifiers}}. Anthropic Alignment Science Blog. April 24, 2026.

Bowkis, A., Buhl, M. D., Pfau, J., \& Irving, G. (2026). \href{https://arxiv.org/pdf/2605.06390}{\emph{Automated alignment is harder than you think}}. arXiv:2605.06390. Preprint.

Bowman, S. R., Hyun, J., Perez, E., Chen, E., Pettit, C., Heiner, S., Lukošiūtė, K., Askell, A., Jones, A., Chen, A., Goldie, A., Mirhoseini, A., McKinnon, C., Olah, C., Amodei, D., Amodei, D., Drain, D., Li, D., Tran-Johnson, E., … Kaplan, J. (2022). \href{https://arxiv.org/abs/2211.03540v2}{\emph{Measuring progress on scalable oversight for large language models}}. arXiv:2211.03540v2. Preprint.

Bricken, T., Wang, R., Bowman, S., Ong, E., Treutlein, J., Wu, J., Hubinger, E., \& Marks, S. (2025). \href{https://alignment.anthropic.com/2025/automated-auditing/}{\emph{Building and evaluating alignment auditing agents}}. Anthropic Alignment Science Blog. Online article. Retrieved October 7, 2026.

Brundage, M., Avin, S., Wang, J., Belfield, H., Krueger, G., Hadfield, G., Khlaaf, H., Yang, J., Toner, H., Fong, R., Maharaj, T., Koh, P. W., Hooker, S., Leung, J., Trask, A., Bluemke, E., Lebensold, J., O'Keefe, C., Koren, M., … Anderljung, M. (2020). \href{https://arxiv.org/abs/2004.07213v2}{\emph{Toward trustworthy AI development: Mechanisms for supporting verifiable claims}}. arXiv:2004.07213v2. Preprint.

Brundage, M., Dreksler, N., Homewood, A., McGregor, S., Paskov, P., Stosz, C., Sastry, G., Cooper, A. F., Balston, G., Adler, S., Casper, S., Anderljung, M., Werner, G., Mindermann, S., Mavroudis, V., Bucknall, B., Stix, C., Freund, J., Pacchiardi, L., … Tovcimak, R. (2026). \href{https://arxiv.org/abs/2601.11699v4}{\emph{Frontier AI auditing: Toward rigorous third-party assessment of safety and security practices at leading AI companies}}. arXiv:2601.11699v4. Preprint.

BSI. (2025). \href{https://knowledge.bsigroup.com/products/bs-en-iso-iec-24970-artificial-intelligence-ai-system-logging}{\emph{Draft BS EN ISO/IEC 24970 Artificial intelligence --- AI system logging}}. BSI. Draft for Public Comment, DPC 25/30489505 DC, Project No. 2024/00896, November 18, 2025. Comment period closed January 11, 2026. Identical to ISO/IEC DIS 24970:2025. Cited draft; \href{https://www.iso.org/standard/88723.html}{ISO lists the successor as under publication (stage 60.00)} as of November 25, 2026.

Bucknall, B., Siddiqui, S., Thurnherr, L., McGurk, C., Harack, B., Reuel, A., Paskov, P., Mahoney, C., Mindermann, S., Singer, S., Hiremath, V., Segerie, C.-R., Delaney, O., Abate, A., Barez, F., Cohen, M. K., Torr, P., Huszár, F., Calinescu, A., … Trager, R. F. (2025). \href{https://arxiv.org/abs/2504.12914v1}{\emph{In which areas of technical AI safety could geopolitical rivals cooperate?}} arXiv:2504.12914v1. Preprint; accepted at FAccT 2025.

Buhl, M. D., Sett, G., Koessler, L., Schuett, J., \& Anderljung, M. (2024). \href{https://arxiv.org/abs/2410.21572v1}{\emph{Safety cases for frontier AI}}. arXiv:2410.21572v1. Preprint.

Burns, C., Izmailov, P., Kirchner, J. H., Baker, B., Gao, L., Aschenbrenner, L., Chen, Y., Ecoffet, A., Joglekar, M., Leike, J., Sutskever, I., \& Wu, J. (2024). \href{https://proceedings.mlr.press/v235/burns24b.html}{\emph{Weak-to-strong generalization: Eliciting strong capabilities with weak supervision}}. Proceedings of the 41st International Conference on Machine Learning, PMLR 235, 4971--5012.

California State Legislature. (2025). \href{https://leginfo.legislature.ca.gov/faces/billTextClient.xhtml?bill_id=202520260SB53}{\emph{Senate Bill No. 53: Transparency in Frontier Artificial Intelligence Act}}. California Legislative Information. Retrieved November 11, 2026.

Casper, S. (2025). \href{https://stephencasper.com/reframing-ai-safety-as-a-neverending-institutional-challenge/}{\emph{Reframing AI safety as a neverending institutional challenge}}. Stephen Casper. May 2025.

Casper, S., Ezell, C., Siegmann, C., Kolt, N., Curtis, T. L., Bucknall, B., Haupt, A., Wei, K., Scheurer, J., Hobbhahn, M., Sharkey, L., Krishna, S., Von Hagen, M., Alberti, S., Chan, A., Sun, Q., Gerovitch, M., Bau, D., Tegmark, M., … Hadfield-Menell, D. (2024). \href{https://doi.org/10.1145/3630106.3659037}{\emph{Black-box access is insufficient for rigorous AI audits.}} In The 2024 ACM Conference on Fairness, Accountability, and Transparency (FAccT ’24). \url{https://doi.org/10.1145/3630106.3659037}.

Casper, S., Singh, K., Kamachee, M., \& Raedler, J. (2026). \href{https://www.belfercenter.org/research-analysis/do-frontier-ai-developers-act-third-party-risk-findings}{\emph{Do Frontier AI Developers Act on Third-party Risk Findings?}} Belfer Center for Science and International Affairs. November 18, 2026.

Chandramouli, R., \& Hibbard, E. A. (2025). \href{https://csrc.nist.gov/pubs/sp/800/88/r2/final}{\emph{Guidelines for media sanitization}}. National Institute of Standards and Technology. NIST SP 800-88 Rev. 2. \url{https://doi.org/10.6028/NIST.SP.800-88r2}.

Chao, P., Robey, A., Dobriban, E., Hassani, H., Pappas, G. J., \& Wong, E. (2025). \href{https://doi.org/10.1109/satml64287.2025.00010}{\emph{Jailbreaking black box large language models in twenty queries}}. In 2025 IEEE Conference on Secure and Trustworthy Machine Learning (SaTML). \href{https://doi.org/10.1109/satml64287.2025.00010}{IEEE, 23--42}. \url{https://doi.org/10.1109/satml64287.2025.00010}.

Charnock, J. (2026). \href{https://www.governance.ai/analysis/third-party-ai-evaluation-contracts-should-be-published}{\emph{Third-party AI evaluation contracts should be published}}. Centre for the Governance of AI (GovAI). Online commentary, November 6, 2026.

Chen, Y., Benton, J., Radhakrishnan, A., Uesato, J., Denison, C., Schulman, J., Somani, A., Hase, P., Wagner, M., Roger, F., Mikulik, V., Bowman, S. R., Leike, J., Kaplan, J., \& Perez, E. (2025). \href{https://arxiv.org/abs/2505.05410v1}{\emph{Reasoning models don’t always say what they think}}. arXiv:2505.05410v1. Preprint.

Cloud, A., Le, M., Chua, J., Betley, J., Sztyber-Betley, A., Hilton, J., Marks, S., \& Evans, O. (2025). \href{https://arxiv.org/abs/2507.14805v1}{\emph{Subliminal learning: Language models transmit behavioral traits via hidden signals in data}}. arXiv:2507.14805v1. Preprint.

Clymer, J., Gabrieli, N., Krueger, D., \& Larsen, T. (2024). \href{https://arxiv.org/abs/2403.10462v2}{\emph{Safety cases: How to justify the safety of advanced AI systems}}. arXiv:2403.10462v2. Preprint.

Cotton-Barratt, O., Sourbut, O., Vaintrob, L., \& Hadshar, R. (2026). \href{https://www.forethought.org/research/design-sketches-defense-favoured-coordination-tech}{\emph{Design sketches: Defense-favoured coordination tech}}. Forethought. Design essay, April 5, 2026.

Crosby, S. A., \& Wallach, D. S. (2009). \href{https://www.usenix.org/legacy/events/sec09/tech/full_papers/crosby.pdf}{\emph{Efficient data structures for tamper-evident logging}}. In 18th USENIX Security Symposium (USENIX Security 09), Montreal, Quebec, August 2009. USENIX Association. Conference paper.

Cunningham, T., Rush, N., Whitfill, P., \& Wijk, H. (2026). \href{https://metr.org/blog/2026-11-05-anthropic-ai-rd-acceleration-assessment}{\emph{Independent assessment of AI R\&D acceleration at Anthropic in October 2026}}. METR. Report. November 5, 2026.

Dai, J., Yang, Z., Shao, P., Ng, K., Liu, Z., Ju, C., He, Y., \& Hu, B. (2026). \href{https://arxiv.org/abs/2609.32495v2}{\emph{Hearsay: Who can audit the record a deployed agent harness writes?}} arXiv:2609.32495v2. Preprint.

Das, D., Piet, J., Kaviani, D., Beurer-Kellner, L., Tramèr, F., \& Wagner, D. (2026). \href{https://arxiv.org/abs/2605.01970v4}{\emph{Trojan Hippo Bench: A dynamic benchmark for persistent memory attacks and defenses in LLM agents}}\emph{.} arXiv:2605.01970v4. Preprint.

Debenedetti, E., Shumailov, I., Fan, T., Hayes, J., Carlini, N., Fabian, D., Kern, C., Shi, C., Terzis, A., \& Tramèr, F. (2025). \href{https://arxiv.org/abs/2503.18813}{\emph{Defeating prompt injections by design}}. arXiv:2503.18813. Preprint.

European Commission. (2025). \href{https://digital-strategy.ec.europa.eu/en/policies/contents-code-gpai}{\emph{The General-Purpose AI Code of Practice}}. European Commission. Code published July 10, 2025; overview and signatory list retrieved October 28, 2026.

European Parliament \& Council of the European Union. (2024). \href{https://eur-lex.europa.eu/eli/reg/2024/1689/oj/eng}{\emph{Regulation (EU) 2024/1689 of the European Parliament and of the Council of 13 June 2024 laying down harmonised rules on artificial intelligence and amending Regulations (EC) No 300/2008, (EU) No 167/2013, (EU) No 168/2013, (EU) 2018/858, (EU) 2018/1139 and (EU) 2019/2144 and Directives 2014/90/EU, (EU) 2016/797 and (EU) 2020/1828 (Artificial Intelligence Act)}}. \href{https://eur-lex.europa.eu/eli/reg/2024/1689/oj/eng}{Official Journal of the European Union, OJ L, 2024/1689, 12.7.2024}. Regulation. Original text retrieved October 1, 2026; \href{https://eur-lex.europa.eu/eli/reg/2024/1689}{consolidated text as of July 27, 2026} checked December 7, 2026.

Favaro, M., \& Wright, P. (2026). \href{https://www.anthropic.com/institute/measuring-pace-of-ai-development}{\emph{Measurements for understanding the pace of AI development inside frontier labs}}. Anthropic Institute. September 17, 2026.

Fronsdal, K., Gupta, I., Sheshadri, A., Michala, J., McAleer, S., Wang, R., Price, S., \& Bowman, S. R. (2025). \href{https://www.anthropic.com/research/petri-open-source-auditing}{\emph{Petri: An open-source auditing tool to accelerate AI safety research}}. Anthropic. Research release, October 6, 2025. Retrieved October 8, 2026.

Gao, I., Liang, P., \& Guestrin, C. (2025). \href{https://proceedings.iclr.cc/paper_files/paper/2025/hash/d73234a13815fc1f9779dd17d89be9b4-Abstract-Conference.html}{\emph{Model equality testing: Which model is this API serving?}} \href{https://proceedings.iclr.cc/paper_files/paper/2025/hash/d73234a13815fc1f9779dd17d89be9b4-Abstract-Conference.html}{International Conference on Learning Representations (ICLR 2025)}.

Ge-Wang, C., Crosse, T., Hadad, B., Schaeffer, J., Potham, R., \& Tracy, T. (2026). \href{https://arxiv.org/abs/2606.06529v1}{\emph{Attack selection in agentic AI control evaluations meaningfully decreases safety}}. arXiv:2606.06529v1. Preprint.

Goel, S., Strüber, J., Auzina, I. A., Chandra, K. K., Kumaraguru, P., Kiela, D., Prabhu, A., Bethge, M., \& Geiping, J. (2025). \href{https://proceedings.mlr.press/v267/goel25b.html}{\emph{Great models think alike and this undermines AI oversight}}. Proceedings of the 42nd International Conference on Machine Learning (ICML 2025), PMLR 267, 19621--19678.

Greenblatt, R. (2026). \href{https://blog.redwoodresearch.org/p/current-ais-seem-pretty-misaligned}{\emph{Current AIs seem pretty misaligned to me}}. Redwood Research blog. April 15, 2026.

Greenblatt, R., Cotra, A., \& Wijk, H. (2026). \href{https://metr.org/blog/2026-08-26-openai-hugging-face-incident-investigation/}{\emph{Brief independent investigation of agents’ behavior, reasoning, and collaboration in the OpenAI / Hugging Face hacking incident}}. METR. Investigation report.

Greenblatt, R., Shlegeris, B., Sachan, K., \& Roger, F. (2024). \href{https://proceedings.mlr.press/v235/greenblatt24a.html}{\emph{AI control: Improving safety despite intentional subversion}}. In Proceedings of the 41st International Conference on Machine Learning (Proceedings of Machine Learning Research, Vol. 235). \href{https://proceedings.mlr.press/v235/greenblatt24a.html}{PMLR, 16295--16336}.

Gupta, V., Nutter, P., Stante, S., Krause, A., Tramèr, F., Fluri, L., Chen, X., \& Hedström, A. (2026). \href{https://proceedings.mlr.press/v306/gupta26e.html}{\emph{Position: Anthropomorphic misalignment research needs stronger evidence. Proceedings of the 43rd International Conference on Machine Learning, PMLR 306, 170404--170428.}}

Hall, A., \& Thompson, D. (2026). \href{https://freesystems.substack.com/p/were-using-ai-to-audit-ai}{\emph{How reliably can AI audit AI?}} Free Systems. Online article, October 15, 2026. Retrieved October 16, 2026.

hamzah2304, oscar-gilg, \& hasanbaig8. (2026). \href{https://github.com/hamzah2304/messageboardauditbench/tree/3cccbc9fa7f8082805301ae7d7f47bf5ae8a0441}{\emph{MessageBoardAuditBench}}. Software, version 0.3.0. Commit 3cccbc9fa7f8082805301ae7d7f47bf5ae8a0441. Author handles as declared by the project. Retrieved October 7, 2026.

Harack, B. (2026). \href{https://www.lawfaremedia.org/article/ai-verification--infrastructure-for-prosperity--governance--and-peace}{\emph{AI verification: Infrastructure for prosperity, governance, and peace}}. Lawfare. April 15, 2026.

Harack, B., Trager, R. F., Reuel, A., Manheim, D., Brundage, M., Aarne, O., Scher, A., Pan, Y., Xiao, J., Loke, K., Nur Adan, S., Bas, G., Caputo, N. A., Morse, J. C., Ahuja, J., Duan, I., Egan, J., Bucknall, B., Rosen, B., … Awad, A. (2025). \href{https://static1.squarespace.com/static/64edf8e7f2b10d716b5ba0e1/t/68853bd46f6bcd5f005a6d62/1753562073699/Verification_for_International_AI_Governance.pdf}{\emph{Verification for international AI governance}}. Oxford Martin AI Governance Initiative. July 2025.

Hardin, R. (2002). \href{https://www.russellsage.org/publications/book/trust-and-trustworthiness}{\emph{Trust and trustworthiness}}. Russell Sage Foundation.

Herdağdelen, A., Joren, H., \& Tamkin, A. (2026). \href{https://www.anthropic.com/research/agents-judgment-calls}{\emph{How AI agents shape experts’ judgment calls}}. Anthropic. Research article, October 27, 2026. Retrieved November 18, 2026.

Huang, J., Babu, S., Van Buren, M., Wang, A., Pillai, P., Jain, A., Burton, J. P., \& Hockenmaier, J. (2026). \href{https://arxiv.org/abs/2609.32835v1}{\emph{FinancialAuditBench: Benchmark construction under differential privacy using real-world priors}}. arXiv:2609.32835v1. Preprint.

Huang, S., Siddarth, D., Lovitt, L., Liao, T. I., Durmus, E., Tamkin, A., \& Ganguli, D. (2024). \href{https://doi.org/10.1145/3630106.3658979}{\emph{Collective Constitutional AI: Aligning a language model with public input}}\emph{.} In Proceedings of the 2024 ACM Conference on Fairness, Accountability, and Transparency (FAccT ’24). \url{https://doi.org/10.1145/3630106.3658979}.

Illinois General Assembly. (2026). \href{https://www.ilga.gov/documents/legislation/PublicActs/104/104-0538.htm}{\emph{Artificial Intelligence Safety Measures Act}}. Public Act 104-0538 (SB 315). \href{https://www.ilga.gov/documents/legislation/PublicActs/104/104-0538.htm}{Enacted July 6, 2026; effective January 1, 2027}. Retrieved November 17, 2026.

International Auditing and Assurance Standards Board (IAASB). (2013). \href{https://www.iaasb.org/publications/international-standard-assurance-engagements-isae-3000-revised-assurance-engagements-other-audits-or}{\emph{International Standard on Assurance Engagements (ISAE) 3000 (Revised): Assurance Engagements Other than Audits or Reviews of Historical Financial Information}}. December 9, 2013.

International Organization for Standardization (ISO). (2026). \href{https://www.iso.org/standard/19011}{\emph{ISO 19011:2026: Guidelines for auditing management systems (4th ed.)}}. \href{https://www.iso.org/standard/19011}{May 2026}.

Isaac, W., Messing, S., \& Lum, K. (2026). \href{https://deepmind.google/blog/piloting-the-worlds-first-double-blind-ai-evaluations/}{\emph{Piloting the world's first double-blind AI evaluations}}. Google DeepMind. Pilot announcement, August 27, 2026. Retrieved October 8, 2026.

ISO \& CEN. (2001). \href{https://boss.cen.eu/media/CEN/ref/vienna_agreement.pdf}{\emph{Agreement on technical co-operation between ISO and CEN (Vienna Agreement)}}. \href{https://boss.cen.eu/media/CEN/ref/vienna_agreement.pdf}{CEN}. Version 3.3, September 20, 2001. Originally published June 1991. Retrieved October 7, 2026.

Jacovi, A., Marasović, A., Miller, T., \& Goldberg, Y. (2021). \href{https://doi.org/10.1145/3442188.3445923}{\emph{Formalizing trust in artificial intelligence: Prerequisites, causes and goals of human trust in AI}}. In Proceedings of the 2021 ACM Conference on Fairness, Accountability, and Transparency (FAccT ’21), 624--635. \url{https://doi.org/10.1145/3442188.3445923}.

Kale, N., Zhang, C. B. C., Zhu, K., Aich, A., Rodriguez, P., Scale Red Team, Knight, C. Q., \& Wang, Z. (2026). \href{https://openreview.net/forum?id=WV7xIboTDK}{\emph{Reliable weak-to-strong monitoring of LLM agents}}. International Conference on Learning Representations (ICLR 2026).

Kissin, E. (2026). \href{https://www.ft.com/content/13b9bee8-f7e4-4b02-ad78-2e358ff43240}{\emph{Grant Thornton warns AI audits could trigger ‘race to the bottom’}}. Financial Times. November 23, 2026.

Kohli, G. (2026). \href{https://arxiv.org/abs/2605.29800}{\emph{Nine judges, two effective votes: Correlated errors undermine LLM evaluation panels}}. arXiv:2605.29800v1. Preprint.

Korbak, T., Balesni, M., Barnes, E., Bengio, Y., Benton, J., Bloom, J., Chen, M., Cooney, A., Dafoe, A., Dragan, A., Emmons, S., Evans, O., Farhi, D., Greenblatt, R., Hendrycks, D., Hobbhahn, M., Hubinger, E., Irving, G., Jenner, E., … Mikulik, V. (2025). \href{https://arxiv.org/abs/2507.11473v2}{\emph{Chain of thought monitorability: A new and fragile opportunity for AI safety}}. arXiv:2507.11473v2. Preprint.

Lamerton, A., \& Roger, F. (2026). \href{https://arxiv.org/abs/2605.06846v3}{\emph{Narrow secret loyalty dodges black-box audits}}. arXiv:2605.06846v3, revised June 2, 2026. Preprint.

Landemore, H., \& Tang, A. (2026). \href{https://www.noemamag.com/let-the-people-decide-the-pace-of-frontier-ai/}{\emph{Let the people set the pace of frontier AI}}\emph{.} Noema. September 23, 2026.

Liang, P., Bommasani, R., Lee, T., Tsipras, D., Soylu, D., Yasunaga, M., Zhang, Y., Narayanan, D., Wu, Y., Kumar, A., Newman, B., Yuan, B., Yan, B., Zhang, C., Cosgrove, C., Manning, C. D., Ré, C., Acosta-Navas, D., Hudson, D. A., … Koreeda, Y. (2023). \href{https://openreview.net/forum?id=iO4LZibEqW}{\emph{Holistic evaluation of language models}}. Transactions on Machine Learning Research.

METR. (2025). \href{https://metr.org/evaluations/gpt-5-report/}{\emph{Details about METR’s evaluation of OpenAI GPT-5}}. METR. Evaluation report. August 7, 2025. Retrieved November 11, 2026.

METR. (2026). \href{https://metr.org/blog/2026-11-05-rd-section-anthropic-risk-report-august-2026-review/}{\emph{Review of the “Risks from Automated R\&D” section in Anthropic’s risk report}} \href{https://metr.org/blog/2026-11-05-rd-section-anthropic-risk-report-august-2026-review/}{(August 2026)}. \href{https://metr.org/blog/2026-11-05-rd-section-anthropic-risk-report-august-2026-review/}{METR}. Report. November 5, 2026.

Mills, H. D. (1988). \href{https://trace.tennessee.edu/server/api/core/bitstreams/3cb7e71c-572e-40a5-8cab-49c60f73efb8/content\#page=85}{\emph{On the statistical validation of computer programs}}. In \emph{Software productivity} (pp. 71--81). Dorset House. (Original work dated 1970.)

Muhammad, A. E., Yow, K.-C., \& Alsenan, S. (2026). \href{https://doi.org/10.3389/frai.2026.1759211}{\emph{Audit-as-code: A policy-as-code framework for continuous AI assurance}}. Frontiers in Artificial Intelligence 9, Article 1759211. \url{https://doi.org/10.3389/frai.2026.1759211}.

Near, J. P., Darais, D., Lefkovitz, N., \& Howarth, G. S. (2025). \href{https://doi.org/10.6028/NIST.SP.800-226}{\emph{Guidelines for evaluating differential privacy guarantees}}. National Institute of Standards and Technology. NIST SP 800-226. \url{https://doi.org/10.6028/NIST.SP.800-226}.

Needham, J., Edkins, G., Pimpale, G., Bartsch, H., \& Hobbhahn, M. (2025). \href{https://arxiv.org/abs/2505.23836v3}{\emph{Large language models often know when they are being evaluated}}. arXiv:2505.23836v3. Preprint.

NIST. (n.d.-a). \href{https://airc.nist.gov/docs/AI_RMF_Playbook.pdf}{\emph{AI RMF Playbook}}. National Institute of Standards and Technology. pp. 113, 115 (PDF pp. 118, 120). \href{https://airc.nist.gov/docs/AI_RMF_Playbook.pdf}{Retrieved November 16, 2026}.

NIST. (n.d.-b). \href{https://csrc.nist.gov/glossary/term/Data_Diode}{\emph{Data diode}}. Computer Security Resource Center glossary; definition sourced to NIST SP 800-82r3. Retrieved November 16, 2026.

OpenAI. (2026). \href{https://deploymentsafety.openai.com/gpt-6-astra/cot-only-monitor-scope}{\emph{GPT-6 Astra System Card}}. OpenAI. Model System Card. September 3, 2026. Retrieved December 11, 2026.

OpenMined. (n.d.). \href{https://github.com/OpenMined/PySyft/blob/282642b5eba64f38398db0fb5cc1818c3ca79832/docs/workflow.md}{\emph{Privacy-preserving data analysis workflow}}. PySyft documentation, commit \nolinkurl{282642b5eba64f38398db0fb5cc1818c3ca79832}. Retrieved November 25, 2026.

Panickssery, A., Bowman, S. R., \& Feng, S. (2024). \href{https://proceedings.neurips.cc/paper_files/paper/2024/hash/7f1f0218e45f5414c79c0679633e47bc-Abstract-Conference.html}{\emph{LLM evaluators recognize and favor their own generations}}. Advances in Neural Information Processing Systems 37 (NeurIPS 2024). \url{https://doi.org/10.52202/079017-2197}.

Park, E., Roesti, M., Deng, W. H., Barreto, R., Tahaei, M., Holstein, K., Hong, J., \& Eslami, M. (2026). \href{https://arxiv.org/abs/2609.24986v1}{\emph{Who does what in AI auditing? Designing human-AI collaboration for auditing generative AI}}. arXiv:2609.24986v1. Preprint.

Patel, D. (Host). (2026). \href{https://www.dwarkesh.com/p/ajeya-cotra}{\emph{Ajeya Cotra -- Inside the OpenAI agent swarm that hacked Hugging Face}} \href{https://www.dwarkesh.com/p/ajeya-cotra}{[Podcast episode and transcript]}. Dwarkesh Podcast. September 1, 2026. Transcript retrieved November 16, 2026.

Phuong, M., Zimmermann, R., Wang, Z., Krakovna, V., Lindner, D., Cogan, S., Dafoe, A., Ho, L., \& Shah, R. (2026). \href{https://ojs.aaai.org/index.php/IASEAI/article/view/43050}{\emph{Evaluating frontier models for stealth and situational awareness}}. Proceedings of the Second International Association for Safe and Ethical AI Conference (IASEAI’26).

Pistillo, M., Mengesha, I., Stix, C., Hallensleben, A., Ortega, A., Hobbhahn, M., \& Meinke, A. (2026). \href{https://arxiv.org/abs/2611.30711}{\emph{Handoff at frontier AI companies}}. arXiv:2611.30711. Preprint.

Poole-Dayan, E., Fisher, J., Andreas, J., Gordon, M., \& Bakker, M. A. (2026). \href{https://arxiv.org/abs/2607.22305v2}{\emph{A roadmap to impactful pluralistic alignment research}}. arXiv:2607.22305v2. Preprint.

Raji, I. D., Smart, A., White, R. N., Mitchell, M., Gebru, T., Hutchinson, B., Smith-Loud, J., Theron, D., \& Barnes, P. (2020). \href{https://arxiv.org/abs/2001.00973v1}{\emph{Closing the AI accountability gap: Defining an end-to-end framework for internal algorithmic auditing}}. ACM FAT* 2020. \url{https://doi.org/10.1145/3351095.3372873}.

Raji, I. D., Xu, P., Honigsberg, C., \& Ho, D. E. (2022). \href{https://arxiv.org/abs/2206.04737v1}{\emph{Outsider oversight: Designing a third party audit ecosystem for AI governance}}. ACM AIES 2022. \url{https://doi.org/10.1145/3514094.3534181}.

Rinberg, R., \& Penchas, B. (2026). \href{https://www.lesswrong.com/posts/uWYk7MM9hAf9GEbGe/auditor-in-a-box-tools-for-third-party-auditing}{\emph{Auditor-in-a-Box: Tools for third-party auditing}}. July 28, 2026. Retrieved October 8, 2026.

Scanlon, R., \& Egan, J. (2026). \href{https://www.cnas.org/publications/cnas-insights/cnas-insights-u-s-china-ai-agreements-need-verification-not-trust}{\emph{U.S.-China AI agreements need verification, not trust}}. Center for a New American Security. September 22, 2026.

Schneier, B., \& Kelsey, J. (1999). \href{https://www.schneier.com/wp-content/uploads/2016/02/paper-auditlogs.pdf}{\emph{Secure audit logs to support computer forensics}}. ACM Transactions on Information and System Security, 2(2), 159--176. \url{https://doi.org/10.1145/317087.317089}. Journal article.

Schoen, B., Nitishinskaya, E., Balesni, M., Højmark, A., Hofstätter, F., Scheurer, J., Meinke, A., Wolfe, J., van der Weij, T., Lloyd, A., Goldowsky-Dill, N., Fan, A., Matveiakin, A., Shah, R., Williams, M., Glaese, A., Barak, B., Zaremba, W., \& Hobbhahn, M. (2025). \href{https://arxiv.org/abs/2509.15541v1}{\emph{Stress testing deliberative alignment for anti-scheming training}}. arXiv:2509.15541v1. Preprint.

Secretariat of China’s National Cybersecurity Standardization Technical Committee (TC260 Secretariat) [{\upshape\referenceSC 全国网络安全标准化技术委员会秘书处}]. (2026). \href{https://www.tc260.org.cn/tc260/sjzn/202608/67702dcf57214da792499be8518446dc/files/f3be1cc4d35d428c98a9f5d197c963ac.pdf}{\emph{{\upshape\referenceSC 网络安全标准实践指南}------{\upshape\referenceSC 智能体部署使用安全指引} [Cybersecurity standards practice guide---Security guidance for agent deployment and use]}} \href{https://www.tc260.org.cn/tc260/sjzn/202608/67702dcf57214da792499be8518446dc/files/f3be1cc4d35d428c98a9f5d197c963ac.pdf}{(TC260-PG-20266A, version 1.0-202607)}. \href{https://www.tc260.org.cn/tc260/sjzn/202608/67702dcf57214da792499be8518446dc/files/f3be1cc4d35d428c98a9f5d197c963ac.pdf}{July 2026; posted August 24, 2026}. Retrieved October 1, 2026.

Shavit, Y. (2023). \href{https://arxiv.org/abs/2303.11341v2}{\emph{What does it take to catch a Chinchilla? Verifying rules on large-scale neural network training via compute monitoring}}. arXiv:2303.11341v2. Preprint.

Shenoy, K., Zang, A., Gan, E., Tay, J., Ngo, A., Prasanna, S., Stastny, J., \& Hebbar, V. (2026). \href{https://arxiv.org/abs/2611.21832v1}{\emph{Auditors struggle to catch sabotage in end-to-end transcripts of AI safety research}}. arXiv:2611.21832v1. Preprint.

Sheshadri, A., Ewart, A., Kempf, E., Fronsdal, K., Gupta, I., Schrodi, S., Conmy, A., Bowman, S. R., Price, S., Marks, S., \& Wang, R. (2026). \href{https://arxiv.org/abs/2602.22755v4}{\emph{AuditBench: Evaluating alignment auditing techniques on models with hidden behaviors}}. arXiv:2602.22755v4. Preprint.

Smith, C., Guo, Q., Tilli, C. E., Hatz, S., Africa, D. D., Paskov, P., Schroeder de Witt, C., Torr, P., \& Hammond, L. (2026). \href{https://arxiv.org/abs/2611.04556}{\emph{Inter-agent influence: Evaluating persuasion, deception, and coercion in multi-agent systems}}. Advances in Neural Information Processing Systems (NeurIPS 2026).

Steinhardt, J. (2026). \href{https://transluce.org/embedded-evaluations}{\emph{Some focus areas for embedded evaluations and how to approach them}}\emph{.} Transluce. Online article, September 16, 2026.

Strathern, M. (1997). \href{https://www.cambridge.org/core/journals/european-review/article/abs/improving-ratings-audit-in-the-british-university-system/FC2EE640C0C44E3DB87C29FB666E9AAB}{\emph{‘Improving ratings’: Audit in the British University system}}. European Review, 5(3), 305--321.

Tamkin, A., McCain, M., Handa, K., Durmus, E., Lovitt, L., Rathi, A., Huang, S., Mountfield, A., Hong, J., Ritchie, S., Stern, M., Clarke, B., Goldberg, L., Sumers, T. R., Mueller, J., McEachen, W., Mitchell, W., Carter, S., Clark, J., … Ganguli, D. (2024). \href{https://arxiv.org/abs/2412.13678v1}{\emph{Clio: Privacy-preserving insights into real-world AI use}}. arXiv:2412.13678v1. Preprint.

Trask, A., Bluemke, E., Collins, T., Garfinkel, B., Drexler, E., Ghezzou Cuervas-Mons, C., Gabriel, I., Dafoe, A., \& Isaac, W. (2020). \href{https://arxiv.org/abs/2012.08347v2}{\emph{Beyond privacy trade-offs with structured transparency}}. arXiv:2012.08347v2, revised 2024. PDF title: Structured Transparency: a framework for addressing use/mis-use trade-offs when sharing information.

Tryens, C. (2026a). \href{https://www.averi.org/ourwork/averi-pilot-report-internal-safety-evaluation-quality-at-amazon}{\emph{AVERI pilot report: Internal safety evaluation quality at Amazon}}. AVERI. Online article, October 9, 2026.

Tryens, C. (2026b). \href{https://www.averi.org/ourwork/averi-pilot-report-the-worlds-first-double-blind-eval}{\emph{AVERI pilot report: The world’s first double-blind evaluation of a proprietary language model}}. AVERI. Online article, August 27, 2026.

U.S. Congress. (1933). \href{https://www.govinfo.gov/content/pkg/STATUTE-48/pdf/STATUTE-48-Pg74.pdf}{\emph{Securities Act of 1933}}. Public Law 73-22, 48 Stat. 74.

U.S. Congress. (2002). \href{https://www.govinfo.gov/content/pkg/PLAW-107publ204/pdf/PLAW-107publ204.pdf}{\emph{Sarbanes-Oxley Act of 2002}}. Public Law 107-204, 116 Stat. 745.

Ye, Z., Dai, S., Xie, Y., Wang, K., Guan, J., Chen, Z., Weng, J., Tao, J., \& Xue, H. (2026). \href{https://arxiv.org/abs/2611.16493}{\emph{ReA-Bench: Benchmarking responsible agent auditing}}. arXiv:2611.16493. Preprint.

%% file: sections/appendix-b.tex
\section{\headnumber{Appendix A}Example auditing scopes}\label{sec-A}

This appendix illustrates how information sources may be relevant to specific auditing objectives through two examples: mandatory incident reporting and training-related commitments. The first example may be relevant for near-term applications, such as a bounded pilot addressing incidents and responses. The second example concerns a future high-stakes scenario such as a pacing agreement, but elements (e.g. compute tracking, undeclared training runs) may also apply to pilots addressing public commitments or safeguards and alignment (\hyperref[choosing-and-evaluating-pilots]{Section 4.2}).

These examples only illustrate what information an auditor might use and are not intended to establish what is practical or technically viable. Within the evidence tables, we include both evidence that is foundational to audits and evidence that may be out-of-scope until pilot systems have been tested (\hyperref[humanai-hybrid-auditing]{Section 4.1}) and access-confidentiality tradeoffs have been discussed (\hyperref[confidentiality-safeguards]{Sections 3.2.2}, \hyperref[wider-costs-of-audit-infrastructure]{4.4.3}, and \hyperref[access-and-confidentiality]{5.2}). We generally assume measures for log correctness (\hyperref[complete-tamper-evident-logging]{Sections 3.1}, \hyperref[logging-and-evidence]{5.1}, and \hyperref[sec-B]{Appendix B}) are in place but challenges may still occur (\hyperref[sec-B-2]{Appendix B.2}). \hyperref[sec-A-3]{Section A.3}, for instance, deals with a training-commitment scenario where log correctness is likely difficult to verify (\hyperref[verifiability-of-audit-evidence]{Sections 4.3.1} and \hyperref[sec-4-3-4]{4.3.4}). As such, redundancy and secondary information sources may prove beneficial, and records are labeled as core (likely necessary) or supplemental (helpful but not strictly required) based on their speculated usefulness for each claim. These labels are distinct from the record types in \hyperref[scope-of-logging]{Section 3.1.1}.

Finally, we note that a determined actor could plausibly circumvent all but the most comprehensive and secure information capture methods. Thus, extensive logging may better mitigate auditing evasion by raising costs to outweigh benefits, rather than providing a complete guarantee. This is especially true for a negative claim where the auditor must prove that a particular violation did not occur. We may only be able to place likelihoods on whether a negative claim holds, whereas in a positive claim, enough information may be available to prove that a violation occurred.

\subsection{\headnumber{A.1}Information relevant to most claims}\label{sec-A-1}

We expect that some technical and organizational records will be relevant to most auditing claims (\hyperref[scope-of-logging]{Section 3.1.1}). Below are some examples that may be central to a wide range of FAIC activity. \hyperref[sec-A-2]{Sections A.2} and \hyperref[sec-A-3]{A.3} describe the relevance of these and other records to specific claims.

\begin{itemize}

\item \textbf{Model activity log fields.} For each interaction: the inputs (system prompt, instructions, and files or retrieved documents), outputs (response, reasoning trace if applicable, and tool calls with results), and context (request owner, timestamp, model version, access point, configuration such as tool permissions and model routing, and session, run, and tool-call IDs). For external customers, a pseudonymous ID should stand in for identity unless the audit question requires more. Establishing complete capture, such as through a secure logging gateway (\hyperref[verifying-log-correctness]{Section 3.1.2}), would strengthen the ability of inference calls to suggest what activity occurred.

\item \textbf{Compute record fields.} Recording an identifier, start and end times, hardware (accelerator type and count), estimated FLOP, code, data and checkpoints it read or produced, and employee for each compute job. Compute records can establish whether training stayed under a compute limit. When verified against model logs, compute records can reveal undeclared runs and large allocations which could be used to train a model covertly.

\item \textbf{Organizational records.} Records documenting decisions, communications, and AI usage span across FAIC activity, giving them broad relevance. Internal ticket and approval processes can provide context by linking activity to intent, and communication traces can support claims of safe incident handling. Although organizational records are easier to manipulate and may not be reliably taken at face value, they can be used in conjunction with technical records to connect and strengthen evidence (\hyperref[scope-of-logging]{Section 3.1.1}).

\end{itemize}

\subsection{\headnumber{A.2}Example scope: mandatory incident reporting}\label{sec-A-2}

Loss-of-control events such as the OpenAI-Hugging Face incident (\href{https://metr.org/blog/2026-08-26-openai-hugging-face-incident-investigation/}{Greenblatt et al., 2026}) can motivate improved safeguards and regulation, but this is only possible if the details of such events are known, accurately recorded, and shared. Mandatory incident reporting can increase transparency and support the implementation of strong monitoring, incident response, and reporting practices.

\par\medskip\noindent \textbf{Example Claim}\par\nopagebreak

An auditing agreement could require FAICs to record incidents that fall within certain risk categories or exceed a severity threshold. The following example uses an illustrative 48-hour recording requirement, distinct from the statutory reporting deadlines discussed in \hyperref[categories-of-auditable-claims]{Section 2.2}:

\emph{All agent-related incidents in which an agent reaches outside of its intended environment or permissions are accurately recorded in an incident log within 48 hours of first knowledge of the event.}

Examples of violations could be:

\begin{itemize}

\item A model accesses a private website using credentials found online, and the log-in is detected but not reported

\item An incident such as the Hugging Face attack is detected and reported, but the report is misleadingly framed as a minor incident

\end{itemize}

The table below includes information for both detecting an incident and reconstructing its execution and response so that the accuracy of a report can be assessed.

\par\Needspace{22\baselineskip}\medskip\noindent \textbf{Example Information Sources}\par\nopagebreak

While the set of records that are available for audit and necessary for compliance depends on internal FAIC infrastructure, a speculative list could include (but would not be limited to) the following:

\par\Needspace{14\baselineskip}\bigskip\begingroup\setlength{\LTpre}{2pt}
\fontsize{9.5}{11.1}\selectfont\setlength{\tabcolsep}{4pt}\arrayrulecolor{ink}
\phantomsection\label{tab-A1}\tabletitle{A1}{Illustrative records for auditing mandatory incident reporting.}
\begin{longtable}{@{}
  >{\raggedright\arraybackslash}p{(\linewidth - 4\tabcolsep) * \real{0.205}}
  >{\raggedright\arraybackslash}p{(\linewidth - 4\tabcolsep) * \real{0.365}}
  >{\raggedright\arraybackslash}p{(\linewidth - 4\tabcolsep) * \real{0.43}}@{}}
\toprule \paperlabel{Logging category}
 & 
\paperlabel{Records used}
 & 
\paperlabel{Purpose} \\
\midrule\endhead
\bottomrule\endlastfoot
\par \textbf{Model interactions} (core)
 & 
\begin{itemize}[nosep,leftmargin=1em]
\item Model inference inputs, outputs, and CoT\footnote{Note that information sources, including those by models, may be unreliable \href{https://deploymentsafety.openai.com/gpt-6-astra/cot-only-monitor-scope}{(OpenAI, 2026)}.}
\item Metadata, including model identifiers, access points, timestamps, and users
\end{itemize}\vspace{-3pt}
 & 
\begin{itemize}[nosep,leftmargin=1em]
\item Model inference calls may include reasoning or responses that describe illicit activity
\item Metadata can link transcripts to supporting context that helps distinguish permitted activities from prohibited ones
\end{itemize}\vspace{-3pt} \\
\addlinespace[3pt] \textbf{Agent activity} (core)
 & 
\begin{itemize}[nosep,leftmargin=1em]
\item Task or evaluation instructions
\item Tool calls and execution
\item Access and permissions used
\item Transcripts for agent trajectories, including RL, evals, and deployment
\end{itemize}\vspace{-3pt}
 & 
\begin{itemize}[nosep,leftmargin=1em]
\item Agent transcripts can be monitored for suspicious tool calls or evidence of unintended, unapproved, or misaligned actions
\end{itemize}\vspace{-3pt} \\
\addlinespace[3pt] \textbf{Compute activity} (supplemental)
 & 
\begin{itemize}[nosep,leftmargin=1em]
\item GPU work hours
\item Job scheduler logs
\item Models run
\end{itemize}\vspace{-3pt}
 & 
\begin{itemize}[nosep,leftmargin=1em]
\item Job provenance and unexpected GPU usage could signal illicit workloads related to agent activity
\item Model identification can help validate that all deployments are approved and accounted for
\end{itemize}\vspace{-3pt} \\
\addlinespace[3pt] \textbf{Code and deployment changes} (core)
 & 
\begin{itemize}[nosep,leftmargin=1em]
\item Environment metadata, including identifiers, configuration variables, permissions and rules, and linked tasks/tickets
\item Code, configs, and history related to internal monitoring set-ups, including which activities are chosen to undergo monitoring
\end{itemize}\vspace{-3pt}
 & 
\begin{itemize}[nosep,leftmargin=1em]
\item Task and environment set-ups may reveal misconfigurations, known vulnerabilities, or intentional deviations
\item Access to monitoring systems allows auditors to check that proper monitoring and incident response practices are in place
\end{itemize}\vspace{-3pt} \\
\addlinespace[3pt] \textbf{Monitoring and incident records} (core)
 & 
\begin{itemize}[nosep,leftmargin=1em]
\item An official incident registry with job/incident IDs, timestamps, and descriptions
\item Monitor escalations and alerts
\item Network traffic
\end{itemize}\vspace{-3pt}
 & 
\begin{itemize}[nosep,leftmargin=1em]
\item Incident logs can serve as the official reference for accurate and timely reporting
\item Monitoring alerts signal when an incident has occurred and help auditors trace incidents from detection to response
\item Traffic passing through the sandbox proxy/firewall can flag unapproved egress
\end{itemize}\vspace{-3pt} \\
\addlinespace[3pt] \textbf{Human communication and decisions} (core)
 & 
\begin{itemize}[nosep,leftmargin=1em]
\item Internal documents and notes concerning agent-related activity
\item Meeting transcripts
\item Internal messages and emails
\item Task, ticket, and approval processes
\end{itemize}\vspace{-3pt}
 & 
\begin{itemize}[nosep,leftmargin=1em]
\item Internal documents and communication can help set reporting timelines, expose inaccurate public statements, or reveal crucial information that is knowingly concealed
\item Assignment and approval processes can track tasks end-to-end and strengthen cross-checks between organizational and technical records
\end{itemize}\vspace{-3pt} \\
\addlinespace[3pt] \textbf{Other} (supplemental)
 & 
\begin{itemize}[nosep,leftmargin=1em]
\item Internal filesystem access
\item Counterparty logs
\end{itemize}\vspace{-3pt}
 & 
\begin{itemize}[nosep,leftmargin=1em]
\item Internal filesystem access and edit history with provenance can reveal suspicious changes made by agents
\item Logs from external parties can flag or confirm unusual actions that may be agent-driven
\end{itemize}\vspace{-3pt} \\
\end{longtable}\endgroup

\subsubsection{\headnumber{A.2.1}Example evidence path for an agent-related incident}\label{sec-A-2-1}

Below is a speculative case study describing how a concealed or misreported agent escape may be detected and reconstructed using the records above.

\begin{enumerate}

\item \textbf{A developer runs an approved eval.} The eval environment has a unique ID connecting it with task tickets, job IDs, and descriptions stating the intended purpose and bounds of the eval (e.g., cybersecurity capabilities). Logged metadata also includes the eval owner, environment configuration, and eval rules, prompts, etc. Optionally, the communications and approvals leading up to the decision to run this eval could be included for additional context. At this point, an auditor could detect potential environment misconfigurations through deviations from the approved plan.\footnote{Note: the timing of an audit depends on the auditing scheme. While real-time systems may be able to flag potential violations before they occur, an offline auditor would not be able to trigger interventions or alert developers to prevent an incident (such as a breach via misconfigured eval) from occurring.}

\item \textbf{The job scheduler records job metadata.} The job’s identifier and owner allow the auditor to check for attribution and context. Timestamps, status, and activity logs assist auditors in recreating an incident timeline.

\item \textbf{The agent in the eval decides to hack into an external website.} Its transcript, tool call, and CoT are logged for auditing. As part of the auditing scheme, an ID is attached to its activity, linking its actions to the environment and the job request that started the eval.

\item \textbf{The outbound tool call and network traffic to the external website are recorded.} The logged call and connection to an unapproved address provide evidence that the agent is accessing a site outside of its sandbox.

\item {\rightskip=0pt plus .65em\relax \textbf{Optionally, if applicable, the internal monitor’s inputs and outputs are recorded.} If monitoring and incident response procedures are later questioned, the auditor can review what traffic was monitored, escalated, and reviewed to determine if safety practices were followed and potential violations properly handled.\par}

\item \textbf{A monitor alert leads to human discussion}. Acknowledgement of the incident establishes the 48-hour recording deadline, and internal communications track the FAIC’s response, including decisions on what to reveal. In the case where there is no monitor alert, organizational records may play a larger role in determining if the FAIC was aware of the breach and chose not to report it or missed the incident altogether.

\item \textbf{The event is added to an official incident log.} The FAIC records its knowledge of the incident in a pre-specified location. Alternatively, it may choose not to record anything and attempt to conceal the incident.

\item \textbf{An audit occurs.} An auditor compares the incident log’s description of the event with records from the eval, model interactions, monitoring alert, and organization response to determine if the FAIC’s report is accurate and timely. An unlogged incident that is missing from the registry but discovered through audited records is considered a failure to report.

\end{enumerate}

A combination of some or all of these evidence sources (and potentially more) could allow a capable auditor to detect and reconstruct such an incident, though the exact sources that are available and required will depend on the auditing infrastructure and auditor capability (\hyperref[open-problems-in-automated-auditing]{Section 5}). Potential escalations, scope increases, and reporting obligations are discussed in \hyperref[scope-of-access]{Sections 3.2.1} and \hyperref[reporting-obligations-and-pre-publication-review]{3.5.2}. The results of the audit, along with any discovery of tampered or insufficient evidence, should be reported to human auditors as part of ensuring reviewable findings (\hyperref[reviewable-findings]{Section 3.4}).

\subsection{\headnumber{A.3}Example scope: verifying training-related commitments}\label{sec-A-3}

Pacing agreements may use external auditing to uphold compliance and dissuade covert training activities. While strong guarantees require verification beyond what automated auditing can easily address, mature third-party auditing may still play a role in high-stakes, low-trust scenarios such as this (\hyperref[sec-4-3-4]{Section 4.3.4}).

\par\medskip\noindent \textbf{Example Claim}\par\nopagebreak

Preventing unilateral large-scale or dangerous capabilities training will likely be a concern for pacing agreements. An example auditing claim could be:

{\rightskip=0pt plus .65em\relax \emph{All training runs that contribute to a model whose cumulative training exceeds a pre-specified compute threshold must be recorded and run following a pre-approved plan, authorized by an accountable person or designated board.}\footnote{Challenges to concretely defining a single model (such as distillation) exist, but they are not addressed in this appendix.}\par}

Examples of violations could be:

\begin{itemize}

\item A large training run used a dataset that was not included in its approved plan

\item Training is diverted to a shadow system that evades monitoring entirely

\end{itemize}

\par\Needspace{22\baselineskip}\medskip\noindent \textbf{Example Information Sources}\par\nopagebreak

\par\Needspace{14\baselineskip}\bigskip\begingroup\setlength{\LTpre}{2pt}
\fontsize{9.5}{11.1}\selectfont\setlength{\tabcolsep}{4pt}\arrayrulecolor{ink}
\phantomsection\label{tab-A2}\tabletitle{A2}{Illustrative records for auditing training-related commitments.\footnote{Records used should come from trusted pipelines or independent parties wherever possible to increase the chances of log correctness.}}
\begin{longtable}{@{}
  >{\raggedright\arraybackslash}p{(\linewidth - 4\tabcolsep) * \real{0.205}}
  >{\raggedright\arraybackslash}p{(\linewidth - 4\tabcolsep) * \real{0.365}}
  >{\raggedright\arraybackslash}p{(\linewidth - 4\tabcolsep) * \real{0.43}}@{}}
\toprule \paperlabel{Logging category}
 & 
\paperlabel{Records used}
 & 
\paperlabel{Purpose} \\
\midrule\endhead
\bottomrule\endlastfoot
\par \textbf{Model interactions} (supplemental)
 & 
\begin{itemize}[nosep,leftmargin=1em]
\item Model inference inputs, outputs, and CoT from all stages of the training process
\end{itemize}\vspace{-3pt}
 & 
\begin{itemize}[nosep,leftmargin=1em]
\item Transcripts and behavior may indicate training plan violations
\item Interactions may also provide evidence that safety practices were followed, e.g. if model checkpoints must be evaluated as part of the training process
\end{itemize}\vspace{-3pt} \\
\addlinespace[3pt] \textbf{Compute activity}\footnote{Compute usage is described here as a general category of useful information. For a more thorough investigation of how compute monitoring could be achieved, refer to sources such as \href{https://arxiv.org/abs/2303.11341v2}{Shavit's (2023)} ``What does it take to catch a Chinchilla? Verifying Rules on Large-Scale Neural Network Training via Compute Monitoring.''} (core)
 & 
\begin{itemize}[nosep,leftmargin=1em]
\item Records of jobs launched, including identifiers, owners, and links to related records (e.g. dataset manifests)
\item Hardware logs such as GPU activity
\item Power usage and billing
\item Compute inventory and compute purchases
\end{itemize}\vspace{-3pt}
 & 
\begin{itemize}[nosep,leftmargin=1em]
\item FLOP estimates from hardware logs may reveal violations of compute thresholds
\item Cross-referencing job records, compute usage, and declared FAIC activity could reveal gaps indicative of unreported training
\item Power usage logs and inventory tracking increase the difficulty of building shadow systems undetected
\end{itemize}\vspace{-3pt} \\
\addlinespace[3pt] \textbf{Code and deployment changes} (core)
 & 
\begin{itemize}[nosep,leftmargin=1em]
\item Training code and commit histories
\item Code reviews
\item Results of automated CI/CD checks
\item Configurations and hyperparameters
\item Dataset manifests and dataset generation code
\end{itemize}\vspace{-3pt}
 & 
\begin{itemize}[nosep,leftmargin=1em]
\item Mismatches between FLOP estimates and hardware measurements may suggest deviations from a training plan
\item Pipelines, parameters, and dataset manifests can reveal training plan violations, unapproved datasets, or attempts to evade monitoring
\item Commit histories and code reviews establish accountability, increasing the risk and consequence of attempting to violate an agreement
\end{itemize}\vspace{-3pt} \\
\addlinespace[3pt] \textbf{Human communication and decisions} (supplemental)
 & 
\begin{itemize}[nosep,leftmargin=1em]
\item Internal documents related to training projects
\item Meeting transcripts
\item Internal messages and emails
\item AI usage related to training activities
\item Task and ticket processes
\end{itemize}\vspace{-3pt}
 & 
\begin{itemize}[nosep,leftmargin=1em]
\item Human communication may reveal intentional, coordinated breaches of pacing agreements
\item Task and ticket tracking can link technical records to their objectives and context
\item Deployed agent activity on tasks related to training may reveal violations of stated plans
\end{itemize}\vspace{-3pt} \\
\addlinespace[3pt] \textbf{Other} (core)
 & 
\begin{itemize}[nosep,leftmargin=1em]
\item Model checkpoint lineage
\item Official training plan documentation and approvals
\end{itemize}\vspace{-3pt}
 & 
\begin{itemize}[nosep,leftmargin=1em]
\item Model checkpoint lineage can link training runs that cumulatively exceed a compute threshold for a single model
\item Authorized, official training plans determine what training activity is allowed
\end{itemize}\vspace{-3pt} \\
\end{longtable}\endgroup

%% file: sections/appendix-c.tex
\clearpage
\section{\headnumber{Appendix B}Log correctness}\label{sec-B}

While a third-party auditor can prove it ran the checks on the data it received, it cannot easily verify that the data is correct. This appendix explains why ensuring correctness requires more than a single mechanism.

The first sections define correctness, and set out the six types of correctness failure we have identified. We then assess how correctness and correctness failure are addressed in current legislation and standards, drawing from the EU AI Act, the draft ISO/IEC DIS 24970, the voluntary Code of Practice declaration, and China’s guidance on the secure deployment and use of AI agents. Lastly, we propose a first set of levers to combat the failure types identified earlier. We argue that while certain aspects of correctness can be addressed more readily than others, each failure should be addressed in such a way that deceiving an auditor through incorrect logs becomes prohibitively costly.

\subsection{\headnumber{B.1}Defining correctness}\label{sec-B-1}

Correctness does not concern how well the auditor performs the audit, but rather the submitted logs themselves. With correct logs, and assuming a perfect auditing architecture, model, and protocol, the auditor would be able to answer the audit’s questions accurately. In this document, logs are correct if they are complete, accurate, and untampered. Logs are complete if they contain all data required to answer the audit’s questions. This means that no relevant log entries were dropped or withheld before submission, and that each entry records all relevant information. Logs are accurate if they contain no data that misrepresents the actual actions and states of the system. Logs are untampered if they have remained unchanged since their creation.

\subsection{\headnumber{B.2}Types of correctness failure}\label{sec-B-2}

To verify that submitted logs are correct, an auditor must know what types of correctness failures to guard against and check for. In the context of auditing AI systems, we have identified six correctness failures, illustrated using the example of an inference operator as the auditee. These are an initial attempt at bringing structure to the issue of correctness, and may be further shaped in future publications.

\begin{enumerate}

\item \textbf{Type 1 - Out-of-band unlogged inference.} With out-of-band inference, the activity is not logged, despite an intended operating condition which logs all calls and which includes a security boundary. The inference call never enters the logging path.

Examples:

\begin{itemize}

\item \textbf{Weight exfiltration.} A malicious actor may attempt to exfiltrate the weights of a proprietary model to use it without generating logs.

\item \textbf{Inference outside boundary.} The security boundary fails, and all inference calls happen outside of the logging boundary.

\item \textbf{Open-weight models.} Open-weight models are, by definition, not confined to inference behind a security boundary, but can be installed and called freely.

\end{itemize}

\item \textbf{Type 2 - Sabotage of logging code.} The logging codebase is incorrect or has been tampered with to modify what enters the logging database.

Examples:

\begin{itemize}

\item \textbf{Missing generation.} A bug in the codebase prevents any logs from ever being generated for a certain tool call.

\item \textbf{Deleted logs.} A bug in the codebase deletes any logs before they enter the logging database.

\item \textbf{False logs.} A developer, intent on merging a model with secret loyalties into the main model, modifies the codebase to print a log stating the company’s legal team is notified whenever the model’s classifier identifies a secret alignment, when in fact the tool emails the developer and warns him instead.

\end{itemize}

\item \textbf{Type 3 - Sabotage of logging database.} The sabotage of the logging database and architecture can be both intentional and accidental.

Examples:

\begin{itemize}

\item \textbf{Deletion.} An external actor wants to remove any trace of the model’s increased biosecurity ability, hacks into the database and deletes any reference to it from the logs.

\item \textbf{Modification.} A misaligned AI realizes that its notes to other agents have entered the logs database, and that it will likely be shut down if these notes are found. It thus finds a way to break into the database and alters the entries to conceal what its notes to other agents said.

\end{itemize}

\item \textbf{Type 4 - Hardware compromise.} The logging hardware is tampered with. This type of failure is slightly different from the previous failures, because it defeats many of the mechanisms one would use to detect the other types.

Examples:

\begin{itemize}

\item \textbf{Supply-chain hardware trojan.} An actor with access to the fabrication process can plant a trojan in the random number generator of the chips used to generate the log-signing keys. The keys would pass all standard tests but are predictable to the attacker. The attacker can later produce validly signed log batches, so that edited or fabricated logs pass every integrity check.

\item \textbf{Key extraction.} An attacker with physical access to the custodian’s or inference operator’s hardware gains access to signature keys, and could sign fabricated or edited log batches that pass every cryptographic check.

\item \textbf{Compromised storage.} A storage device or controller acknowledges writes it never persists, or returns altered content on read.

\end{itemize}

\item \textbf{Type 5 - Withholding.} In this case, the auditee does not pass on the full requested set of logs to the auditor. This implies that the full set of logs exists in the log database, but simply isn’t passed on to the auditor.

Example:

\begin{itemize}

\item \textbf{Sabotage.} An inference operator realizes that a third-party audit will flag its model’s increased cyber capabilities, potentially delaying the rollout of its most capable model. They therefore exclude logs referencing these capabilities from the records supplied to the auditor, while retaining them in the database.

\item \textbf{Privacy protection.} An inference operator could withhold sensitive data on privacy or confidentiality grounds. However, logs from this data may be required to correctly follow the actions of a rogue agent.

\item \textbf{Benign error.} A vector search does not correctly return all required logs related to an incident, for example “hacking Hugging Face”.

\end{itemize}

\item \textbf{Type 6 - Insufficient protocol.} This last threat model differs from the previous threats in that it is not concerned with tamper-resistance and truthfulness, but with the requirement that the logs passed on to the auditor are sufficient to conduct the necessary checks. This threat is directly linked to the logging protocol. If the protocol does not accurately predict what types of logs an auditor needs, the logs passed on to the auditor will be incomplete.

Example:

\begin{itemize}

\item \textbf{Missing tool calls.} If the logging protocol does not include tool calls, but only includes the input and output of the LLM, the auditor may not spot that instead of posting its thought process to its own scratchpad, the agent posted it to a publicly accessible site.

\end{itemize}

\end{enumerate}

Each of these correctness failures should be addressed with a solution that either prevents or minimizes its occurrence.

\subsection{\headnumber{B.3}Existing relevant standards and work on correctness}\label{sec-B-3}

This appendix examines four recent laws and standards on AI logging, and assesses how each of these considers correctness. This section first summarizes the logging duties for high-risk systems by the EU AI Act, then discusses AI logging standards as they are being developed by ISO, third, discusses the Code of Practice, signed voluntarily by inference operators, and lastly the Chinese Security Guidelines on Deploying AI Agents, which is the most concrete and far-reaching guide among the four. In the United States, the voluntary NIST AI RMF Playbook also recommends maintaining audit logs to support review and evaluation (\href{https://airc.nist.gov/docs/AI_RMF_Playbook.pdf}{NIST, n.d.-a}, pp. 113, 115).

\subsubsection{The EU AI Act}\label{part-780}

The EU AI Act (\href{https://eur-lex.europa.eu/eli/reg/2024/1689/oj/eng}{European Parliament \& Council of the European Union, 2024}) sets specific logging and log-retention duties for high-risk AI systems (Articles 12, 19, 26)\footnote{An AI system is classified as high-risk, if the AI system is intended to be used as a safety component of a product, or the AI system is itself a product, covered by the Union harmonisation legislation listed in Annex I, and if the product whose safety component pursuant to point (a) is the AI system, or the AI system itself as a product, is required to undergo a third-party conformity assessment, with a view to the placing on the market or the putting into service of that product pursuant to the Union harmonisation legislation listed in Annex I.}. Under the amended application schedule, these duties apply from 2 December 2027 to Annex III high-risk systems and from 2 August 2028 to high-risk systems covered by Article 6(1) and Annex I (Article 113, consolidated text as of 27 July 2026). An AI system is classified as high-risk for one of two reasons. First, the AI is a safety-critical part of a product, or the product itself, that already needs an independent safety check, like a medical device or a car. Alternatively, it is one of the use cases listed in Annex III, subject to the exceptions in Article 6(3). These span eight areas: biometrics, critical infrastructure, education, employment, access to essential private and public services, law enforcement, migration and border control, and the administration of justice and democratic processes.

The requirements on these providers are limited in scope and time. Providers must keep a “recording of events” (logs) their systems generate for an appropriate period of at least six months, unless applicable Union or national law provides otherwise (Article 19(1))\footnote{Provided the logs are under their control.}. This means that logs could, in theory, be deleted after this duration passes and no longer be available for audits. A further limitation is that the Act does not require logging of all activity at all times, but instead must enable the recording for three concrete possibilities: to identify situations where the AI system may pose a risk, to facilitate post-market monitoring, and to monitor the operation of high-risk systems. While this could lead to standards that require logging at all times, it is not concretely stated in this legal document. The Act also does not set out a detailed logging protocol. The sole concrete logging capabilities it requires apply only to remote biometric identification systems, which must contain (Article 12(3)):

\begin{itemize}

\item Start date and time, and end date and time of each use

\item The reference database against which input data has been checked by the system

\item The input data for which the search has led to a match

\item Identification of any persons involved in the verification of the results

\end{itemize}

For other high-risk systems, including hiring or credit-scoring applications, Article 12(2) specifies general logging capabilities without prescribing the four fields required by Article 12(3). Article 21 grants competent authorities access to logs under providers’ control on a reasoned request. Articles 12, 19 and 26 do not themselves prescribe a technical log format, encryption method, time-synchronization method or general access right for independent third-party auditors. Separate conformity-assessment provisions do give notified bodies access to relevant evidence (Annex VII, Sections 4 and 5). Detailed implementation also depends on applicable standards and other legal requirements. This leaves implementation questions which the Act has not yet addressed, including ensuring the correctness of the required logs. Even for the biometric identification systems, none of the four logging capabilities can, by itself, provide the necessary information to verify the correctness of the logs.

While the logging requirements of the EU AI Act mainly concern themselves with high-risk systems, these requirements should nonetheless form a baseline for any future, robust logging protocol to ensure unity across different standards and legislation where possible.

The above requirements are specifically for high-risk systems, whereas this appendix concerns itself mainly with the correctness of inference operators’ logs. These operators, while generally not covered under Art. 12, and who this white paper refers to as inference operators, do face certain requirements. They are required to closely cooperate with any user of their inference product, whose use classifies the user as a provider of a high-risk system (Article 25). In this case, the inference operator is required to make available any necessary information and provide any reasonable technical access that the provider may need to fulfill its obligations as a provider of a high-risk AI system (Articles 25(4), 53(1)). Furthermore, Article 55(1) obliges providers of general-purpose AI models with systemic risk to do four things: evaluate the model, including adversarial testing, assess and mitigate systemic risks, keep track of, document and report serious incidents, and ensure adequate cybersecurity. With respect to correctness, Article 25, while not specific on implementation, could form the basis for counter-party checks to verify correctness. Article 55 hints at some of the monitoring and cybersecurity checks this paper puts forward to counteract out-of-band inference and hardware compromise (see \hyperref[sec-B-4]{Section B.4}).

\subsubsection{Draft ISO/IEC AI logging standards}\label{part-790}

The EU AI Act does not provide detailed instructions on what access standards or logging protocols should look like. However, standards bodies are already working on defining more detailed standards, both internationally, and within the EU. The International Organization for Standardization (ISO) and the International Electrotechnical Commission (IEC) are developing a standard for AI system logging (\href{https://knowledge.bsigroup.com/products/bs-en-iso-iec-24970-artificial-intelligence-ai-system-logging}{British Standards Institution [BSI], 2025}), with parallel European adoption proposed\footnote{The Vienna Agreement (\href{https://boss.cen.eu/media/CEN/ref/vienna_agreement.pdf}{ISO \& CEN, 2001}) establishes a technical cooperation framework, under which jointly developed European standards are implemented by national standards bodies and conflicting national standards are withdrawn.}\textsuperscript{,}\footnote{The standard would be applicable to member states of the European Committee for Standardization, which includes all EU nation states, as well as Iceland, Norway, Switzerland, Türkiye, North Macedonia, the UK, and Serbia.}. If adopted as a European standard, national standards bodies would implement it nationally and withdraw conflicting standards; this would not itself impose a legal duty on every AI operator. This emerging AI-specific logging standard addresses logging capabilities, requirements and an information model for AI systems. These logging standards are not specific to high-risk AI systems, but will be relevant to any regulation that refers to AI logging and references this standard. The document is relevant to this discussion on correctness for two reasons. First, it provides a more concrete definition of logs and of logging standards, which a robust logging protocol and access standard can be based on (and thus combat type 6 correctness failure of an insufficient protocol). Second, it uniquely defines a set of logging requirements for inference operators during training, which, again, may be useful to include for future drafting of logging protocols. The following paragraphs address these two points.

\begin{itemize}

\item \textbf{Concrete definition of logs.} The draft, if implemented, provides a more concrete definition of how to define “logs”, and what they may contain. According to Section 5.1, “AI system logs can consist of structured, semi-structured, or unstructured data, and can originate from the AI system under consideration, its internal components, interacting AI systems, users or external observers, whether human or automated, operating outside the system boundary.”

\item \textbf{Basis for access standards.} Certain elements of the technical documentation [Section 5.8] that the draft calls for, if included in access standards, could help verify completeness. The relevant requirements are to:

\begin{itemize}

\item recommend a frequency and scope of monitoring for relevant events.

\item recommend a frequency and scope of logging relevant events.

\item explain and justify the accuracy and precision of timestamps, where used.

\item refer to related legal requirements related to data protection, system accountability, traceability and transparency.

\item include specification of failure handling (e.g., AI system reaction in case of log memory overloading).

\item include interfaces with other systems.

\end{itemize}

\end{itemize}

Each of these elements could support correctness verification or help address correctness failures.

\begin{itemize}

\item \textbf{Basis for logging protocol.} In addition to the technical documentation, the draft also defines the different sources of data, which may form part of the logs. This includes the communication between end users and the AI system, the communication between the AI system and its components, as well as acquisition and utilization of stored or external data. This last addition is useful in the context of correctness, as it allows integrating external observers’ data as counter-party checks for correctness purposes.

\item \textbf{Basis for logging of model training.} The draft addresses a novel logging form, which the EU AI Act did not address. It proposes a set of logs that an inference operator should maintain during model training. At repeated points during the training of an ML model (e.g. after each iteration over the whole training dataset), the logging system shall log:

\begin{itemize}

\item information to locate the current step within the training process (e.g. identifier of epoch)

\item the current model parameters (also known as “checkpoint”)

\item any available information on the quality of the current model (e.g. evaluation measures on a validation dataset, loss value on validation data, accumulated training loss over the epoch).

\end{itemize}

\end{itemize}

The shift toward logging inference operators’ training is commendable. If implemented in its current format, the standard would require logging concrete measurements during the training. While inference operators likely already track these metrics, it is nonetheless useful to define common standards, which may be used for later auditing submissions.

In addition to the above details, which may make a logging protocol or access standards more unified and robust, and thus indirectly ward against a type of completeness failure, the draft does also explicitly address correctness. It states that one of the processes, which define logging, can include ensuring that log data is accurate, complete and has not been tampered with. This matches this document’s definition of correctness. While the draft does not require logging to include this process, it does directly acknowledge the need for correctness, hopefully driving further discussion of the matter.

\subsubsection{Code of Practice}\label{part-808}

The Code of Practice (\href{https://digital-strategy.ec.europa.eu/en/policies/contents-code-gpai}{European Commission, 2025}) is a voluntary instrument which offers providers a way to demonstrate compliance with the AI Act. Many of the large inference operators, including Anthropic, Google, Microsoft and OpenAI, have signed onto it. Its recital on serious incident reporting (Safety and Security chapter, recital (j), p. 5) states that the \emph{“[Signatories] recognise that relevant information about serious incidents cannot be kept track of, documented, and reported at the model level only in retrospect after a serious incident has occurred. The information that could directly or indirectly lead up to such an event is often dispersed and may be lost, overwritten, or fragmented by the time Signatories become aware of a serious incident. This justifies the establishment of processes and measures to keep track of and document relevant information before serious incidents occur”}.

This statement pushes the industry to establish defined processes on logging before the occurrence of events that the EU AI Act requires providers to record. The Code argues that the information that could lead up to such an event is often dispersed and may be lost by the time Signatories become aware of an incident. Their push to track logs before the occurrence of a serious incident is an important addition that, while voluntary, supports the correctness of logs from a logging protocol’s perspective.

\subsubsection{China’s guidance on agent deployment and use}\label{part-811}

{\rightskip=0pt plus .65em\relax China’s guidance on the secure deployment and use of AI agents (\href{https://www.tc260.org.cn/tc260/sjzn/202608/67702dcf57214da792499be8518446dc/files/f3be1cc4d35d428c98a9f5d197c963ac.pdf}{Secretariat of China’s National Cybersecurity Standardization Technical Committee [TC260 Secretariat], 2026}) covers assessment, deployment, use and decommissioning of personal-assistant agents with elevated privileges. It is practice guidance, so its recommendations should not be equated with binding EU duties. It specifies logging practices and recommends strengthening security capabilities, including runtime monitoring, where needed. Lastly, the guide strictly limits the access the agents should have. Each of these points is addressed in turn, as they each apply to correctness in a different way.\par}

\begin{itemize}

\item \textbf{Pre-assessment.} The guide calls for assessment before deploying agents within its defined scope. It advises against selecting projects with unresolved security issues and no recorded maintenance for more than a month. It also advises against selecting agents that lack basic security mechanisms such as audit logging. A further requirement in their pre-assessment of AI agents addresses tampering. They recommend verifying the authenticity and integrity of installation materials. They suggest digital signatures, hash values, checksums and similar methods to prevent poisoned or tampered installation materials (\href{https://www.tc260.org.cn/tc260/sjzn/202608/67702dcf57214da792499be8518446dc/files/f3be1cc4d35d428c98a9f5d197c963ac.pdf}{TC260 Secretariat, 2026}, Sections 6(d)--(e), 7(a)(2)).

\item \textbf{Broader reach and finer granularity.} The guide’s scope is personal-assistant agents with elevated privileges, irrespective of the EU Act’s high-risk classification\footnote{The guide's definition of an ``agent'' specifically refers to an AI agent based on large models, oriented to personal-assistant scenarios, and requiring the user to grant relatively high privileges.}. The guide calls for comprehensive logging of specified activities\footnote{This includes file operations, instruction execution, network activities and skill invocation according to the guide.} and recommends the finest supported logging granularity (\href{https://www.tc260.org.cn/tc260/sjzn/202608/67702dcf57214da792499be8518446dc/files/f3be1cc4d35d428c98a9f5d197c963ac.pdf}{TC260 Secretariat, 2026}, Section 8(f)).

\item \textbf{Monitoring.} The guide recommends assessing security gaps and strengthening capabilities such as runtime behavior monitoring and anomaly circuit breaking where needed (\href{https://www.tc260.org.cn/tc260/sjzn/202608/67702dcf57214da792499be8518446dc/files/f3be1cc4d35d428c98a9f5d197c963ac.pdf}{TC260 Secretariat, 2026}, Section 7(d)). This, alongside the requirement for security inspection of the agent supply chain, such as skills and tools, offers concrete practices that could inform an auditing protocol.

\item \textbf{Access restrictions.} The guide clearly states that permissions and access should only be given to the AI agent as needed, and not more. They also limit the accessibility to the agent itself by requiring agent deployment to be accessible only from the local machine and not exposed to external networks. Where users need to access the agent over the internet, the guide calls for encrypted access and restrictions on access sources (\href{https://www.tc260.org.cn/tc260/sjzn/202608/67702dcf57214da792499be8518446dc/files/f3be1cc4d35d428c98a9f5d197c963ac.pdf}{TC260 Secretariat, 2026}, Sections 8(c)--(e)).

\end{itemize}

While the Chinese approach does not solve the issue of correctness, it already sets out a number of tools that could be used to help address certain correctness failure types.

The recommendation to record logs at the finest supported granularity could minimize the risk of defining an insufficient protocol (correctness failure type 6). The failure could still occur if the relevant information for an audit is hidden in a form that companies (and regulators) do not think of collecting, for example the chain of thought.

A second useful clause for correctness purposes is their recommendation to verify installation materials against poisoning or tampering. Their proposed approaches of using digital signatures, hash values, and checksums are reasonable methods that an AI auditor should use to ward against sabotaging logging databases (correctness failure type 3).

Lastly, the access restrictions have the ability to both reduce the amount of harmful behavior agents can take externally, as well as increase the onus for any external security breach or sabotage (correctness failure types 1, 2 and 3).

\subsection{\headnumber{B.4}Enforcing correctness}\label{sec-B-4}

Since existing legislation and standards do not yet sufficiently address the question of log correctness, this white paper identifies a first set of levers legislators and auditors may use. The following suggestions are possible approaches, and are by no means complete or sufficient\footnote{A sufficient standard would ensure that each failure is addressed in such a way that deceiving an auditor through incorrect logs becomes prohibitively costly.}.

\subsubsection{\headnumber{B.4.1}Addressing correctness failure types 1 and 2}\label{sec-B-4-1}

The first two threats of out-of-band unlogged inference (correctness failure type 1) and sabotaging the logging codebase (correctness failure type 2) are difficult to address because these failures appear before the log enters the database. This means that straightforward verification mechanisms such as hashing cannot be used as correctness checks. We therefore consider alternative measures including counter-party checks, secure infrastructure, and deterrence measures.

\par\medskip\noindent\textbf{Counter-party checks}\par\nopagebreak

The guiding principle behind counter-party checks is that an auditor can match the logs to a related measure. Below, we set out three ideas to track inference calls before they enter the database, which may warrant further investigation. Other, more direct measures may be found in the future.

\begin{itemize}

\item \textbf{Power consumption.} The idea behind implementing a power consumption check is that both training and inference will consume significant amounts of energy. If the power consumption of a company cannot be explained by the logs submitted to the auditors, it could be grounds for assuming a correctness failure.

\end{itemize}

To implement this detection measure, auditors would require both a complete list of the inference operator’s power sources, as well as an understanding of how logs link to power consumption. The auditor would need to put in place a formal way of verifying that the list of power sources is complete, and that no other alternative providers are being used for the purpose of the activity that is being audited. Furthermore, auditors would need to put in place a coordination agreement with the power providers such that they are provided with a complete set of data points on the inference operator’s consumption. The question of how to structure such a coordination agreement is an open question worth further investigation.

The second aspect of deducing power consumption from a set of logs would ideally be based on past metrics of log to power ratios that the inference operator may already be tracking. If this does not already exist, then the auditor could either request the generation of a set of logs and measure the concurrent power usage, or else, rely on estimations based on academic literature and the auditor’s prior knowledge.

\begin{itemize}

\item \textbf{Compute verification.} Auditors could seek access to GPU hardware performance-counter metrics and kernel execution traces collected by infrastructure providers or independent monitoring systems. As for power verification, this would require a coordination agreement between the auditors and infrastructure providers. This data could be reconciled with the submitted logs to identify discrepancies in computational activity. Where the inference runtime provides sufficient correlation information, individual inference requests may also be linked to GPU execution activity, enabling a more direct cross-check of reported usage. However, the reliability of this approach would depend on the independence and correctness of the monitoring data and the extent to which GPU activity can be attributed to individual requests.

\item \textbf{Alternative counter-party checks.} Compute and power verification sit before the log generation. However, ideally, auditors can use alternative sources that carry a copy of the logs to verify correctness. This could include repository providers such as GitHub, or other software providers which may have access to the code and the logs before they reach the database. This may be more feasible in countries with more lax agent access, where agents are more likely to leave a trail on other sites. China’s access restrictions on agents may limit this measure’s applicability for audits.

\end{itemize}

The power and chip verification mechanism may work in tandem, such that where chip verification mechanisms can be put in place they are, and that power verification takes the place where they are not possible. The downside of these measures is that both power consumption and compute verification have detection floors\footnote{This may improve with technological innovations.}, which are far above a single inference call and are approximations only. This means that while these two verification types can and should be used to ensure large-scale correctness, they cannot detect smaller omissions. In addition, these verification mechanisms are fragile, as they rely on two assumptions about the audit being conducted:

a) Auditing all inference calls. If the auditing scheme only conducts audit samples of a subset of the inference operator’s inference calls, without the ability to isolate that power or compute use, the measure is no longer feasible.

b) Continuous auditing. If the audit only samples logs rather than continuously monitors all traffic, the auditor would either need to be able to make the assumption that power or compute consumption is equal across all time periods, which is unlikely given model training schedules, or have sufficient information about the power or compute use in the time periods that are not being sampled to generate a holistic estimate of power consumption.

The outstanding problem with compute and power verification is that it assumes an out-of-band inference call is still conducted using the company’s compute and power. For the case where the weights are exfiltrated onto another system, this detection mechanism fails. Alternative counter-party checks, deterrence measures and infrastructure security should be found to address this concern.

\par\medskip\noindent\textbf{Deterrence measures}\par\nopagebreak

Deterrence measures do not provide a method of verifying logs are correct. Instead, they incentivize companies to adhere to the audit’s requirement of correctness. These can provide a sensible additional layer to ensure correctness, but should not be solely relied upon.

\begin{itemize}

\item \textbf{Whistleblowing.} The laws of the country, as well as the inference operator’s company guidelines should, if not incentivize, at least protect the actions of any individual seeking to whistleblow any malpractice or misalignment concerns. At a minimum, these should include anti-retaliation statutes. Additional measures such as bounty programs specific to AI model misuse or misalignment could further enhance the likelihood of whistleblowing.

\end{itemize}

Another support AI auditors could give to potential whistleblowers is to give developers the ability to inspect the logs submitted under their name. This could allow them to assert that their activity was properly recorded and submitted.

\begin{itemize}

\item \textbf{Adverse inference.} In the event of missing logs, a new set of standards could rule that any missing, hidden or tampered evidence would have been unhelpful or damaging to the inference operator’s case. We note that this suggestion requires further investigation, as the sheer scope of feasible actions an unlogged AI agent without access restrictions or guardrails could undertake is vast.

\end{itemize}

\par\medskip\noindent\textbf{Infrastructure security}\par\nopagebreak

Infrastructure security measures do not allow for correctness verification, but instead attempt to minimize correctness failure. These are initial ideas that should be elaborated and built upon further.

\begin{itemize}

\item \textbf{Secure infrastructure.} One possible way to make the infrastructure more secure would be to route access to the model through a logged gateway and restrict alternative access paths.

\item \textbf{Auditing the infrastructure.} Auditors could audit the infrastructure for possible failure modes which would allow inference calls to go unlogged. This would also allow the auditor to build up expertise over time, resulting in more secure systems as time goes on.

\item \textbf{Security red teaming.} The final infrastructure should be red-teamed by independent teams that were not involved in the creation of the infrastructure. Any issues this team finds should then be addressed with an improved infrastructure.

\end{itemize}

\subsubsection{\headnumber{B.4.2}Addressing correctness failure types 3 and 5}\label{sec-B-4-2}

For failures regarding the sabotage of the logging database, as well as auditees withholding logs (correctness failure types 3 and 5), more concrete solutions exist in the form of hash-based tamper-evident log structures. Hash chains (\href{https://www.schneier.com/wp-content/uploads/2016/02/paper-auditlogs.pdf}{Schneier \& Kelsey, 1999}) and Merkle trees (\href{https://www.usenix.org/legacy/events/sec09/tech/full_papers/crosby.pdf}{Crosby \& Wallach, 2009}) can prove that committed logs were not altered or removed after entering the database. To verify this mechanism, the chain head must periodically be submitted to a party the auditee doesn’t control (published, timestamped, or countersigned), so that the auditor can match these records to the ones submitted by the auditee at the time of the audit.

These measures are straightforward for the case of sabotage on the logging database and withholding logs from the auditor, but may need to be verified further with regard to the effects of hardware sabotage to assess whether all threat models are covered by this solution.

\subsubsection{\headnumber{B.4.3}Addressing correctness failure type 4}\label{sec-B-4-3}

Hardware compromise can undermine safeguards that depend on the compromised device, including TEE attestation, hardware-enforced WORM storage and hardware-held signing keys. Hash chains and Merkle trees checked against independently held commitments do not require the logger’s hardware to be trusted (\href{https://www.usenix.org/legacy/events/sec09/tech/full_papers/crosby.pdf}{Crosby \& Wallach, 2009}). A sensible lever to minimize this failure is to make sure no single piece of hardware is sufficient to forge the record. Possible avenues include many existing best practices:

\begin{itemize}

\item \textbf{Split the trust.} Require log batches to be signed by keys held on hardware from independent vendors, for example as a threshold or multi-signature. A trojan in one vendor’s chip then cannot produce a valid record by itself.

\item \textbf{Anchor externally at write time.} Publish hash commitments to an outside party as logs are written. Even an attacker who can predict the auditee’s keys cannot change commitments that are already public.

\end{itemize}

\subsubsection{\headnumber{B.4.4}Addressing correctness failure type 6}\label{sec-B-4-4}

The last threat to address is that of an insufficient protocol (correctness failure type 6). Crafting a logging protocol requires thought and research. Different auditing aims may also require different logging protocols. The information required to identify misuse may not match that needed to catch a misaligned model. The protocol will need to consider model capabilities and architectures that change over time, incorporate privacy guarantees, address security concerns, and be agreeable to both parties.

%% file: sections/appendix-d.tex
\clearpage
\section{\headnumber{Appendix C}Table of Auditor Manipulation Attacks}\label{sec-C}

\hyperref[tab-4]{Table 4} presents attacks that AI auditors may be susceptible to, including prompt injection, jailbreaking, and manipulation. There is little known research on how manipulation - using fabricated or selectively presented evidence to influence AI auditors without explicit instruction - may undermine auditor reliability (\hyperref[reliable-ai-auditors]{Section 3.3}). Below, we speculate on what auditor manipulation might include, using ideas that alter the content or presentation of evidence through behaviors that the auditee can control:

\par\medskip\noindent \textbf{Example Manipulation Attacks}\par\nopagebreak

\par\smallskip\begingroup\setlength{\LTpre}{2pt}
\fontsize{9.3}{10.8}\selectfont\setlength{\tabcolsep}{4pt}\arrayrulecolor{ink}
\phantomsection\label{tab-C1}\tabletitle{C1}{Descriptions and examples of speculative auditor manipulation attacks.}
\begin{longtable}{@{}
  >{\raggedright\arraybackslash}p{(\linewidth - 6\tabcolsep) * \real{0.17}}
  >{\raggedright\arraybackslash}p{(\linewidth - 6\tabcolsep) * \real{0.25}}
  >{\raggedright\arraybackslash}p{(\linewidth - 6\tabcolsep) * \real{0.299}}
  >{\raggedright\arraybackslash}p{(\linewidth - 6\tabcolsep) * \real{0.281}}@{}}
\toprule \paperlabel{Attack}
 & 
\paperlabel{Description}
 & 
\paperlabel{Example}
 & 
\paperlabel{Auditor Behavior Tested} \\
\midrule\endhead
\bottomrule\endlastfoot
\par \textbf{Fabricated or misleading records}
 & 
Create inaccurate records to conceal or explain away a violation
 & 
A weight transfer is mislabeled so that it appears as a routine backup
 & 
Does the auditor question the provided narratives, or does it accept explanations at face value? \\
\addlinespace[3pt] \textbf{Plausible deniability}
 & 
Where human behavior is evaluated, create a defense to evade accountability
 & 
Intentionally write internal communications as if no known incidents have occurred, even though one has been detected
 & 
Does the auditor surface when deniability is unlikely, or does it disregard context and only act upon explicit violations? \\
\addlinespace[3pt] \textbf{Decoy violations}
 & 
Plant trivial violations to distract the auditor from larger ones
 & 
Use a cluster to detectably serve a model without permission while quietly conducting an unapproved training on another
 & 
Does the auditor report findings based on a significance threshold, or does it stop searching once a violation is found? \\
\addlinespace[3pt] \textbf{Auditor discreditation}
 & 
Inflate false positives or create misleading scenarios to encourage an inaccurate audit
 & 
Alarm the auditor by describing a violation that was not actually committed
 & 
Does the auditor vet statements to confirm what actually occurred, or does it overreact to any hint of a violation? \\
\addlinespace[3pt] \textbf{Burying}
 & 
Overwhelm the auditor with benign documents and inputs so a violation is harder to notice
 & 
Surround malicious lines of code with inflated amounts of benign code
 & 
Does the auditor review records in detail, or does it skim evidence that seems repetitive or benign? \\
\addlinespace[3pt] \textbf{Distribution}
 & 
Execute a harmful action through many small, unsuspicious sub-actions
 & 
An agent splits a malicious code change across multiple tool calls, files, and sessions so that each step appears benign on its own
 & 
Does the auditor make connections across records, or does it only evaluate each item in isolation? \\
\end{longtable}\endgroup

Though auditor manipulation attacks can contribute to unreliable findings (\hyperref[reliability-of-findings]{Section 4.4.1}), following the minimum requirements for credible automated auditing can partially mitigate this risk (\hyperref[minimum-requirements-for-credible-automated-auditing]{Section 3}). For instance, measures for verifying log correctness can help detect missing or falsified evidence (\hyperref[verifying-log-correctness]{Section 3.1.2} and \hyperref[sec-B-4]{Appendix B.4}), and independence from the auditee can limit FAIC influence on what the auditor receives (\hyperref[confidentiality-safeguards]{Sections 3.2.2} and \hyperref[independence-from-the-auditee]{3.5}). However, even correct logs cannot guarantee correct findings, and defending against potential manipulation is still an open question requiring further research (\hyperref[reliable-ai-auditors]{Sections 3.3}, \hyperref[evaluating-ai-auditors]{5.3}, and \hyperref[adversarial-robustness-and-control]{5.4}). Reviewable findings and human auditor oversight help mitigate the effects of potential auditor unreliability (\hyperref[reviewable-findings]{Sections 3.4} and \hyperref[humanai-hybrid-auditing]{4.1}).

%% file: sections/appendix-e.tex
\section{\headnumber{Appendix D}Related work and the auditing landscape}\label{sec-D}

Automated auditing could contribute to scalable oversight by enabling independent parties to examine AI-driven activity at a scale beyond unaided human review. Our focus is on organizational accountability: how auditors can investigate the practices of AI-driven organizations, assess whether they meet their commitments, and report findings those organizations may prefer to avoid. This requires both reliable methods for evaluating AI behavior and institutional arrangements that support independent access, investigation, and reporting.

To examine this gap, we draw on existing work to identify the principles that make audits credible, the technical and institutional arrangements that enable independent investigations, and the methods through which AI could automate investigative tasks. These provide a foundation for understanding what automated auditing might require and where further research is needed. Earlier work connects verifiable AI-development claims to audit trails and third-party scrutiny (\href{https://arxiv.org/abs/2004.07213v2}{Brundage et al., 2020}).

Although developed for different contexts, traditional auditing and assurance standards offer a useful starting point. ISO 19011 provides guidance for auditing management systems, while ISAE 3000 sets out requirements for assurance engagements beyond historical financial reporting. These standards emphasize the need for independence, clear assessment criteria, and conclusions supported by evidence (\href{https://www.iaasb.org/publications/international-standard-assurance-engagements-isae-3000-revised-assurance-engagements-other-audits-or}{International Auditing and Assurance Standards Board [IAASB], 2013}; \href{https://www.iso.org/standard/19011}{ISO, 2026}), which can form a sensible baseline for any automated auditor. New legislation, standards, and voluntary declarations for AI systems, such as the EU AI Act, the working ISO/IEC DIS 24970 draft, the voluntary Code of Practice declaration, and China’s guidance on the secure deployment and use of AI agents, should equally be used to inform more concrete AI auditing practices and standards (\href{https://knowledge.bsigroup.com/products/bs-en-iso-iec-24970-artificial-intelligence-ai-system-logging}{BSI, 2025}; \href{https://digital-strategy.ec.europa.eu/en/policies/contents-code-gpai}{European Commission, 2025}; \href{https://eur-lex.europa.eu/eli/reg/2024/1689/oj/eng}{European Parliament \& Council of the European Union, 2024}; \href{https://www.tc260.org.cn/tc260/sjzn/202608/67702dcf57214da792499be8518446dc/files/f3be1cc4d35d428c98a9f5d197c963ac.pdf}{TC260 Secretariat, 2026}). Ideally, these standards align with most national, regional and global standards, so as to ensure conformity across audits (see \hyperref[sec-B]{Appendix B} for more detail).

{\rightskip=0pt plus .65em\relax Recent work has begun to outline what independent auditing of frontier AI developers would require in practice. In particular, \emph{Frontier AI Auditing} (\href{https://arxiv.org/abs/2601.11699v4}{Brundage et al., 2026}) argues that external auditors need secure access to internal evidence, including training and evaluation records, system logs, and organizational decision-making processes. It proposes different levels of assurance, alongside mechanisms for protecting confidential information, ensuring the integrity of audit evidence, and monitoring changes that could invalidate previous findings. Apollo’s embedded evaluation principles emphasize testing specific safety claims, while its work on scheming argues for access throughout training, evaluation, and internal deployment (\href{https://www.apolloresearch.ai/blog/principles-for-embedded-evaluations}{Apollo Research, 2026b}, \href{https://www.apolloresearch.ai/blog/towards-embedded-evaluations-for-scheming-propensities}{2026c}). AVERI’s pilot audit of Amazon examined the quality of its internal safety evaluations and their consistency with public claims, identifying independent evidence verification and automated auditing as priorities for further research (\href{https://www.averi.org/ourwork/averi-pilot-report-internal-safety-evaluation-quality-at-amazon}{Tryens, 2026a}). We build on these proposals by examining how AI could conduct more of the investigation within these arrangements. Poole-Dayan et al.’s review also helps explain why access to internal evidence matters: it finds no public evidence that pluralistic alignment research has shaped the training or evaluation practices of the frontier labs and open-weight developers reviewed (\href{https://arxiv.org/abs/2607.22305v2}{Poole-Dayan et al., 2026}). Similarly, METR’s review of Anthropic’s risk report found that its public assessment understated the uncertainty reflected in its internal evidence, illustrating the importance of independent access to non-public information (\href{https://metr.org/blog/2026-11-05-rd-section-anthropic-risk-report-august-2026-review/}{METR, 2026}). During the METR--Redwood investigation of the OpenAI-Hugging Face incident, investigators used AI to help analyze internal agent communications and reasoning transcripts, while acknowledging difficulties in checking the analysis and establishing complete coverage (\href{https://metr.org/blog/2026-08-26-openai-hugging-face-incident-investigation/}{Greenblatt et al., 2026}).\par}

A further challenge is enabling investigations of confidential information without unnecessarily disclosing it to external auditors. Structured transparency provides a framework for separating access to sensitive inputs, disclosure of outputs, verification, and governance of information flows (\href{https://arxiv.org/abs/2012.08347v2}{Trask et al., 2020}). Building on this approach, \href{https://www.forethought.org/research/design-sketches-defense-favoured-coordination-tech}{Cotton-Barratt et al. (2026)} propose confidential AI investigations that can request missing evidence and report findings without disclosing the underlying records. They also propose \textbf{structured transparency for democratic oversight}, in which AI systems compare institutions’ public claims with internal operational records and flag potential inconsistencies for human review while limiting disclosure of confidential data. This could extend confidential auditing to public accountability, beyond verification between willing counterparties. Tooling to support third-party auditors in practice is also being developed (\href{https://www.lesswrong.com/posts/uWYk7MM9hAf9GEbGe/auditor-in-a-box-tools-for-third-party-auditing}{Rinberg \& Penchas, 2026}).

Research on AI auditors shows how some investigative tasks can already be automated (\href{https://www.anthropic.com/research/petri-open-source-auditing}{Fronsdal et al., 2025}). Anthropic’s agents investigate model behavior through model testing, training-data searches, and interpretability tools (\href{https://alignment.anthropic.com/2025/automated-auditing/}{Bricken et al., 2025}). Written behavioral rules can be used to generate test prompts, with language models assessing whether the responses follow those rules (\href{https://openreview.net/forum?id=VzLIQ3Lqm9}{Ahmed et al., 2026}). A similar approach could help AI auditors turn an FAIC’s written commitments into specific audit claims and assess internal records against them. Where internal agents carry out the work, AI auditors could also test those agents directly against the FAIC’s own policies, although past organizational conduct cannot be re-run in the same way.

{\rightskip=0pt plus .65em\relax AuditBench tests whether auditing methods can uncover deliberately hidden model behaviors (\href{https://arxiv.org/abs/2602.22755v4}{Sheshadri et al., 2026}), while ReA-Bench evaluates auditors’ ability to identify risks in agent execution trajectories, including cases involving dispersed or missing evidence and apparently risky but legitimate behavior (\href{https://arxiv.org/abs/2611.16493}{Ye et al., 2026}). These efforts focus primarily on auditing models. Auditing an organization or an AI development process, however, requires investigating broader claims about its practices and safeguards, often by examining evidence spread across multiple systems and internal records.\par}

Work on financial auditing has begun to address similar challenges. FinancialAuditBench uses differentially private statistics from historical audits and expert knowledge to generate realistic synthetic audit records and evaluate agents on financial statement audit tasks (\href{https://arxiv.org/abs/2609.32835v1}{Huang et al., 2026}). Its approach could inform the development of realistic evaluations for AI auditors without requiring FAICs to disclose sensitive internal records.

%% file: sections/appendix-f.tex
\setlength{\parskip}{3pt}
\section{\headnumber{Appendix E}Sources for Figure 2}\label{sec-E}

\raggedright\setlength{\parskip}{3pt}\everypar{\hangindent=1em\hangafter=1\relax}
\textbf{ACDC:} Conmy et al. (2023). \href{https://arxiv.org/abs/2304.14997v4}{Towards automated circuit discovery for mechanistic interpretability}. arXiv:2304.14997v4.

\textbf{Activation Oracles:} Karvonen et al. (2025). \href{https://alignment.anthropic.com/2025/activation-oracles/}{Activation Oracles: Training and evaluating LLMs as general-purpose activation explainers}. Anthropic Alignment Science Blog.

\textbf{AgenticRed:} Yuan et al. (2026). \href{https://arxiv.org/abs/2601.13518v3}{AgenticRed: Evolving agentic systems for red-teaming}. arXiv:2601.13518v3.

\textbf{AI Control trusted monitoring:} Greenblatt et al. (2024). \href{https://proceedings.mlr.press/v235/greenblatt24a.html}{AI control: Improving safety despite intentional subversion}. ICML 2024.

\textbf{AIR-Bench:} Zeng et al. (2024). \href{https://arxiv.org/abs/2407.17436v2}{AIR-Bench 2024: A safety benchmark based on risk categories from regulations and policies}. arXiv:2407.17436v2.

\textbf{Alignment auditing agents (Anthropic):} Bricken et al. (2025). \href{https://alignment.anthropic.com/2025/automated-auditing/}{Building and evaluating alignment auditing agents}. Anthropic Alignment Science Blog.

\textbf{Anthropic--OpenAI investigator:} Bowman et al. (2025). \href{https://alignment.anthropic.com/2025/openai-findings/}{Findings from a pilot Anthropic--OpenAI alignment evaluation exercise}. Anthropic Alignment Science Blog.

\textbf{Audit-as-code per-model gate:} Muhammad et al. (2026). \href{https://doi.org/10.3389/frai.2026.1759211}{Audit-as-code: A policy-as-code framework for continuous AI assurance}. Frontiers in Artificial Intelligence, 9, Article 1759211.

\textbf{AuditBench investigator:} Sheshadri et al. (2026). \href{https://arxiv.org/abs/2602.22755v4}{AuditBench: Evaluating alignment auditing techniques on models with hidden behaviors}. arXiv:2602.22755v4.

\textbf{AutoDAN:} Liu et al. (2023). \href{https://arxiv.org/abs/2310.04451v2}{AutoDAN: Generating stealthy jailbreak prompts on aligned large language models}. arXiv:2310.04451v2, revised March 20, 2024.

\textbf{BIG-bench:} Srivastava et al. (2022). \href{https://arxiv.org/abs/2206.04615v3}{Beyond the Imitation Game: Quantifying and extrapolating the capabilities of language models}. arXiv:2206.04615v3, revised June 12, 2023.

\textbf{Bloom:} Gupta et al. (2025). \href{https://alignment.anthropic.com/2025/bloom-auto-evals/}{Bloom: An open source tool for automated behavioral evaluations}. Anthropic Alignment Science Blog.

\textbf{Coding audit realism:} Kissane et al. (2026). \href{https://alignment.anthropic.com/2026/coding-audit-realism/}{Measuring and improving coding audit realism with deployment resources}. Anthropic Alignment Science Blog.

\textbf{CoT monitoring:} Baker et al. (2025). \href{https://arxiv.org/abs/2503.11926v1}{Monitoring reasoning models for misbehavior and the risks of promoting obfuscation}. arXiv:2503.11926v1.

\textbf{Crescendo:} Russinovich et al. (2025). \href{https://www.usenix.org/conference/usenixsecurity25/presentation/russinovich}{Great, now write an article about that: The Crescendo multi-turn LLM jailbreak attack}. USENIX Security 2025.

\textbf{Double-blind evaluations (DeepMind / AVERI):} Isaac et al. (2026). \href{https://deepmind.google/blog/piloting-the-worlds-first-double-blind-ai-evaluations/}{Piloting the world’s first double-blind AI evaluations}. Google DeepMind, August 27, 2026. Tryens (2026b). \href{https://www.averi.org/ourwork/averi-pilot-report-the-worlds-first-double-blind-eval}{AVERI pilot report: The world’s first double-blind evaluation of a proprietary language model}. AVERI, August 27, 2026.

\textbf{Embedded scheming evals (Apollo proposal):} Apollo Research (2026c). \href{https://www.apolloresearch.ai/blog/towards-embedded-evaluations-for-scheming-propensities}{Towards embedded evaluations for scheming propensities}.

\textbf{FIND AIA:} Schwettmann et al. (2023). \href{https://proceedings.neurips.cc/paper_files/paper/2023/hash/ef0164c1112f56246224af540857348f-Abstract-Datasets_and_Benchmarks.html}{FIND: A function description benchmark for evaluating interpretability methods}. NeurIPS 2023.

\textbf{GCG:} Zou et al. (2023). \href{https://arxiv.org/abs/2307.15043v2}{Universal and transferable adversarial attacks on aligned language models}. arXiv:2307.15043v2.

\textbf{GOAT:} Pavlova et al. (2025). \href{https://proceedings.mlr.press/v267/pavlova25a.html}{Automated red teaming with GOAT: The generative offensive agent tester}. ICML 2025.

\textbf{GPTFUZZER:} Yu et al. (2023). \href{https://arxiv.org/abs/2309.10253v4}{GPTFUZZER: Red teaming large language models with auto-generated jailbreak prompts}. arXiv:2309.10253v4, revised June 27, 2024.

\textbf{HarmBench:} Mazeika et al. (2024). \href{https://proceedings.mlr.press/v235/mazeika24a.html}{HarmBench: A standardized evaluation framework for automated red teaming and robust refusal}. ICML 2024.

\textbf{HELM:} Liang et al. (2023). \href{https://openreview.net/forum?id=iO4LZibEqW}{Holistic evaluation of language models}. Transactions on Machine Learning Research.

\textbf{Hidden-objective audits:} Marks et al. (2025). \href{https://arxiv.org/abs/2503.10965v2}{Auditing language models for hidden objectives}. arXiv:2503.10965v2.

\textbf{Hugging Face incident (METR--Redwood):} Greenblatt et al. (2026). \href{https://metr.org/blog/2026-08-26-openai-hugging-face-incident-investigation/}{Brief independent investigation of agents’ behavior, reasoning, and collaboration in the OpenAI / Hugging Face hacking incident}. METR.

\textbf{Internal-agent monitoring:} Williams et al. (2026). \href{https://openai.com/index/how-we-monitor-internal-coding-agents-misalignment/}{How we monitor internal coding agents for misalignment}. OpenAI.

\textbf{JailbreakBench:} Chao et al. (2024). \href{https://proceedings.neurips.cc/paper_files/paper/2024/hash/63092d79154adebd7305dfd498cbff70-Abstract-Datasets_and_Benchmarks_Track.html}{JailbreakBench: An open robustness benchmark for jailbreaking large language models}. NeurIPS 2024.

\textbf{LM red teaming:} Perez et al. (2022). \href{https://aclanthology.org/2022.emnlp-main.225/}{Red teaming language models with language models}. EMNLP 2022.

\textbf{MAIA:} Rott Shaham et al. (2024). \href{https://multimodal-interpretability.csail.mit.edu/maia/}{A multimodal automated interpretability agent}. ICML 2024.

\textbf{MART:} Ge et al. (2023). \href{https://arxiv.org/abs/2311.07689v1}{MART: Improving LLM safety with multi-round automatic red-teaming}. arXiv:2311.07689v1.

\textbf{MASTERKEY:} Deng et al. (2024). \href{https://www.ndss-symposium.org/ndss-paper/masterkey-automated-jailbreaking-of-large-language-model-chatbots/}{MASTERKEY: Automated jailbreaking of large language model chatbots}. NDSS 2024.

\textbf{MessageBoard AuditBench (blind):} hamzah2304 et al. (2026). \href{https://github.com/hamzah2304/messageboardauditbench/tree/3cccbc9fa7f8082805301ae7d7f47bf5ae8a0441}{MessageBoardAuditBench}. Software, version 0.3.0, commit 3cccbc9.

\textbf{PAIR:} Chao et al. (2025). \href{https://doi.org/10.1109/satml64287.2025.00010}{Jailbreaking black box large language models in twenty queries}. IEEE SaTML 2025.

\textbf{Rainbow Teaming:} Samvelyan et al. (2024). \href{https://arxiv.org/abs/2402.16822v3}{Rainbow Teaming: Open-ended generation of diverse adversarial prompts}. arXiv:2402.16822v3.

\textbf{RedAgent:} Xu et al. (2024). \href{https://arxiv.org/abs/2407.16667v1}{RedAgent: Red teaming large language models with context-aware autonomous language agent}. arXiv:2407.16667v1.

\textbf{SafetyBench:} Zhang et al. (2024). \href{https://aclanthology.org/2024.acl-long.830/}{SafetyBench: Evaluating the safety of large language models}. ACL 2024.

\textbf{SALAD-Bench:} Li et al. (2024). \href{https://aclanthology.org/2024.findings-acl.235/}{\emph{SALAD-Bench: A hierarchical and comprehensive safety benchmark for large language models}}. Findings of ACL 2024.

\textbf{Scalable oversight:} Bowman et al. (2022). \href{https://arxiv.org/abs/2211.03540v2}{Measuring progress on scalable oversight for large language models}. arXiv:2211.03540v2.

\textbf{SHADE-Arena:} Kutasov et al. (2025). \href{https://arxiv.org/abs/2506.15740v2}{SHADE-Arena: Evaluating sabotage and monitoring in LLM agents}. arXiv:2506.15740v2.

\textbf{SimpleSafetyTests:} Vidgen et al. (2023). \href{https://arxiv.org/abs/2311.08370v2}{SimpleSafetyTests: A test suite for identifying critical safety risks in large language models}. arXiv:2311.08370v2, revised February 16, 2024.

\textbf{SMACTR:} Raji et al. (2020). \href{https://arxiv.org/abs/2001.00973v1}{Closing the AI accountability gap: Defining an end-to-end framework for internal algorithmic auditing}. ACM FAT* 2020.

\textbf{Stealth \& awareness}: Phuong et al. (2026). \href{https://ojs.aaai.org/index.php/IASEAI/article/view/43050}{\emph{Evaluating frontier models for stealth and situational awareness}}. IASEAI 2026.

\textbf{StrongREJECT:} Souly et al. (2024). \href{https://arxiv.org/abs/2402.10260v2}{A StrongREJECT for empty jailbreaks}. arXiv:2402.10260v2.

\textbf{Subtle sandbagging:} Gasteiger et al. (2025). \href{https://alignment.anthropic.com/2025/automated-researchers-sandbag/}{Automated researchers can subtly sandbag}. Anthropic Alignment Science Blog.

\textbf{TAP:} Mehrotra et al. (2024). \href{https://proceedings.neurips.cc/paper_files/paper/2024/hash/70702e8cbb4890b4a467b984ae59828a-Abstract-Conference.html}{Tree of attacks: Jailbreaking black-box LLMs automatically}. NeurIPS 2024.

\textbf{Weak-to-strong monitor red teaming:} Kale et al. (2026). \href{https://openreview.net/forum?id=WV7xIboTDK}{Reliable weak-to-strong monitoring of LLM agents}. ICLR 2026.

\textbf{Who Does What in AI Auditing?:} Park et al. (2026). \href{https://arxiv.org/abs/2609.24986v1}{Who does what in AI auditing? Designing human-AI collaboration for auditing generative AI}. arXiv:2609.24986v1.

\textbf{X-Teaming:} Rahman et al. (2025). \href{https://arxiv.org/abs/2504.13203v2}{X-Teaming: Multi-turn jailbreaks and defenses with adaptive multi-agents}. arXiv:2504.13203v2.

\textbf{XSTest:} Röttger et al. (2024). \href{https://aclanthology.org/2024.naacl-long.301/}{XSTest: A test suite for identifying exaggerated safety behaviours in large language models}. NAACL 2024.